\documentclass[12pt]{article}
\usepackage[utf8]{inputenc}
\usepackage[english]{babel}
\usepackage[T1]{fontenc}
\usepackage{algorithm}
\usepackage{algpseudocode}
\usepackage{url}
\usepackage{enumitem}
\usepackage{thmtools}
\usepackage{amsthm}
\usepackage{amsmath}
\usepackage{amssymb}
\usepackage{mathrsfs}
\usepackage{geometry}
\usepackage{svg}
\usepackage{graphicx}
\usepackage{placeins} 
\usepackage{titlesec}
\usepackage{hyphenat}
\usepackage{comment}
\usepackage{tabularx}
\usepackage{yfonts}
\usepackage{natbib}
\usepackage{acronym}
\usepackage{stmaryrd}
\usepackage{svg}
\usepackage{subcaption}
\usepackage[export]{adjustbox}
\usepackage{appendix}
\usepackage{hyperref}
\usepackage{array}
\usepackage{xcolor}

\definecolor{ratebest}{HTML}{1B7F79}
\definecolor{rategood}{HTML}{9FD8D2}
\definecolor{ratemid}{HTML}{F3E2AE}
\definecolor{rateweak}{HTML}{EDB1A8}
\definecolor{ratena}{HTML}{EEEEEE}
\newcommand{\rating}[3]{{\setlength{\fboxsep}{2pt}\colorbox{#1}{\makebox[2.25cm]{\strut\textcolor{#2}{#3}}}}}
\newcommand{\Best}{\rating{ratebest}{white}{\textbf{most robust}}}
\newcommand{\Good}{\rating{rategood}{black}{stable}}
\newcommand{\Mid}{\rating{ratemid}{black}{intermediate}}
\newcommand{\Weak}{\rating{rateweak}{black}{degrades}}
\newcommand{\NA}{\rating{ratena}{gray}{not tested}}
\newcommand{\cell}[3]{{\setlength{\fboxsep}{2pt}\colorbox{#1}{\makebox[2.5cm]{\strut\footnotesize\textcolor{#2}{#3}}}}}
\newcommand{\pick}[1]{\cell{ratebest}{white}{\textbf{#1}}}
\newcommand{\alt}[1]{\cell{rategood}{black}{#1}}
\newcommand{\meh}[1]{\cell{ratemid}{black}{#1}}
\newcommand{\avoid}[1]{\cell{rateweak}{black}{#1}}
\newcommand{\fact}[1]{\cell{ratena}{black}{#1}}

\newcommand{\sgn}{\operatorname{sgn}}
\newcommand{\vertiii}[1]{{\left\vert\kern-0.25ex\left\vert\kern-0.25ex\left\vert #1 
    \right\vert\kern-0.25ex\right\vert\kern-0.25ex\right\vert}}

\theoremstyle{definition}    
\newtheorem{definition}{Definition}
\newtheorem{proposition}{Proposition}

\newtheorem{lemma}{Lemma}

\newtheorem{corollary}{Corollary}

\theoremstyle{remark}
\newtheorem{remark}{Remark}
\theoremstyle{definition}
\date{}
\author{%
  Ramzi Dakhmouche\textsuperscript{1,2}\thanks{Corresponding author: \texttt{ramzi.dakhmouche@epfl.ch}},
  Lydia Aslanidou\textsuperscript{3},\\
  Ivan Lunati\textsuperscript{1}, and Hossein Gorji\textsuperscript{1}\\[1.5ex]
  {\small \textsuperscript{1}Computational Engineering Lab, EMPA, D\"ubendorf, Switzerland}\\
  {\small \textsuperscript{2}Institute of Mathematics, EPFL, Lausanne, Switzerland}\\
  {\small \textsuperscript{3}Laboratory of Hemodynamics and Cardiovascular Technology, EPFL, Lausanne, Switzerland}%
}

\title{\textbf{Robust Operator Learning under Realistic Noise}}

\begin{document}
\maketitle

\begin{abstract}
Neural operators are transforming scientific computing, promising to compress hours of numerical simulation into milliseconds of inference across fluid dynamics, climate science, and biomedicine. Yet this promise quietly assumes something real instruments rarely deliver: clean, perfectly measured data. Sensor faults, motion artifacts, and environmental interference corrupt real measurements with heavy-tailed, spatially or temporally correlated noise. Here we show that robustness does not have to come at a higher computational or pre-processing cost. By training an operator to match the distribution of a batch of predictions to the distribution of their noisy targets — rather than forcing each individual prediction to fit its own possibly corrupted label — we obtain neural operators that are robust to realistic noise by design, without a separate denoising stage, an architectural change, or access to clean reference data. A first-order perturbation theory explains why: each distributional metric propagates noise through its own influence operator, so which one is most robust depends on the data geometry of each problem. Tested across three domains as different as turbulent fluid flow fields, cardiovascular hemodynamic signals, and electrical grid time series, the proposed approach turns brittle surrogate models into stable ones, cutting test error by up to 30\% under heavy-tailed noise while remaining broadly competitive with standard training on clean data. As neural operators move from benchmarks into real instruments and clinics, this offers a simple, architecture-agnostic approach for making them trustworthy.
\end{abstract}

\section*{Introduction}

Many scientific, medical, and engineering problems require estimating mappings between function spaces rather than finite-dimensional vector spaces \citep{azizzadenesheli2024neural, lu2021learning, li2021fourier, ouyang2026noem}. Such mappings, commonly referred to as \emph{operators}, arise whenever both the inputs and outputs are continuous signals or fields defined over space, time, or more general domains. Examples include predicting solutions of partial differential equations that govern fluid dynamics \citep{kovachki2023neural, raonic2023convolutional}, elasticity \citep{lu2021learning}, and climate systems \citep{pickering2022discovering}; inferring latent physiological quantities from biomedical waveforms \citep{ryan2026physics}; and forecasting large-scale temporal processes such as electrical demand or energy production \citep{shu2026sonnet, ener2026fourier}. Operator learning has recently emerged as a powerful paradigm for approximating such functional mappings directly from data, bypassing costly numerical simulation while retaining the expressive power required to model complex physical or biological systems \citep{kovachki2023neural, lu2021learning}. By replacing expensive computational pipelines with learned surrogate operators, these methods promise orders-of-magnitude reductions in computational cost \citep{azizzadenesheli2024neural, ouyang2026noem}, enabling real-time inference in settings where classical numerical approaches remain prohibitively expensive.

A long line of prior work addressed the same computational bottleneck through projection-based reduced-order modeling, including proper orthogonal decomposition and reduced-basis methods \citep{berkooz1993proper, benner2015survey, quarteroni2011certified, hesthaven2016certified, peherstorfer2016data}, which exploit low-dimensional structure in the solution manifold but typically require intrusive access to the governing equations. Neural operators instead learn the mapping directly from data, without requiring the underlying physical model to be known -- a property that is essential in domains such as climate science \citep{reichstein2019deep} or biomedical imaging \citep{datta2025resolution}, where often only observational data are available.

Despite this remarkable progress in predictive accuracy under idealized conditions, existing operator learning methods typically assume that training and test observations are clean, perfectly aligned, and accurately measured \citep{li2021fourier, raonic2023convolutional, kovachki2023neural}. In practice, real-world data rarely satisfy these assumptions: measurements are routinely corrupted by sensor noise, missing observations, and distributional shifts arising from experimental variability. As a consequence, models trained with conventional regression objectives often exhibit substantial performance degradation under noisy, incomplete, or shifted observation conditions \citep{dakhmouche2026noise, fries2026fluxtrapolation}, posing major practical challenges in settings where reliable inference is critical.

Here we develop a robust training framework for operator learning that renders the learned operators robust to realistic noise by design. We formulate operator estimation as a distributional matching objective that remains stable under correlated and heavy-tailed noise or partially observed  measurements. The resulting framework preserves the computational efficiency that has made neural operators attractive while substantially improving robustness across a wide range of learning tasks.

\subsection*{Why classical robust regression falls short}

The problem of estimating an underlying signal from noisy measurements has a long history, tracing back to Gauss's method of least squares \citep{stigler1981gauss}, formalized within the statistical filtering framework of Wiener and Kolmogorov \citep{wiener1949extrapolation, kolmogorov1941interpolation}, and later extended to robust settings by Huber's foundational work on M-estimation \citep{huber1964robust, huberronchetti2009robust}. A large body of subsequent work in statistics, computer vision, and time series analysis developed tailored filtering and denoising algorithms building on these foundations. Nevertheless, most of this work either focused on low-dimensional signals, assumed sub-Gaussian noise, or relied on robust loss functions -- such as the Huber loss -- whose piecewise construction, while continuously differentiable, lacks a stable second-order structure and introduces optimization difficulties when scaled to the high-dimensional, mesh-dependent outputs characteristic of neural operators.

Specifically, robust losses such as the Huber loss penalize deviations at each discretization node independently. This pointwise treatment implicitly assumes that noise corrupts each output coordinate in isolation, an assumption that breaks down under structured perturbations such as spatially correlated sensor noise,  which is pervasive in real measurement pipelines. Denoising and filtering approaches face a complementary set of limitations: they either scale cubically or exponentially in the spatial dimension (e.g., Kalman filtering, wavelet denoising) or require clean reference data or multiple samples of the same instance -- assumptions that are typically violated in scientific and biomedical settings where no ground-truth clean signal is available in the first place, as we discuss in more detail in Appendix~\ref{app:drawbacks}. Moreover, even where they scale and their sampling requirements are met, such methods constitute a costly pre-processing stage decoupled from operator estimation -- a decoupling that our framework removes entirely by making the learning procedure robust by design.

\subsection*{Beyond sub-Gaussian, independently distributed noise}

Most statistical learning and signal processing methods are developed under the assumption that measurement noise is independent, identically distributed (i.i.d.), and sub-Gaussian (e.g., Gaussian or uniform). Sub-Gaussian distributions are characterized by exponentially decaying tails and finite moments of all orders, making them mathematically convenient and well suited for modeling light-tailed random fluctuations. In practice, however, this assumption is frequently violated. Measurements acquired in intelligent monitoring systems, power networks, LiDAR, and biomedical sensing are often contaminated by noise that is both heavy-tailed and temporally correlated, owing to environmental interference, equipment faults, motion artifacts, and the intrinsic dynamics of the underlying processes \citep{zhu2020robust, zhao2016twostage, wen2020gnsslidar, pander2004suppression}. In EEG and ECG recordings, for example, muscle activity, eye movements, electrode artifacts, and motion-induced interference generate impulsive disturbances that are poorly described by sub-Gaussian models \citep{pander2004suppression, kotzagiannidis2022graph}. Physiological and natural signals can moreover exhibit long-range temporal dependencies that further depart from the i.i.d.\ assumption \citep{nikulin2005longrange, berthouze2010human}. These characteristics fundamentally limit methods based on Gaussian models and mean-squared-error objectives \citep{lugosi2019mean, catoni2012challenging}, motivating approaches that induce robustness to heavy-tailed and correlated noise -- a long-standing theme in robust and high-dimensional statistics \citep{diakonikolas2019recent, simsekli2019tail, prasad2020robust}.

\section*{Results}

We propose Distributional Weak Matching, a framework for operator learning that is robust by design to data corrupted by heavy-tailed and correlated noise. We demonstrate its effectiveness across three applications that differ in output geometry, dimensionality, and sources of measurement corruption: fluid dynamics, cardiovascular inference, and electricity forecasting. Importantly, we examine how the proposed optimization objective scales with increasing noise levels, as well as the interplay between each problem's geometry and the various instantiations of the proposed formulation. 

\subsection*{Distributional Weak Matching}

\begin{figure}[tbp]
    \centering
    \includegraphics[width=0.95\linewidth]{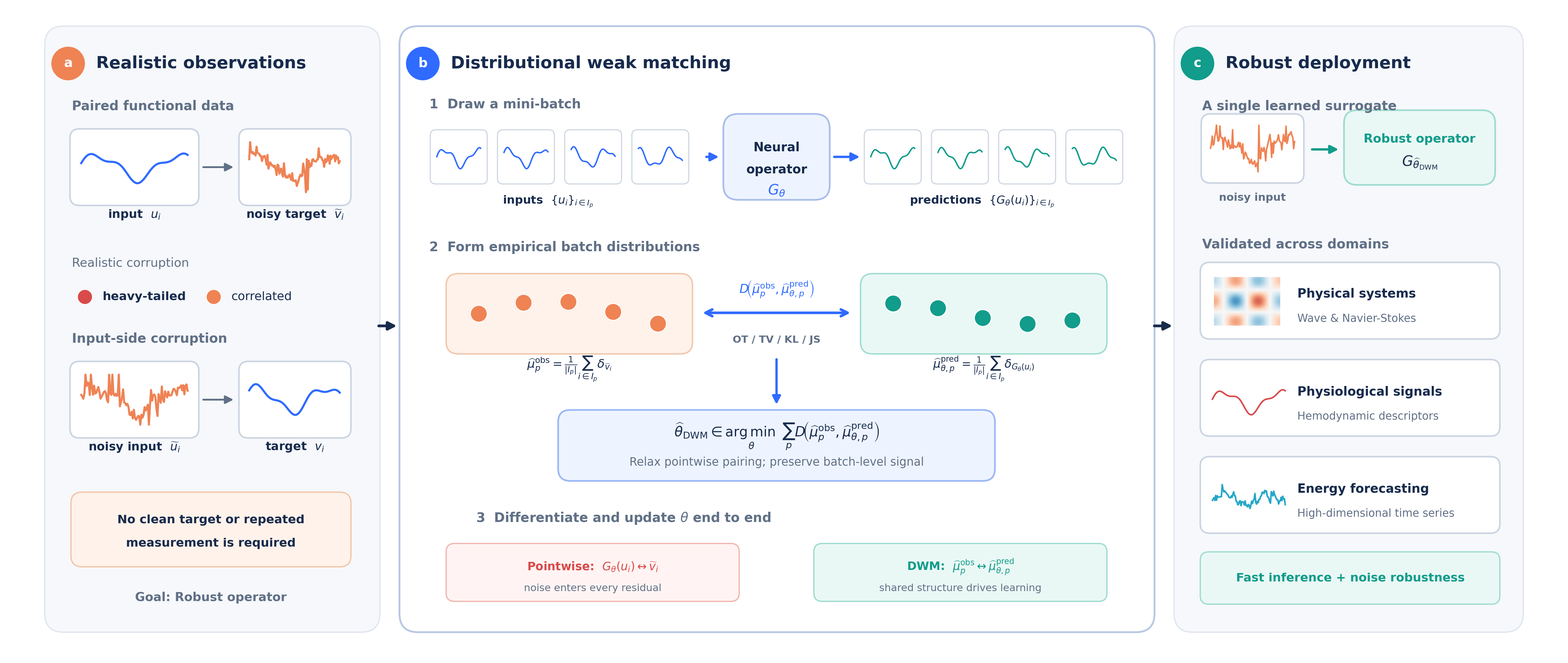}
    \caption{\textbf{Robust operator learning by distributional weak matching.} Instead of pairing each individual prediction with a single, possibly noisy observation, the framework matches the empirical distribution of a mini-batch of predicted outputs to the empirical distribution of the corresponding batch of observed outputs, using a probability metric or divergence $\mathcal{D}$ such as the Wasserstein distance, total variation, or Kullback--Leibler divergence (Results). Robustness to various types of sensor noise is thereby built directly into the training objective, so that learning a functional mapping from realistic, imperfect measurements requires no separate denoising or filtering stage.}
    \label{fig:diagram}
\end{figure}

To embed robustness to diverse noise types by design, we recast operator estimation as a local distribution-matching problem. Rather than matching each individual prediction to a possibly noisy label, as is traditionally done, we match the empirical distribution of a batch of predictions to that of the corresponding batch of ground-truth labels (Fig.~\ref{fig:diagram}). This relaxed objective pushes the learned mapping toward the signal shared across several samples, in the spirit of the classical minimum-distance and minimum-divergence estimation paradigm \citep{beran1977minimum, basu1998robust}, here extended to the operator-valued, high-dimensional setting via Wasserstein batch matching \citep{villani2009optimal, peyre2019computational, arjovsky2017wasserstein}. In other words, the goal becomes to match local distributions -- instantiated via empirical batch distributions -- rather than to match noisy samples individually.

Formally, let $\mathcal{X}$ and $\mathcal{Y}$ denote separable Hilbert spaces of input and output functions, respectively, and let $\mathcal{P}(\Omega)$ denote the set of probability measures over a space $\Omega$. For a collection of samples $(Z_i)_{i=1}^n$, we write
\[
m[(Z_i)_{i=1}^n]=\frac{1}{n}\sum_{i=1}^n\delta_{Z_i}
\]
for the associated empirical measure.

We consider the supervised operator learning problem of approximating an unknown operator
\[
\mathcal{G}:\mathcal{X}\rightarrow\mathcal{Y}
\]
from paired observations
\[
\{(u_i,v_i)\}_{i=1}^n
\sim
\mu_{(u,v)}
\in
\mathcal{P}(\mathcal{X}\times\mathcal{Y}),
\]
where $u_i$ denotes an input function and
$v_i=\mathcal{G}(u_i)$ is the corresponding output function.
Given a parameterized family of neural operators
$\{\mathcal{G}_{\theta},\,\theta\in\mathbb{R}^d\}$,
the standard empirical risk minimization objective is
\[
\hat{\theta}_{\mathrm{MSE}}
\in
\arg\min_{\theta\in\mathbb{R}^d}
\frac{1}{n}
\sum_{i=1}^n
\left\|
v_i-\mathcal{G}_{\theta}(u_i)
\right\|_{\mathcal{Y}}^2,
\]
where $\|\cdot\|_{\mathcal{Y}}$ denotes the norm of the output function space (or its discretized approximation).

We consider the practically relevant setting in which the observed outputs or test inputs are corrupted by additive measurement noise,
\[
\tilde{v}_i
=
v_i+\sigma\varepsilon_i, \quad \textrm{ or } \quad  \tilde{u}_i
=
u_i+\sigma\varepsilon_i^{'},
\]
where $(\varepsilon_i)_{i=1}^n$, $(\varepsilon_i^{'})_{i=1}^n$ are independent or correlated noise processes with finite second moment. Our objective is to learn neural operators whose performance remains stable as the noise level $\sigma$ increases.

Rather than enforcing a pointwise correspondence between every predicted function and its noisy observation, we match the empirical distributions of predicted and observed outputs within each mini-batch. Specifically, letting $I_p$ denote the indices of the $p$-th training batch, we optimize
\[
\hat{\theta}_{\mathrm{DWM}}
\in
\arg\min_{\theta\in\mathbb{R}^d}
\sum_{p \geq 1}
\mathcal{D}
\left(
m[(\tilde{v}_i)_{i\in I_p}],
m[(\mathcal{G}_{\theta}(u_i))_{i\in I_p}]
\right),
\]
where $\mathcal{D}$ denotes a probability metric or divergence, such as the Wasserstein distance, total variation distance, or Kullback--Leibler divergence.

The central idea is to relax the strict point-wise correspondence imposed by conventional regression losses. Since each observation $\tilde{v}_i$ is already a noisy realization of the underlying output $v_i$, enforcing an exact pairing between $u_i$ and $\tilde{v}_i$ unnecessarily amplifies the influence of measurement noise. By instead matching the empirical distributions of predicted and observed outputs within each mini-batch, the optimization becomes substantially less sensitive to individual perturbations while still encouraging the learned operator to recover the underlying functional mapping. Asymptotic consistency of this class of estimators follows from standard results on the convergence of empirical measures under $\mathcal{D}$ \citep{fournier2015rate, weedbach2019sharp}; we characterize its finite-sample, first-order robustness to additive perturbations for a broad family of discrepancies $\mathcal{D}$ in the Methods and Appendix~\ref{app:scaling}.

\paragraph{Training objectives and baselines.}
Throughout the experiments we instantiate $\mathcal{D}$ in four ways and compare against four baselines, all with the same architecture, optimizer and data pipeline. Three of the weak-matching objectives act on a distributional embedding of the sample batch: each predicted and observed output is mapped to a discrete probability measure on its $d$ grid points by a softmax, and the two measures are compared with the total variation distance (\emph{Dist-TV}), the Kullback--Leibler divergence (\emph{Dist-KL}) or the Jensen--Shannon divergence (\emph{Dist-JS}); these cost no more than a pointwise loss. The fourth, Wasserstein batch matching (\emph{WBM/OT}), acts \emph{across} samples: it treats the $B$ predictions and $B$ observations of a mini-batch as two point clouds in $\mathbb{R}^{d}$ and pays the $1$-Wasserstein cost of transporting one onto the other, so that observations are no longer strictly bound to the noisy input that produced them. The pointwise baselines are mean squared error (\emph{MSE}), the $\ell_1$ loss and the \emph{Huber} loss, the last two being the classical robust alternatives with bounded gradients. The final baseline, \emph{robust $\chi^2$/DRO}, is distributionally robust in the usual sense: it keeps the squared residuals but adversarially reweights them within a $\chi^2$-ball of radius $\varrho$ around their empirical distribution, so that robustness is sought in residual space rather than through the geometry of the outputs. We provide further details, formal definitions and computational costs in the Methods.

\FloatBarrier
\subsection*{Learning for physical systems}

Learning solution operators for partial differential equations (PDEs) offers a demanding test of robustness because small perturbations to measured fields can affect predictions over an entire spatial domain. Such operators are central to accelerated simulation and digital twins in fluid dynamics, engineering, and geophysical modelling. We investigate distributional weak matching on the Navier--Stokes benchmark of Raonic et al. \cite{raonic2023convolutional}, learning to map an initial vorticity field at time $T=0$ to the corresponding field at $T=1$ on a $64\times64$ grid. We use Convolutional Neural Operators (CNOs) \citep{raonic2023convolutional} with the same architecture across training losses and evaluate predictive accuracy by mean absolute error (MAE). This setting allows us to separate the effect of the discrepancy used for training from that of the underlying operator architecture.     
\begin{figure}[h!]
    \centering
    \begin{minipage}[t]{0.48\linewidth}
    \centering
    \includegraphics[width=\linewidth]{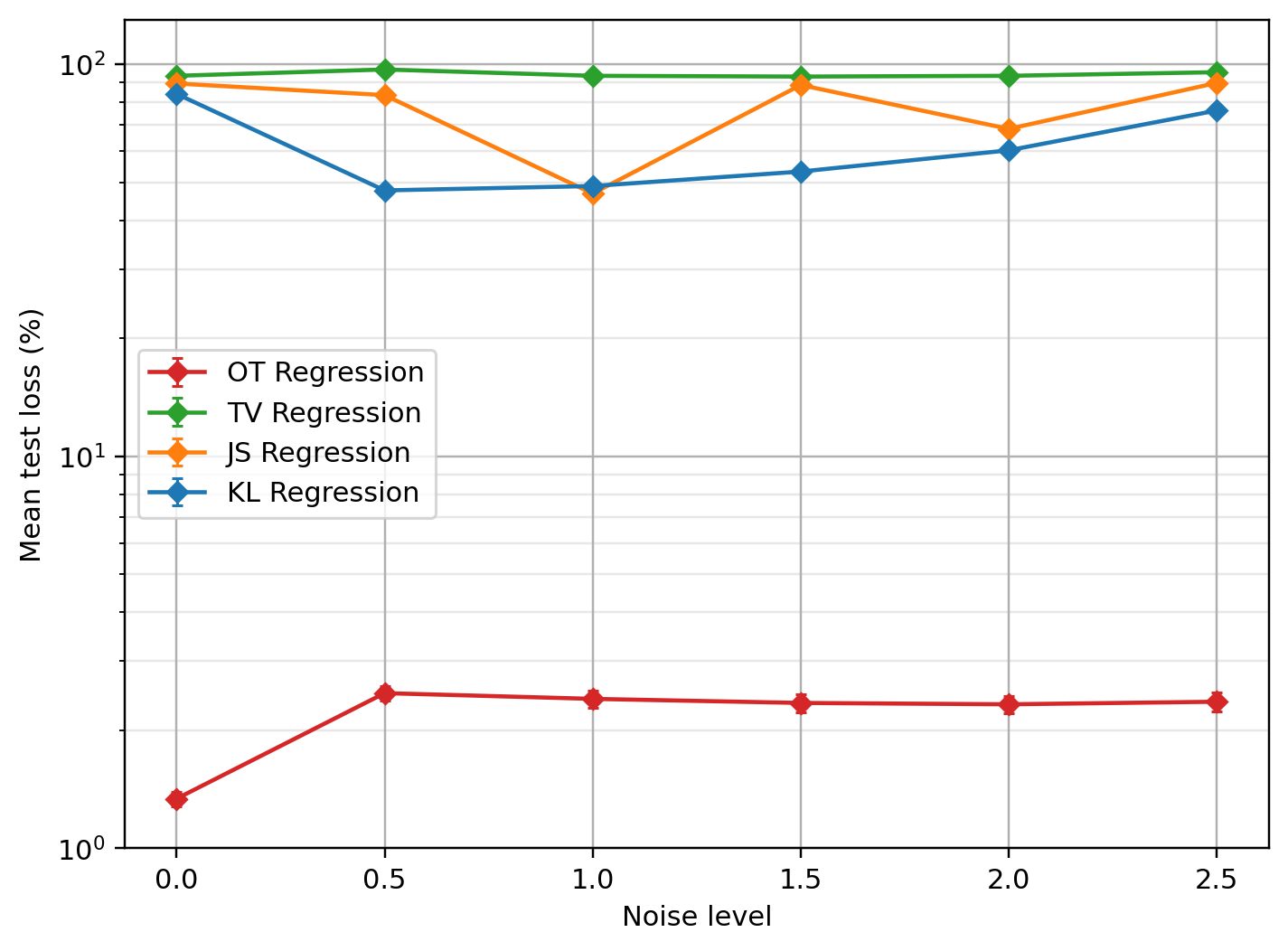}
    \caption{\textbf{OT outperforms softmax-normalized divergence losses on Navier--Stokes.} Mean test loss (\%, log scale) versus Cauchy noise level $\sigma\in\{0,0.5,\ldots,2.5\}$, with $30\%$ of training outputs corrupted by structured, spatially correlated Cauchy noise (Methods). OT (red) remains within $1$--$3\%$, whereas TV (green), JS (orange), and KL (blue) stay above $40\%$, even at $\sigma=0$. Since this gap is present without corruption and does not widen with $\sigma$, it reflects a mismatch between softmax-normalized divergences and signed vorticity fields rather than a difference in noise robustness.}
    \label{fig:ns_ot_divergences}
    \end{minipage}\hfill
    \begin{minipage}[t]{0.48\linewidth}
    \centering
    \includegraphics[width=\linewidth]{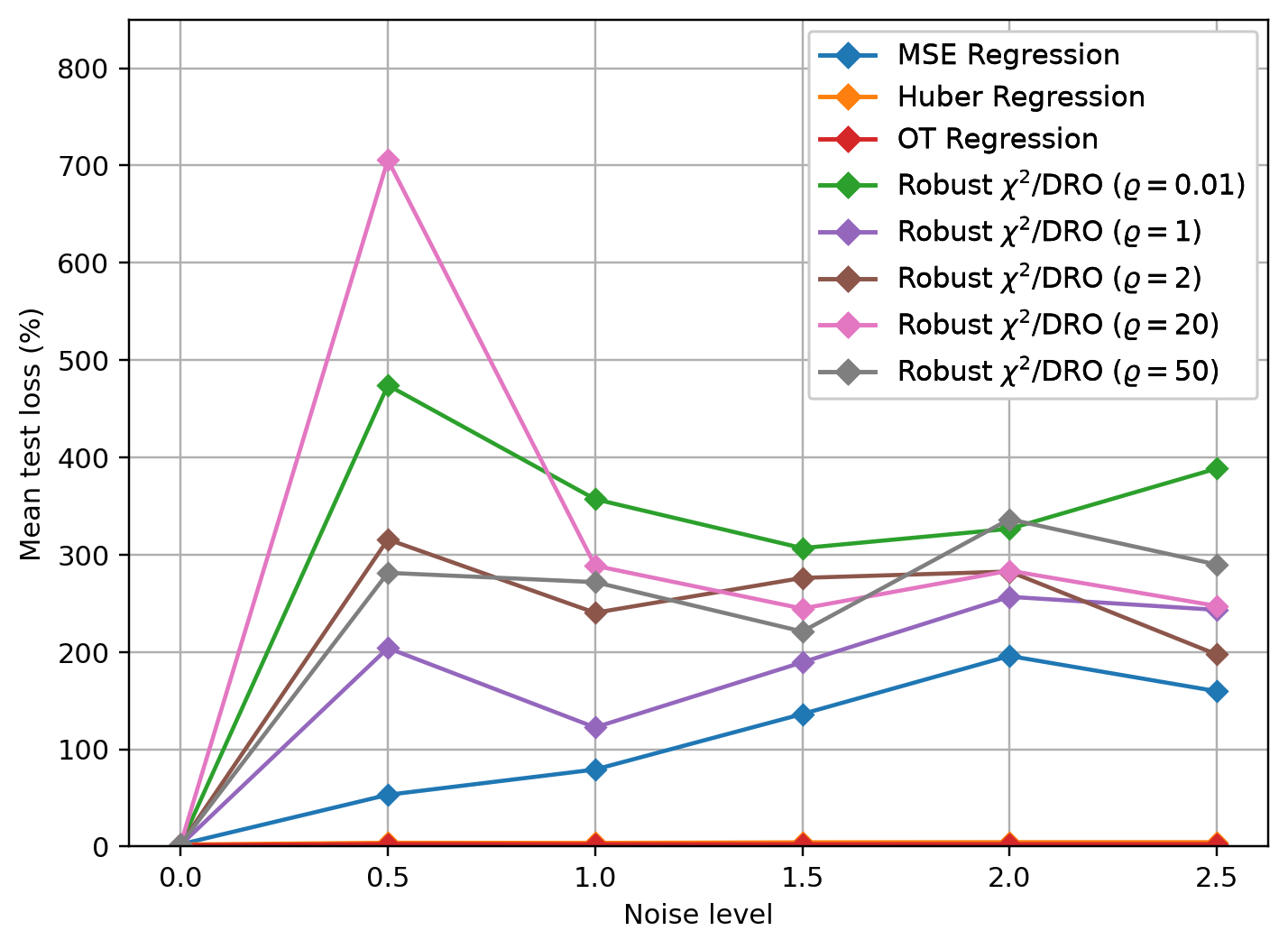}
    \caption{\textbf{OT and Huber remain stable under training-time corruption; MSE and robust $\chi^2$/DRO do not.} Mean test loss (\%, linear scale) versus $\sigma$ in the setting of Fig.~\ref{fig:ns_ot_divergences}: OT (red), Huber (orange), MSE (blue), and robust $\chi^2$/DRO at uncertainty radii $\varrho\in\{0.01,1,2,20,50\}$ (green, purple, brown, pink, grey). MSE climbs to about $200\%$ at $\sigma=2$; robust $\chi^2$/DRO reaches $200$--$700\%$, exceeding MSE at every positive noise level. Note the larger vertical scale relative to Fig.~\ref{fig:ns_ot_divergences}.}
    \label{fig:ns_ot_robust}
    \end{minipage}
\end{figure}
\\ \ \\

\begin{figure}[h!]
    \centering
    \includegraphics[width=0.9\linewidth]{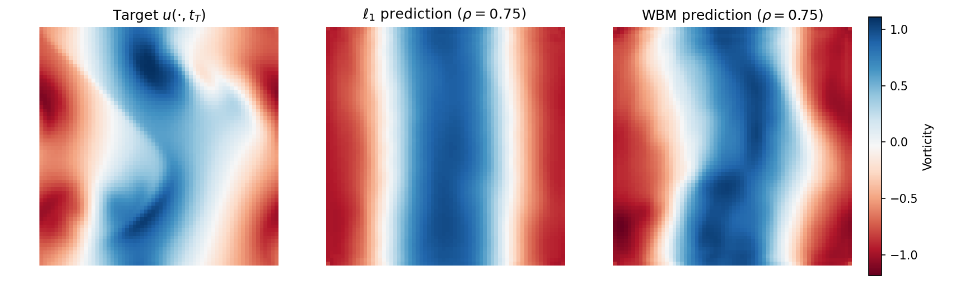}
    \caption{\textbf{Wasserstein batch matching preserves fine-scale vorticity structure that $\ell_1$ regression smooths away.} Predicted vorticity fields $u(\cdot,t_T)$ for a representative test sample, for models trained at corruption fraction $\rho=0.75$. Left, ground truth; middle, $\ell_1$ regression; right, Wasserstein batch matching (WBM). The $\ell_1$ model collapses the curved interface into near-vertical bands -- an over-smoothed estimate consistent with fitting the mean of the corrupted training distribution -- whereas WBM recovers the fine-scale bending.}
    \label{fig:ns_vis}
\end{figure}

\begin{figure}[h]
    \centering
    \begin{minipage}[t]{0.42\linewidth}
    \centering
    \includegraphics[width=\linewidth]{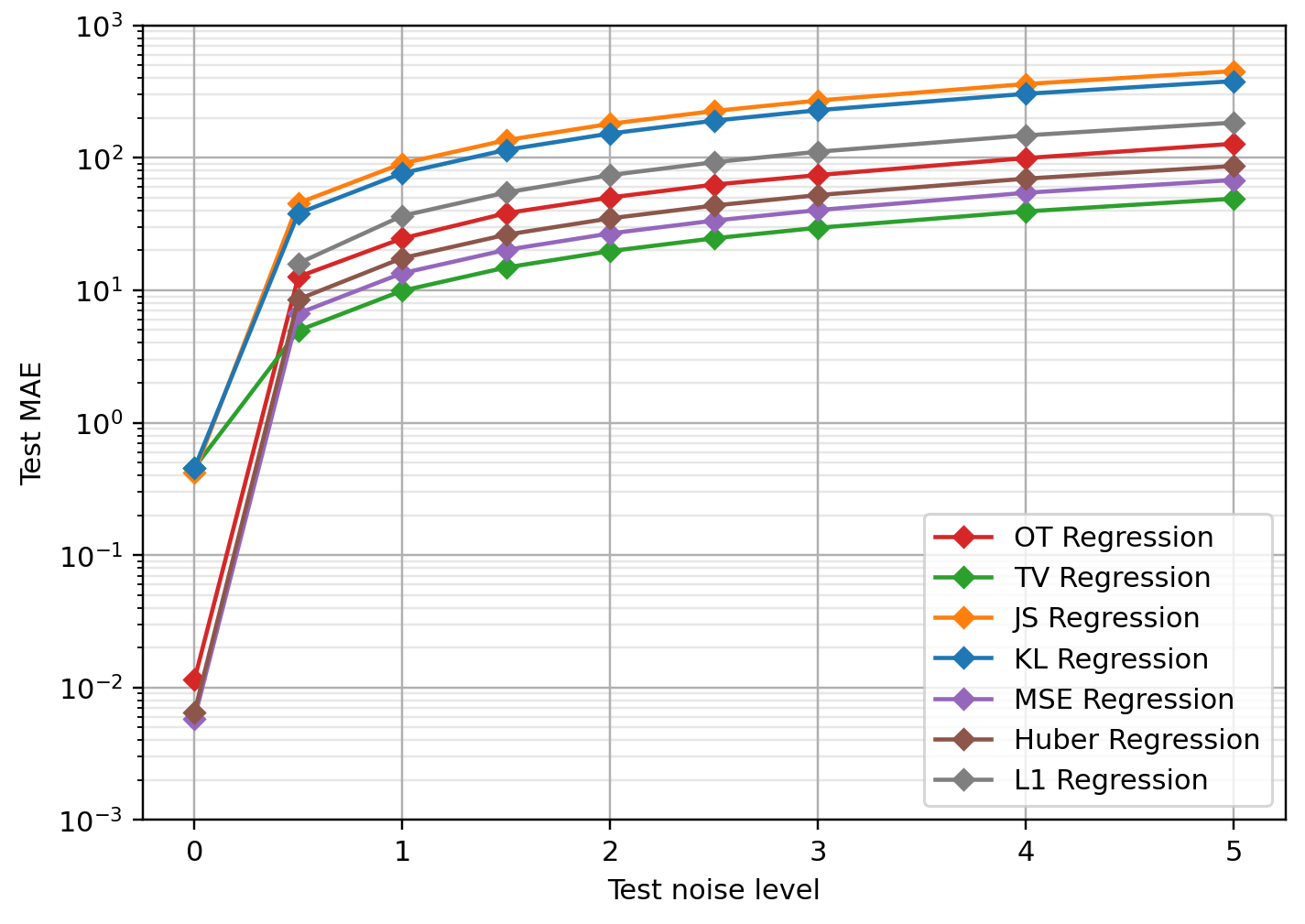}
    \caption{\textbf{TV is the most robust objective when corruption is confined to test time.} Test MAE (log scale) versus correlated Cauchy test-noise level $\sigma\in[0,5]$ for CNOs trained on \emph{clean} data for Navier-Stokes field prediction: OT (red), TV (green), JS (orange), KL (blue), MSE (purple), Huber (brown), and $\ell_1$ (grey). MSE is best at $\sigma=0$ but is overtaken by TV once noise is introduced, with Huber third; OT trails these three yet stays clearly ahead of $\ell_1$, KL, and JS.}
    \label{fig:ns_metric_sweep}
    \end{minipage}\hfill
    \begin{minipage}[t]{0.55\linewidth}
    \centering
    \includegraphics[width=\linewidth]{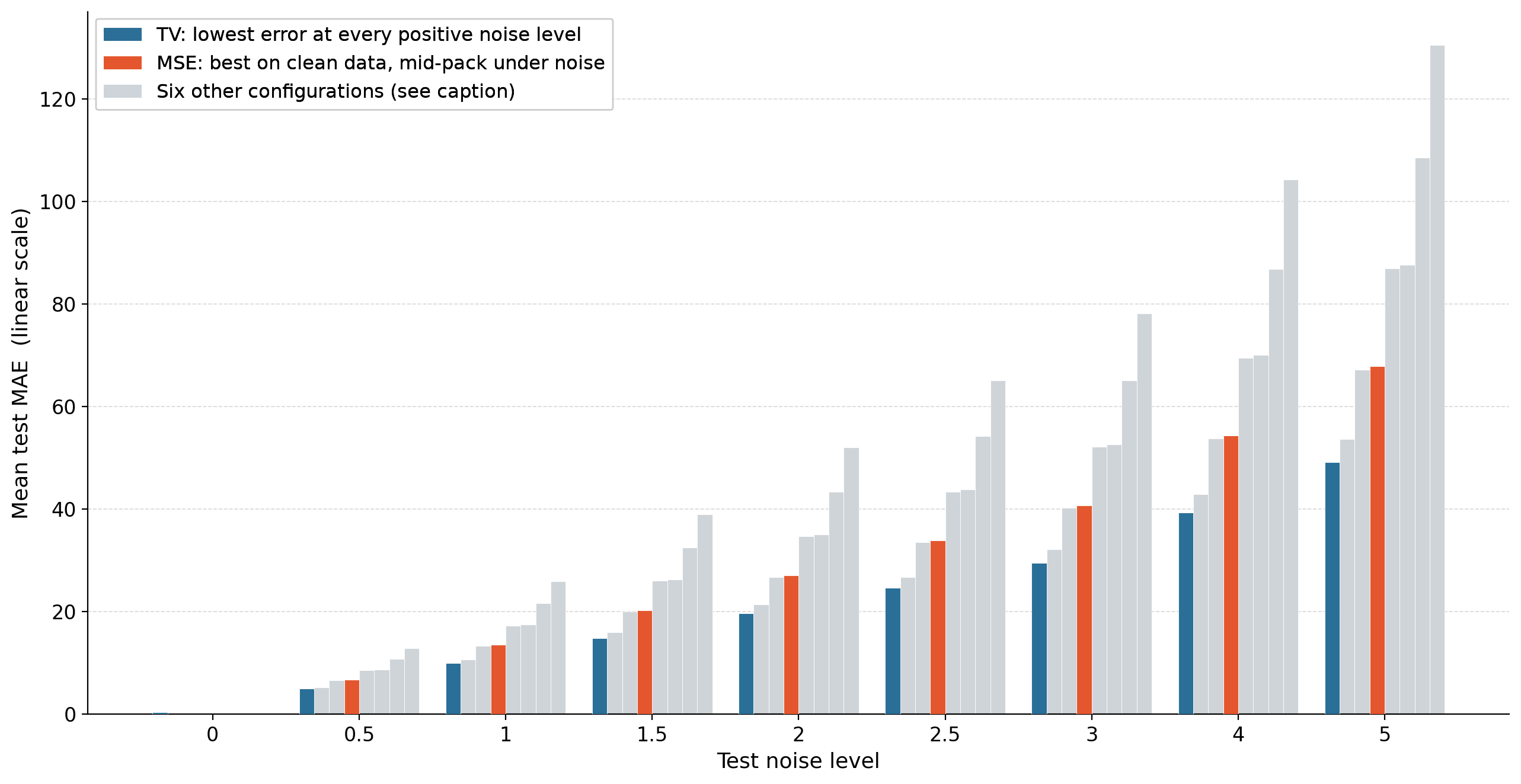}
    \caption{\textbf{TV and MSE occupy opposite ends of the clean-data/noise-robustness trade-off.} Mean test MAE (linear scale) per test-noise level in the setting of Fig.~\ref{fig:ns_metric_sweep}, for the eight configurations with the lowest error, sorted by error within each noise level for Navier-Stokes field prediction: TV (blue), MSE (orange), and six others (grey), namely Huber, OT, and robust $\chi^2$/DRO at radii $\varrho\in\{0.01,0.1,0.5,2\}$. TV is lowest at every positive noise level; MSE is best on clean data but falls to mid-pack once noise is introduced, behind TV and two of the robust $\chi^2$/DRO radii.}
    \label{fig:ns_best_metric}
    \end{minipage}
\end{figure}

We first consider corruption of the training targets, with $30\%$ of output fields affected by structured, spatially correlated Cauchy noise. Under this regime, the Wasserstein geometry of distributional weak matching is particularly effective: Wasserstein batch matching (WBM/OT) maintains low prediction error as the noise intensity increases, whereas MSE and residual-space robust $\chi^2$/DRO training deteriorate substantially (Fig.~\ref{fig:ns_ot_robust}). The alternative distributional discrepancies based on total variation (TV), Jensen--Shannon (JS), and Kullback--Leibler (KL) divergence yield substantially higher errors, including in the absence of corruption (Fig.~\ref{fig:ns_ot_divergences}). Their poor absolute fit is therefore consistent with a mismatch between softmax-normalized probability representations and signed, continuous vorticity fields, rather than with a progressive loss of robustness as noise increases. The difference is also visible in the predicted fields: at a corruption fraction of $\rho=0.75$, $\ell_1$ regression smooths away the curved vorticity interface, while Wasserstein matching better preserves its fine-scale structure (Fig.~\ref{fig:ns_vis}). 
\\ \ \\
A different distributional geometry is favored when models are trained on clean observations but deployed with noisy inputs. Under increasing Cauchy test-time corruption, TV yields the lowest MAE at every positive noise level examined, although MSE is best on clean inputs (Figs.~\ref{fig:ns_metric_sweep}, \ref{fig:ns_best_metric}). In this regime, Wasserstein matching is less effective than TV and is also surpassed by MSE and Huber, while remaining more accurate than KL, JS, and generally $\ell_1$. Thus, the advantage of distributional training does not reside in one fixed metric: the discrepancy that performs best changes with the point at which noise enters the learning pipeline. Together, the two corruption regimes show that an appropriately chosen distributional geometry can improve robustness beyond conventional pointwise and residual-space objectives, consistent with the distinct perturbation sensitivities predicted by our theoretical analysis (Table~\ref{tab:influence}).

\subsection*{Learning from physiological signals}

Cardiovascular inference tests the same principle in a markedly different setting, where physiological descriptors must be extracted from waveforms affected by acquisition artifacts and inter-patient variability. Quantities such as backward-wave transit time (BWTT), total arterial compliance (TAC), characteristic impedance ($Z_c$), and total vascular resistance (TVR) are conventionally recovered through sequential waveform processing, wave-separation analysis, and haemodynamic modelling. In the classical pressure--flow formulation, this amounts to estimating
\[
(P(t),Q(t)) \longrightarrow (\mathrm{BWTT},\ \mathrm{TAC},\ Z_c,\ \mathrm{TVR}),
\]
where $P(t)$ and $Q(t)$ denote pressure and flow waveforms. Errors introduced at one stage of such pipelines may propagate into subsequent parameter estimates. We therefore examine whether distributional training can make the direct inference of coupled physiological descriptors less sensitive to noisy inputs.
\\ \ \\
We use an anonymized transcatheter aortic valve implantation (TAVI) cohort containing paired aortic and left-ventricular pressure waveforms and labels for the four descriptors. A dual-head one-dimensional CNO with approximately $1.16\times10^6$ parameters is trained on a cohort of $180$ patients (training/validation/test: $126/27/27$), with each waveform resampled to length $256$. We compare models trained using MSE, $\ell_1$, Huber, Wasserstein, TV, KL, JS, and robust $\chi^2$ objectives. Models trained on clean data are evaluated under signal-scaled Gaussian and Cauchy input perturbations over $\sigma\in\{0,0.5,\ldots,3.5\}$. We also compare the learned surrogate with a conventional Westerhof wave-separation and two-element Windkessel pipeline, evaluated on $187$ labelled pressure--flow cases. Performance is reported as mean MAE across the four descriptors.

\begin{figure}[h!]
    \centering
    \begin{minipage}[c]{0.56\linewidth}
    \centering
    \includegraphics[width=\linewidth]{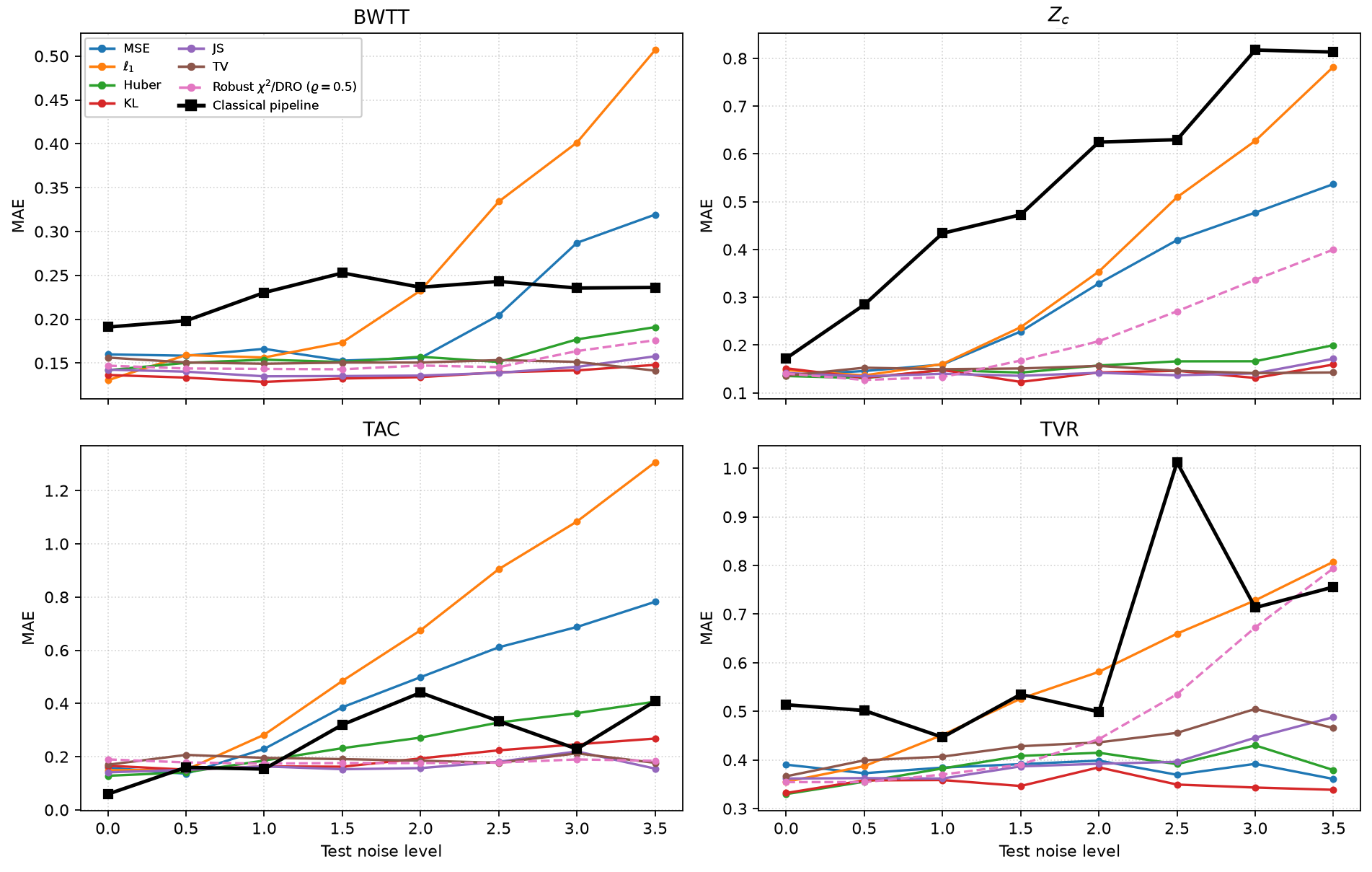}
    \end{minipage}\hfill
    \begin{minipage}[c]{0.41\linewidth}
    \caption{\textbf{Distributional and Huber losses remain flat under correlated test noise; MSE, $\ell_1$, and robust $\chi^2$ do not.} Per-descriptor test MAE (BWTT top left, $Z_c$ top right, TAC bottom left, TVR bottom right) versus test-noise level for zero-noise-trained models: MSE (blue), $\ell_1$ (orange), Huber (green), KL (red), JS (purple), TV (brown), robust $\chi^2$/DRO with radius $\varrho=0.5$ (pink, dashed), and the classical pipeline (black squares). OT is omitted because its near-zero error would compress the other curves. MSE, $\ell_1$, and robust $\chi^2$ rise sharply, in several cases above the classical pipeline.}
    \label{fig:physio_zero_noise_losses}
    \end{minipage}
\end{figure}

\begin{figure}[htbp]
    \centering
    \begin{minipage}[t]{0.50\linewidth}
    \centering
    \includegraphics[width=\linewidth]{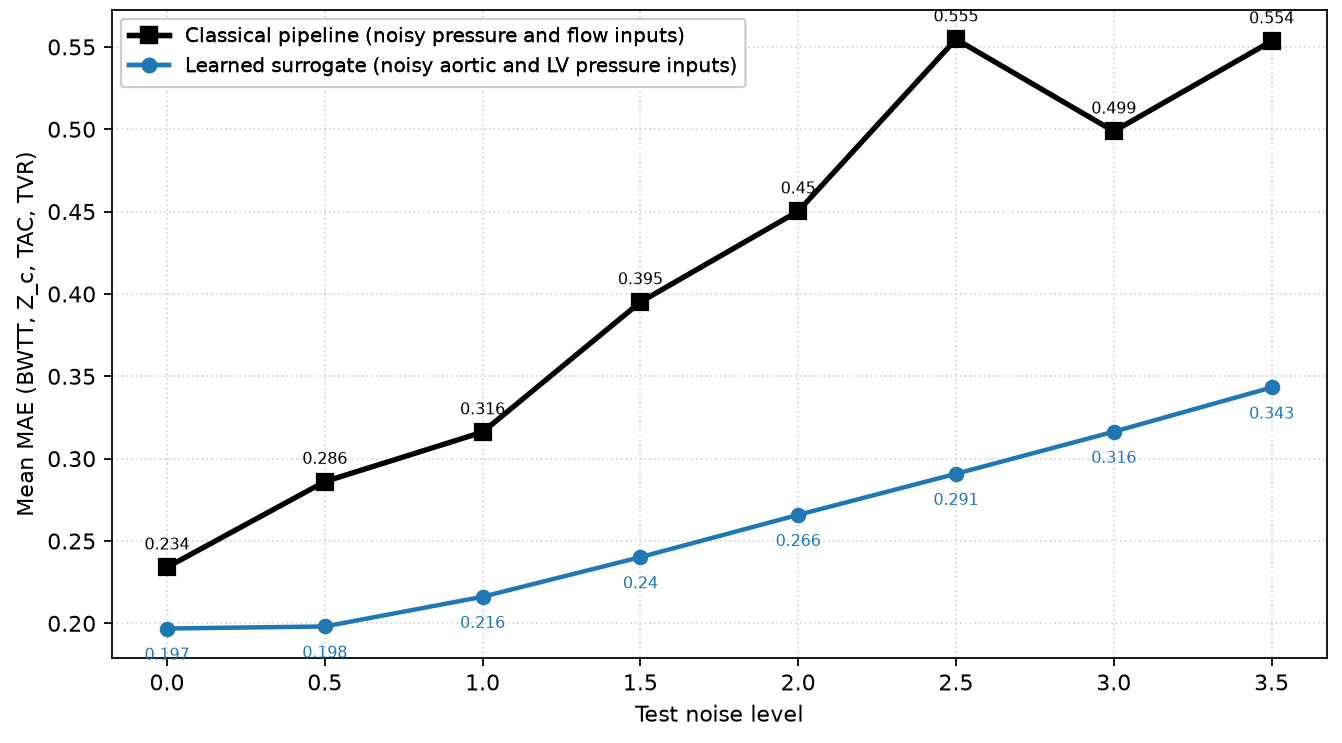}
    \caption{\textbf{Averaged over the four descriptors, the classical pipeline's error grows more than twice as fast as the surrogate's.} Mean test MAE versus correlated test-noise level for the zero-noise-trained ML surrogate (blue circles) and the classical Westerhof--Windkessel pipeline (black squares). From $\sigma=0$ to $\sigma=3.5$, the surrogate's error rises by $0.146$ (from $0.197$ to $0.343$), versus $0.320$ for the classical pipeline (from $0.234$ to $0.554$).}
    \label{fig:physio_mean}
    \end{minipage}\hfill
    \begin{minipage}[t]{0.46\linewidth}
    \centering
    \includegraphics[width=\linewidth]{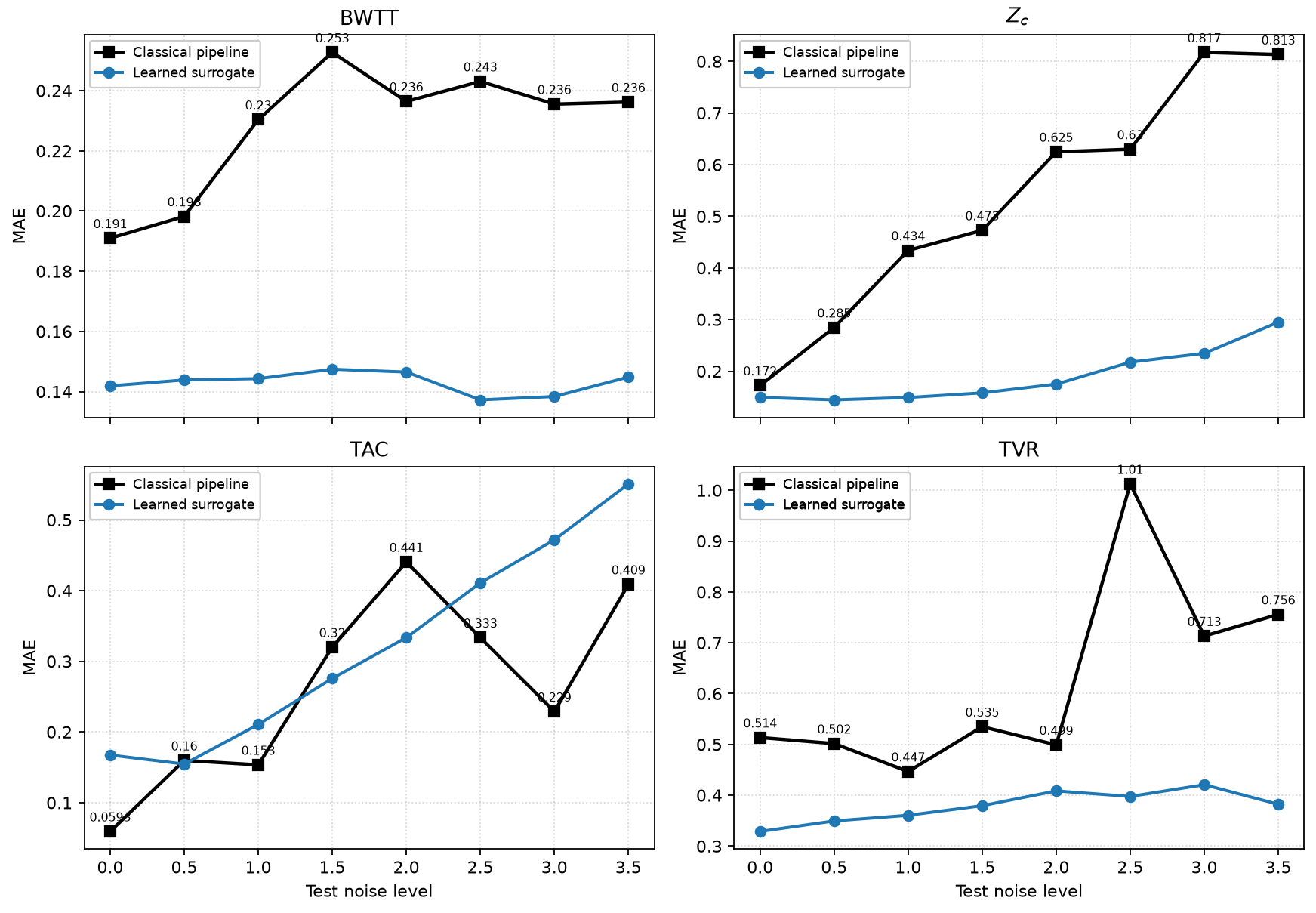}
    \caption{\textbf{The learned surrogate degrades more slowly than the classical pipeline for three of four descriptors.} Per-descriptor test MAE (layout as in Fig.~\ref{fig:physio_zero_noise_losses}) versus correlated test-noise level for the zero-noise-trained dual-head CNO (blue circles) and the classical Westerhof/Windkessel pipeline (black squares), under signal-scaled noise $x \leftarrow x+\sigma\,\mathrm{std}(x)\,\xi$ (Methods). The surrogate is markedly flatter for BWTT, $Z_c$, and TVR; for TAC it holds no consistent advantage, its error growing steadily and exceeding that of the classical pipeline at the highest noise levels.}
    \label{fig:physio_per_descriptor}
    \end{minipage}
\end{figure}

In contrast to the Navier--Stokes training-noise experiment, robustness is not confined to the Wasserstein choice. Distributional TV, KL, and JS losses exhibit nearly flat error profiles across increasing test corruption and across the four physiological targets, whereas MSE, $\ell_1$, and robust $\chi^2$ deteriorate markedly (Fig.~\ref{fig:physio_zero_noise_losses}). The results therefore support the broader value of distribution-based objectives, which are the most accurate under noise for every descriptor. In this application, probability-profile divergences provide useful geometries for preserving physiological estimates under measurement perturbations, rather than displaying the poor fit observed for signed vorticity fields.
The practical consequence is illustrated by comparison with the conventional processing pipeline. On clean data, the learned surrogate achieves a mean MAE of $0.197$, compared with $0.234$ for the classical approach; at Cauchy noise intensity $\sigma=3.5$, these errors increase to $0.343$ and $0.554$, respectively (Fig.~\ref{fig:physio_mean}). The surrogate's smaller increase is most evident for BWTT, $Z_c$, and TVR (Fig.~\ref{fig:physio_per_descriptor}).

\begin{figure}[htbp]
    \centering
    \begin{minipage}[c]{0.41\linewidth}
    \caption{\textbf{The surrogate also remains more stable under a training-noise sweep.} Per-descriptor test MAE (layout as in Fig.~\ref{fig:physio_zero_noise_losses}) versus correlated noise injected during \emph{training}, for the ML surrogate (blue circles) and the classical pipeline (black squares). The surrogate's error rises only modestly for BWTT, $Z_c$, and TVR, while the classical error rises more steeply for $Z_c$ and TVR; for TAC both increase at comparable rates.}
    \label{fig:physio_classical_vs_ml}
    \end{minipage}\hfill
    \begin{minipage}[c]{0.56\linewidth}
    \centering
    \includegraphics[width=\linewidth]{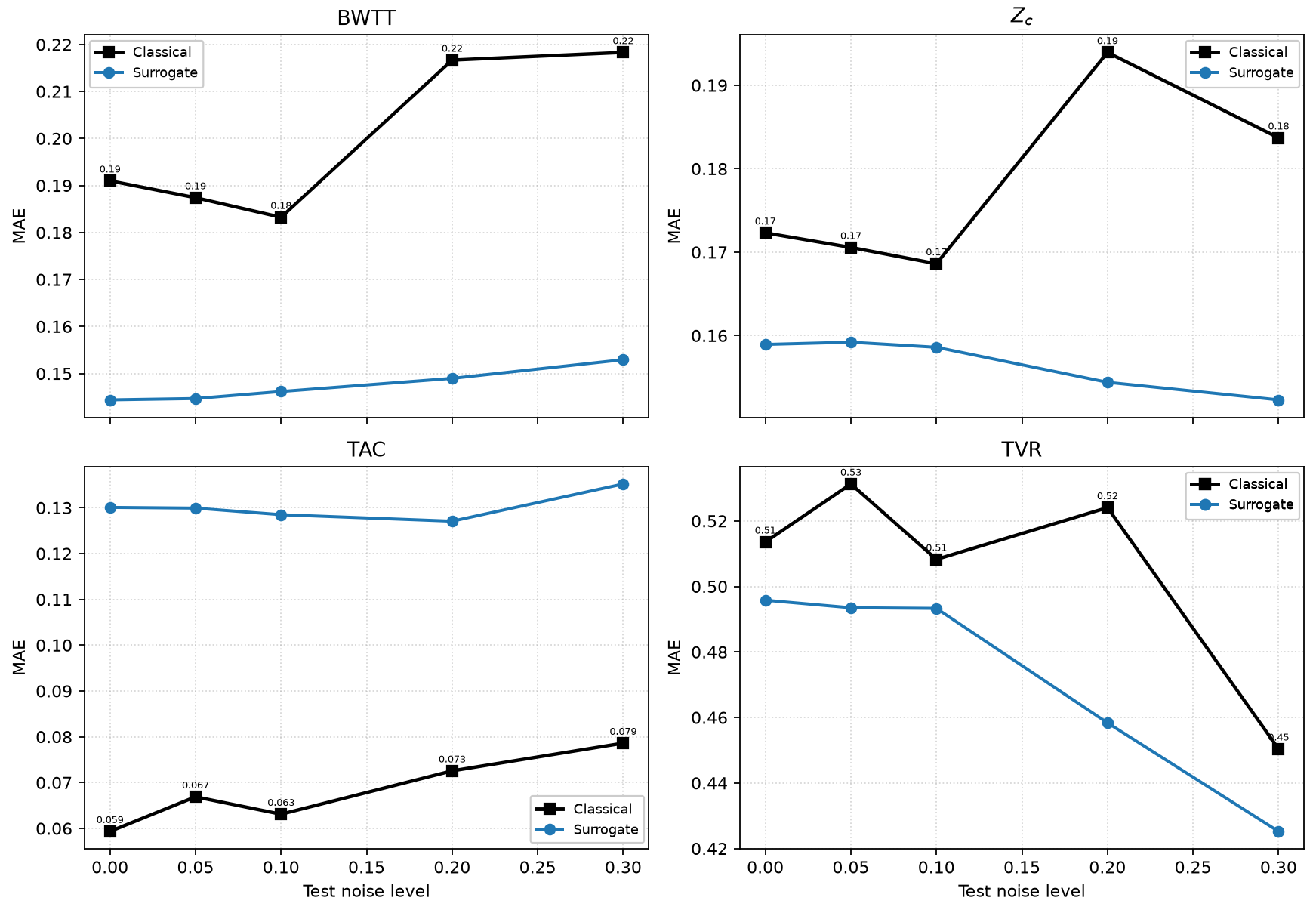}
    \end{minipage}
\end{figure}

Taken together, these experiments suggest that the benefit of distributional training extends to clinically relevant waveform inference, while its most suitable discrepancy depends on the representation and target quantities, as we discuss further in Appendix \ref{app:geometry}. Additional protocols, in which Wasserstein batch matching -- omitted from Fig.~\ref{fig:physio_zero_noise_losses} for scale -- is compared with the other objectives under noise on every time point and after training on noisy labels, are reported in Appendix~\ref{app:additional}.

\subsection*{Learning for electricity time series}

\begin{figure}[h]
    \centering
    \begin{minipage}[t]{0.48\linewidth}
    \centering
    \includegraphics[width=\linewidth]{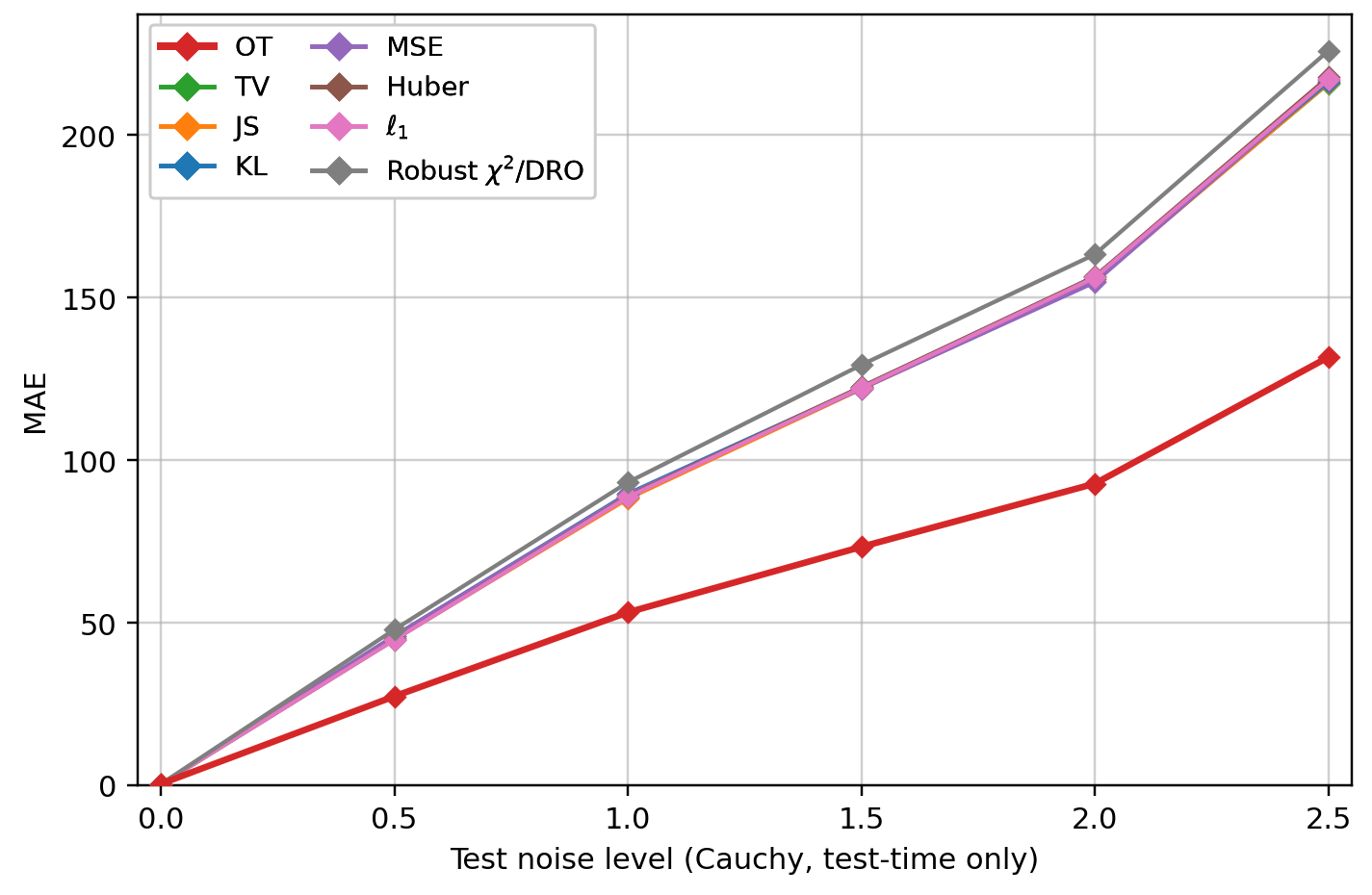}
    \caption{\textbf{WBM is the most robust objective for electricity-load forecasting under correlated heavy-tailed test corruption (\texttt{ETTh1}).} Test MAE versus Cauchy test-noise level for \texttt{ModernTCN} trained under eight losses (MSE, $\ell_1$, Huber, KL, JS, TV, robust $\chi^2$, WBM/OT), the loss being the sole experimental factor (Methods). WBM/OT is lowest at every positive noise level, about $40\%$ below MSE at the highest level on this dataset; on clean data, $\ell_1$ is best and WBM/OT among the least accurate.}
    \label{fig:elec1}
    \end{minipage}\hfill
    \begin{minipage}[t]{0.48\linewidth}
    \centering
    \includegraphics[width=\linewidth]{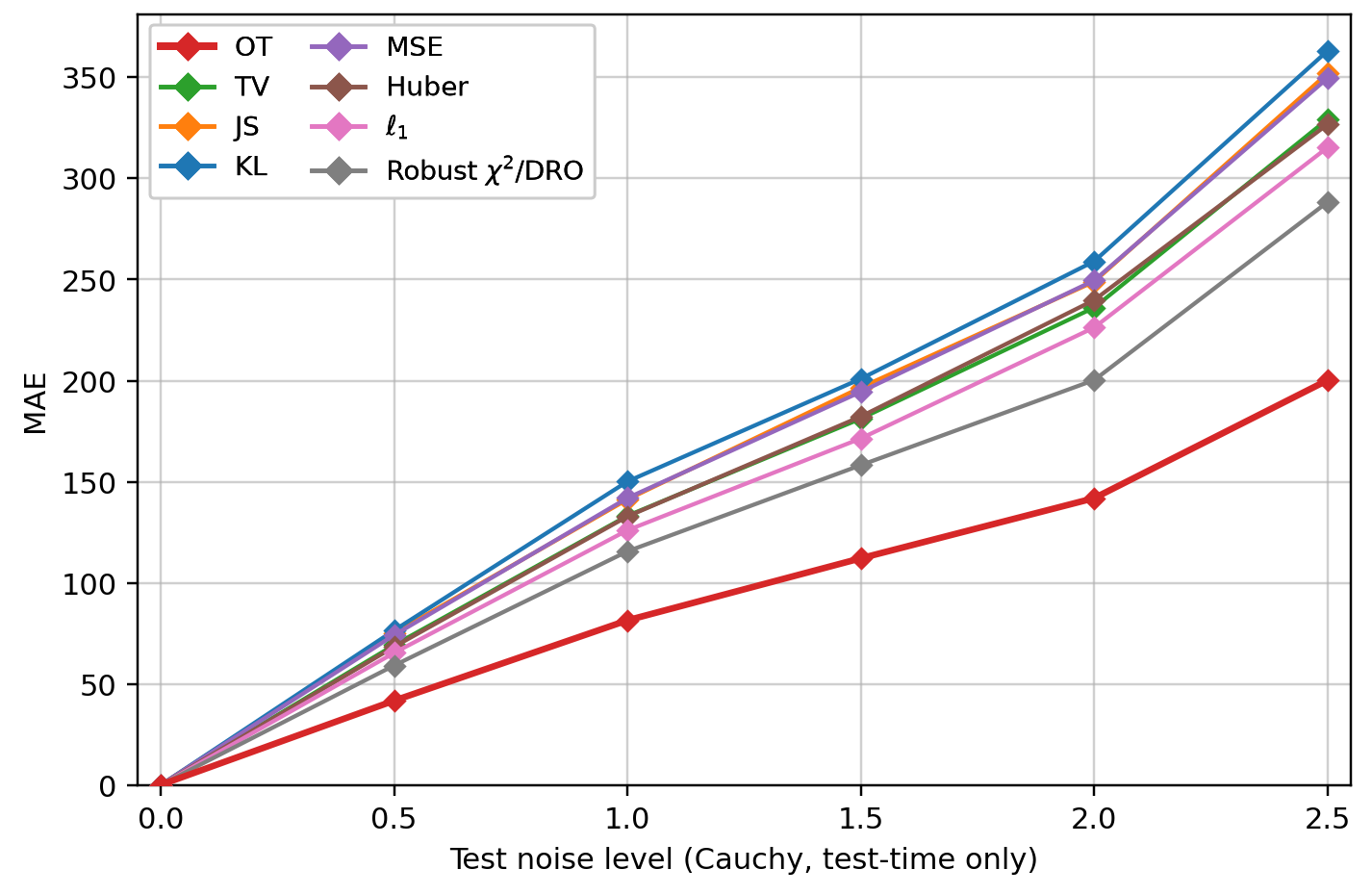}
    \caption{\textbf{Same ranking on \texttt{ETTh2}.} Setting as in Fig.~\ref{fig:elec1}. WBM/OT is the most accurate objective at every positive noise level, while pointwise losses -- particularly $\ell_1$ -- remain preferable on clean data.}
    \label{fig:elec2}
    \end{minipage}

 \end{figure}

\begin{figure}[h]
    \begin{minipage}[t]{0.48\linewidth}
    \centering
    \includegraphics[width=\linewidth]{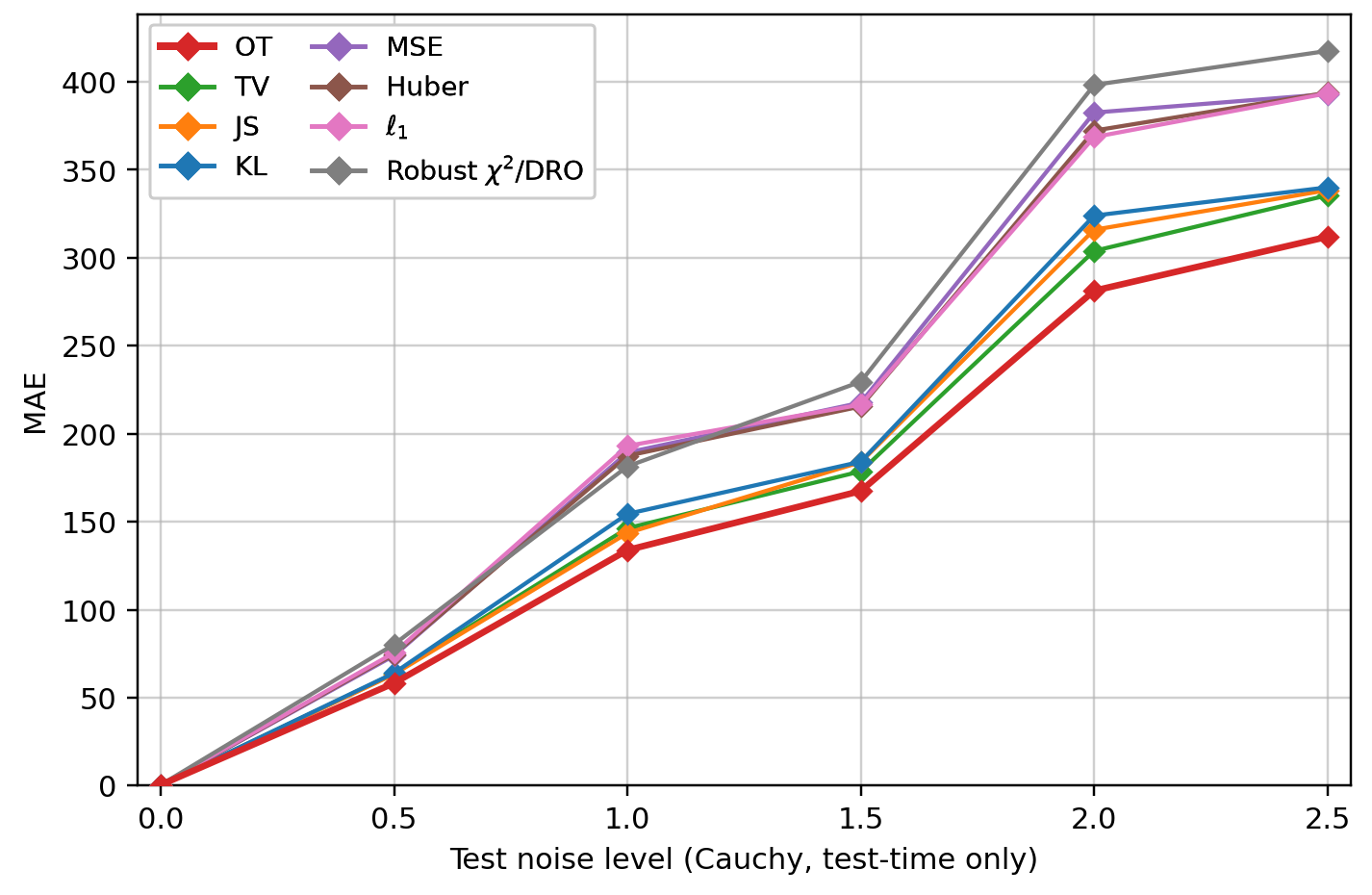}
    \caption{\textbf{Same ranking on \texttt{ETTm1}.} Setting as in Fig.~\ref{fig:elec1}. WBM/OT again attains the lowest error at every positive noise level; robust $\chi^2$/DRO is the least accurate once noise is introduced.}
    \label{fig:elec3}
    \end{minipage}\hfill
    \begin{minipage}[t]{0.48\linewidth}
    \centering
    \includegraphics[width=\linewidth]{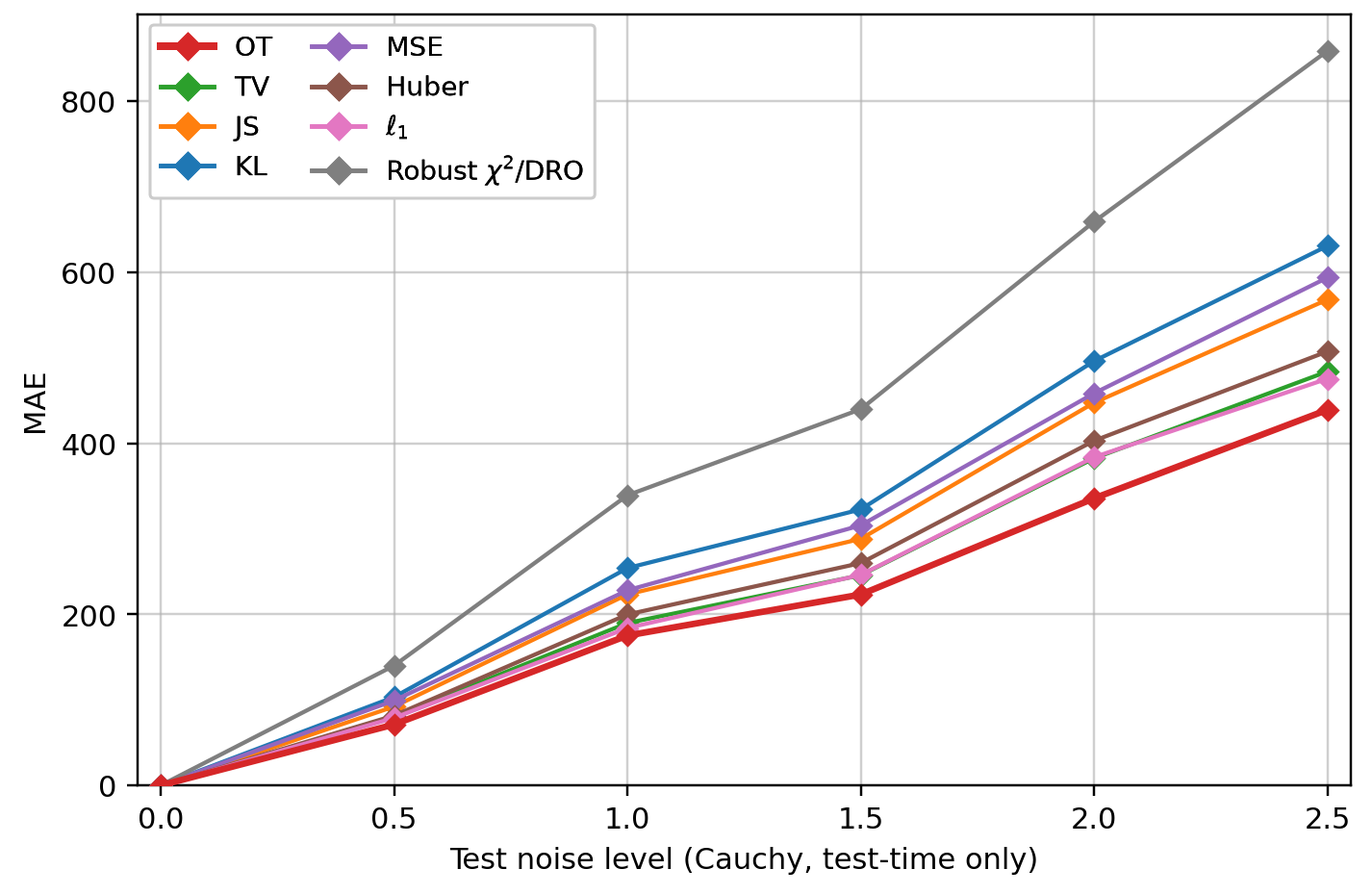}
    \caption{\textbf{Same ranking on \texttt{ETTm2}.} Setting as in Fig.~\ref{fig:elec1}. WBM/OT remains the most accurate objective at every positive noise level, across all four ETT datasets.}
    \label{fig:elec4}
    \end{minipage}
\end{figure}

Electricity forecasting provides a third test of distributional weak matching, this time for high-dimensional multivariate time series subject to heavy-tailed perturbations at deployment. Reliable transformer-load forecasts are important for grid operation, particularly as changing demand and renewable generation increase variability in power systems. We use \texttt{ModernTCN} \citep{luo2024moderntcn} on the denoised ETT benchmarks (\texttt{ETTh1}, \texttt{ETTh2}, \texttt{ETTm1}, and \texttt{ETTm2}) \citep{haoyietal-informer-2021, ilbertsamformer}, with forecasting horizons of $96$, $192$, $336$, and $720$ time steps. Holding the model architecture and training protocol fixed, we compare pointwise MSE, $\ell_1$, and Huber losses, the residual-space robust $\chi^2$ objective, and distributional objectives based on Wasserstein, TV, KL, and JS discrepancies. Models are trained on denoised data for up to $100$ epochs with early stopping, then evaluated under increasing Cauchy corruption of the test inputs (Figs.~\ref{fig:elec1}--\ref{fig:elec4}).
\\ \ \\

 The relative merits of these objectives change sharply between clean and corrupted observations. Without test noise, pointwise $\ell_1$ regression gives the lowest average MAE, with Huber, TV, MSE, and JS close behind; Wasserstein matching and robust $\chi^2$ advantage is stringer at realistic noise levels. Once Cauchy perturbations are introduced, however, a distributional geometry becomes consistently preferable. Wasserstein batch matching achieves the lowest MAE at every positive noise level across all four ETT datasets, reducing mean error by approximately $30\%$ relative to MSE at the highest noise intensity tested. TV also improves on MSE under corruption, although it does not match the Wasserstein results in this application; JS remains closer to the pointwise baselines, and KL offers little improvement under strong noise. Robust $\chi^2$ is the least stable objective, performing worse than MSE under contamination.
These results extend the framework-level advantage of distributional training from spatial fields and physiological signals to long-horizon forecasting, without modifying the forecasting architecture. They also reinforce the importance of selecting the discrepancy to suit the data and perturbation regime. Whereas TV is most effective for Navier--Stokes operators with noisy test inputs, and several distributional divergences are stable for physiological waveforms, the geometry induced by Wasserstein batch matching is most successful for the ETT forecasting tasks. The consistent finding is therefore not the universal superiority of a particular metric, but the possibility of obtaining robust predictions through an appropriate distributional objective, with the preferred geometry varying across applications. Appendix~\ref{app:additional} reports a complementary single-series protocol in which every test window is corrupted; there the ranking depends on the noise law, and the softmax-based divergences are the least sensitive to Cauchy noise.

\FloatBarrier
\section*{Discussion}

\paragraph{Distributional geometry as a design principle.}
Across fluid fields, cardiovascular waveforms, and multivariate electricity time series, our findings identify distributional weak matching as a general strategy for improving the robustness of learned operators. The advantage does not stem from a single, universally superior probability metric: in every setting examined, at least one distributional geometry provides strong protection, but which one depends on the underlying structure of each problem (Fig.~\ref{fig:summary}). Specifically, three factors decide the choice, and Fig.~\ref{fig:selection} applies them to the four corruption regimes: the tail of the noise, which fixes the admissible set to objectives with bounded influence; the geometry of the output, which decides whether the softmax representation underlying TV, KL and JS is a faithful prior (positive, profile-like outputs) or a blind one (signed fields); and the point at which noise enters, which decides whether the pairing invariance of Wasserstein matching or the common-mode invariance of TV is the useful one. The geometric analysis behind each factor is given in Appendix~\ref{app:geometry}.

\begin{figure}[htbp]
    \centering
    \small
    \setlength{\tabcolsep}{4pt}
    \renewcommand{\arraystretch}{1.35}
    \begin{tabular}{l|>{\centering\arraybackslash}p{2.55cm}>{\centering\arraybackslash}p{2.55cm}>{\centering\arraybackslash}p{2.55cm}>{\centering\arraybackslash}p{2.55cm}}
        & \textbf{Navier--Stokes} & \textbf{Navier--Stokes} & \textbf{Physiological} & \textbf{Electricity (ETT)} \\
        & \emph{noisy training targets} & \emph{noisy test inputs} & \emph{noisy test inputs} & \emph{noisy test inputs} \\
        \hline
        MSE              & \Weak & \Good & \Weak & \Weak \\
        $\ell_1$         & \NA   & \Weak & \Weak & \Weak \\
        Huber            & \Good & \Good & \Good & \Weak \\
        Robust $\chi^2$/DRO & \Weak & \Mid  & \Weak & \Weak \\
        \hline
        Dist-TV          & \Weak & \Best & \Best & \Mid  \\
        Dist-KL          & \Weak & \Weak & \Good & \Weak \\
        Dist-JS          & \Weak & \Weak & \Good & \Weak \\
        WBM/OT           & \Best & \Mid  & \Good & \Best \\
    \end{tabular}
    \caption{\textbf{No single objective is most robust everywhere, but a distributional one is always among the most robust.} Qualitative summary of the robustness of each training objective under the four corruption regimes studied, condensed from Figs.~\ref{fig:ns_ot_divergences}--\ref{fig:elec4}. Pointwise and residual-space objectives (top) and distributional weak-matching objectives (bottom) are rated by their behaviour as the noise level increases, not by their clean-data fit; for instance, MSE and $\ell_1$ remain the most accurate objectives on clean Navier--Stokes and ETT data, respectively. Robust $\chi^2$/DRO is rated intermediate for Navier--Stokes with noisy test inputs because its behaviour there depends strongly on the uncertainty radius (Fig.~\ref{fig:ns_best_metric}). OT is not plotted in Fig.~\ref{fig:physio_zero_noise_losses} because of its near-zero error; its rating for physiological signals rests on Appendix~\ref{app:additional} (Fig.~\ref{fig:add_physio_clean}).}
    \label{fig:summary}
\end{figure}

\begin{figure}[htbp]
    \centering
    \small
    \setlength{\tabcolsep}{2pt}
    \renewcommand{\arraystretch}{1.35}
    \begin{tabular}{l|>{\centering\arraybackslash}p{2.7cm}>{\centering\arraybackslash}p{2.7cm}>{\centering\arraybackslash}p{2.7cm}>{\centering\arraybackslash}p{2.7cm}}
        & \textbf{Navier--Stokes} & \textbf{Navier--Stokes} & \textbf{Physiological} & \textbf{Electricity (ETT)} \\
        & \emph{noisy training targets} & \emph{noisy test inputs} & \emph{noisy test inputs} & \emph{noisy test inputs} \\
        \hline
        \multicolumn{5}{l}{\textbf{Factor 1 -- tail of the noise} \quad (Prop.~\ref{prop:budgets}, Cor.~\ref{cor:heavytail})} \\
        noise law            & \fact{Cauchy, $30\%$} & \fact{Cauchy} & \fact{Cauchy} & \fact{Cauchy} \\
        requirement          & \fact{bounded $a_D$} & \fact{bounded $a_D$} & \fact{bounded $a_D$} & \fact{bounded $a_D$} \\
        excluded             & \avoid{MSE/$\chi^2$/KL} & \avoid{MSE/$\chi^2$/KL} & \avoid{MSE/$\chi^2$} & \avoid{MSE/$\chi^2$/KL} \\
        \hline
        \multicolumn{5}{l}{\textbf{Factor 2 -- geometry of the output} \quad (Prop.~\ref{prop:softmax}, Lemma~\ref{lem:centering}, Prop.~\ref{prop:blindness})} \\
        output type          & \fact{signed field} & \fact{signed field} & \fact{4 pos.\ scalars} & \fact{std.\ series} \\
        softmax mask         & \avoid{blind to $-$lobe} & \meh{range-dep.} & \alt{faithful, $d{=}4$} & \meh{drops level} \\
        TV $\approx$ / KL, JS $\approx$ & \fact{--} & \fact{ctr.\ $\ell_1$ / MSE} & \fact{all alike} & \fact{ctr.\ $\ell_1$ / MSE} \\
        \hline
        \multicolumn{5}{l}{\textbf{Factor 3 -- where the noise enters} \quad (Props.~\ref{prop:envelope}, \ref{prop:pairing}; Sec.~\ref{app:geo:test})} \\
        entry point          & \fact{labels} & \fact{inputs} & \fact{inputs} & \fact{inputs} \\
        invariance that helps & \alt{pairing ($W_1$)} & \alt{DC-inv.\ (TV)} & \alt{DC-inv.\ (TV)} & \alt{pairing ($W_1$)} \\
        clean fit matters    & \fact{no} & \fact{yes} & \fact{yes} & \fact{yes} \\
        \hline
        \multicolumn{5}{l}{\textbf{Resulting choice of $\mathcal D$}} \\
        recommended          & \pick{WBM/OT} & \pick{Dist-TV} & \pick{Dist-TV} & \pick{WBM/OT} \\
        acceptable           & \alt{Huber} & \alt{Huber, MSE} & \alt{JS/KL/OT} & \alt{Dist-TV} \\
        avoid                & \avoid{TV/KL/JS (fit)} & \avoid{$\ell_1$/KL/JS} & \avoid{MSE/$\ell_1$/$\chi^2$} & \avoid{KL/JS/$\chi^2$} \\
    \end{tabular}
    \caption{\textbf{Three factors select the discrepancy; applied to the four corruption regimes they reproduce the empirical ranking of Fig.~\ref{fig:summary}.} Factor~1 (noise tail) fixes the admissible set to losses with bounded influence. Factor~2 (output geometry) decides whether the softmax representation is a faithful prior (positive, profile-like outputs) or a blind one (signed fields) and, through the centering lemma, sorts TV with $\ell_1$ and KL/JS with MSE. Factor~3 (entry point) decides whether pairing invariance ($W_1$) or common-mode invariance (TV) is the useful one and whether clean-data fit must be weighed against sensitivity. Grey cells are facts about the setting; teal, light-teal, yellow and red cells are the recommended, acceptable, conditional and excluded objectives (DC-inv.: common-mode invariance; ctr.: mean-centred) (colour scale as in Fig.~\ref{fig:summary}).}
    \label{fig:selection}
\end{figure}

\paragraph{Trade-offs and outlook.}
Each design choice in this work trades generality for improved performance or reduced cost, opening concrete directions for future research. The flexibility of the framework is precisely what allows it to adapt to fluid fields, waveforms, and time series alike; the counterpart is that the most effective geometry must currently be chosen for each setting, and that robustness under heavy-tailed noise comes at the expense of a modest loss of clean-data accuracy. This trade-off between robustness and efficiency on clean data is, however, a fundamental and expected one \citep{huberronchetti2009robust}. Because the influence operator of Table~\ref{tab:influence} already predicts how each discrepancy propagates a given noise structure, it provides a natural starting point for selecting the discrepancy. On the theoretical side, we deliberately chose a first-order analysis, which yields closed-form influence operators for every loss we considered at the price of assuming finite-variance noise and, for transport-based losses, a locally constant transport plan (Appendix~\ref{app:scaling}). That the qualitative trends it predicts persist under Cauchy noise, which lies beyond these assumptions, suggests that the underlying mechanism is more general than the analysis, and motivates extending it to infinite-variance noise and larger perturbations. On the computational side, we used exact optimal transport, whose $\mathcal{O}(B^3)$ cost grows with the batch size $B$ but not with the -- often much larger -- spatial resolution $d$, making it well suited to the high-resolution fields that matter most in scientific computing; where larger batches are needed, entropic (Sinkhorn) relaxation \citep{cuturi2013sinkhorn, peyre2019computational} reduces this cost at the expense of a smoothed approximation (measured per-step costs are reported in Appendix~\ref{app:sensitivity}). Likewise, the softmax representation that makes the divergence-based losses simple and linear in $d$ is less natural for signed fields such as vorticity, inviting representation maps tailored to each output type. Finally, we held the architecture fixed within each application to demonstrate the effect of the training objective, and evaluated on intermittent, structured, and heavy-tailed corruption. Broader architecture sweeps, larger clinical cohorts, and more missingness patterns are natural next steps. 

\paragraph{Conclusion.}
Neural operators trained to fit each noisy measurement individually inherit the corruption in their data; trained instead to match the distribution of a batch of predictions to that of the observations, they become markedly more robust to the heavy-tailed, correlated noise that real instruments produce. This robustness requires no denoising stage, no clean reference data, and no change of architecture, yet the right distributional geometry depends on the data type and on where noise enters the pipeline. Robust operator learning should therefore be approached as the selection of an appropriate distributional geometry, rather than a commitment to a fixed loss or a correction applied after training. Automating this selection, or adapting $\mathcal{D}$ during training, is a natural next step toward reliable inference from imperfect scientific and physiological measurements.

\section*{Methods}

\subsection*{Efficient computation and scalability of distributional weak matching}

Our distributional weak matching framework relies on various probability metrics to match the ground-truth batch empirical measures to the predicted ones. We detail their efficient computation and incurred computational complexity below.
Throughout, let a mini-batch of model outputs (resp.\ targets) be $\{x_i\}_{i=1}^{B}$ (resp.\ $\{y_i\}_{i=1}^{B}$), where each $x_i,y_i\in\mathbb{R}^{d}$ is obtained by flattening the spatial (or temporal--feature) dimensions of the corresponding field. For divergence-based metrics we convert each sample into a discrete probability vector via a softmax map
\[
p_i=\mathrm{softmax}(x_i),\qquad
q_i=\mathrm{softmax}(y_i)\in\Delta^{d-1},
\]
which is differentiable and numerically stable under a small clamp. All operations below are therefore linear in the ambient dimension $d$ once the discrete measures are formed, and scale naturally with batch size $B$ and resolution.

\paragraph{Distributional total variation.}
The (discrete) total variation between $p_i$ and $q_i$ admits the closed form
\[
\mathrm{TV}(p_i,q_i)
=\tfrac12\|p_i-q_i\|_1
=\tfrac12\sum_{j=1}^{d}|p_{ij}-q_{ij}|.
\]
Averaging over the batch yields the training loss
$\mathcal{L}_{\mathrm{TV}}=\frac1B\sum_{i=1}^{B}\mathrm{TV}(p_i,q_i)$.
Evaluating this expression requires only an elementwise absolute difference and a reduction, hence $\mathcal{O}(Bd)$ time and $\mathcal{O}(Bd)$ memory. TV introduces no coupling across batch elements and is fully parallelizable on GPUs, making it an inexpensive distributional baseline even at high spatial resolution.

\paragraph{Optimal transport metrics.}
Optimal transport \citep{villani2009optimal, peyre2019computational} provides a geometric weak matching between the predicted and ground-truth \emph{batch} empirical measures
\[
\mu_B=\tfrac1B\sum_{i=1}^{B}\delta_{x_i},
\qquad
\nu_B=\tfrac1B\sum_{i=1}^{B}\delta_{y_i}.
\]
We use the $1$-Wasserstein (earth-mover) cost with ground metric $c(x,y)=\|x-y\|_1$. Forming the pairwise cost matrix $M\in\mathbb{R}^{B\times B}$ via
$M_{ik}=\|x_i-y_k\|_1$ costs $\mathcal{O}(B^2d)$. The exact EMD coupling $\pi^\star$ is then obtained by a network-simplex (or equivalent) LP solver,
\[
W_1(\mu_B,\nu_B)=\min_{\pi\in\Pi(\mu_B,\nu_B)}\langle\pi,M\rangle,
\]
which has cubic complexity $\mathcal{O}(B^3)$ in the batch size (independent of $d$ once $M$ is available). We normalize the transport cost by the $\ell_1$ magnitude of the targets to keep the scale comparable across datasets. When larger batches are required, the same construction admits entropic regularization (Sinkhorn) \citep{cuturi2013sinkhorn}, reducing the transport solve to $\mathcal{O}(B^2T)$ matrix--vector iterations for $T$ Sinkhorn steps, at the expense of a smoothed approximation to $W_1$. This batch-level use of an optimal transport discrepancy is conceptually related to Wasserstein generative adversarial training, which likewise replaces pointwise matching with distributional matching under the earth-mover distance \citep{arjovsky2017wasserstein}. In our experiments we use exact EMD on moderate batch sizes, which remains practical because the cubic term depends only on $B$, not on the high-dimensional field or signal resolution $d$.

\paragraph{Distributional KL divergence.}
With the same softmax embeddings $(p_i,q_i)$, the Kullback--Leibler divergence
\[
\mathrm{KL}(p_i\|q_i)
=\sum_{j=1}^{d}p_{ij}\bigl(\log p_{ij}-\log q_{ij}\bigr)
\]
is evaluated pointwise and averaged over the batch. As for TV, this is an $\mathcal{O}(Bd)$ streaming reduction with no cross-sample coupling. Softmax and the subsequent log-ratios are standard GPU primitives, so KL incurs essentially the same asymptotic cost as a pointwise loss, while still matching distributions rather than point values.

\paragraph{Distributional Jensen--Shannon divergence.}
The Jensen--Shannon divergence is the symmetrized, bounded companion of KL on the same softmax embeddings,
\[
\mathrm{JS}(p_i,q_i)=\tfrac12\,\mathrm{KL}(p_i\|m_i)+\tfrac12\,\mathrm{KL}(q_i\|m_i),
\qquad m_i=\tfrac12(p_i+q_i),
\]
with $0\le\mathrm{JS}\le\log 2$, and the training loss is the batch average $\mathcal{L}_{\mathrm{JS}}=\frac1B\sum_{i=1}^{B}\mathrm{JS}(p_i,q_i)$. It is computed as two KL terms against the mixture $m_i$, so its cost, memory footprint and parallelism are identical to those of KL, $\mathcal{O}(Bd)$ with no cross-sample coupling; unlike KL it is finite whenever $p_i$ and $q_i$ have disjoint support, which the softmax clamp otherwise has to guarantee.

Overall, TV, KL and JS scale linearly in both batch size and ambient dimension and are therefore essentially free relative to the forward/backward pass of the underlying neural operator. Exact OT is the only metric whose leading cost is cubic in $B$; by transporting in the batch index rather than over the full spatial grid, and by optionally replacing EMD with Sinkhorn, the framework remains scalable to the high-dimensional regimes considered in our PDE and time-series experiments. 

\paragraph{Baselines.}
We compare the four weak-matching objectives above against four baselines that share the same architecture, optimizer and data pipeline and differ only in the discrepancy $\mathcal D$. Writing $r_i=x_i-y_i\in\mathbb{R}^{d}$ for the residual of sample $i$ and $\bar\ell=\frac{1}{Bd}\sum_{i,j}\ell(r_{ij})$ for a coordinate-wise average, the \emph{pointwise} baselines are
\[
\mathcal{L}_{\mathrm{MSE}}=\overline{r^{2}},\qquad
\mathcal{L}_{\ell_1}=\overline{|r|},\qquad
\mathcal{L}_{\mathrm{Huber}}=\overline{h_\delta(r)},\quad
h_\delta(t)=\begin{cases}\tfrac12t^{2}, & |t|\le\delta,\\ \delta\bigl(|t|-\tfrac12\delta\bigr), & |t|>\delta,\end{cases}
\]
with $\delta=1$ unless stated otherwise. Each is an $\mathcal{O}(Bd)$ reduction with no coupling across coordinates or samples; their gradients $2r$, $\operatorname{sgn}(r)$ and $\operatorname{clip}(r,\pm\delta)$ are, respectively, unbounded, bounded and bounded, which is the property that governs their behaviour under heavy-tailed noise (Appendix~\ref{app:geometry}).

The fourth baseline is \emph{residual-space distributionally robust training} (robust $\chi^2$/DRO), which does not change the geometry of the discrepancy but instead reweights the squared residuals adversarially within a $\chi^2$-ball around the empirical residual distribution. With $z_k=r_{k}^{2}$ indexed over the $N=Bd$ residual coordinates of the batch and the uniform distribution $\mathbf{1}/N$ on them,
\begin{align*}
\mathcal{L}_{\chi^2}
&=\max_{w\in\Delta^{N-1}}\Bigl\{\sum_{k=1}^{N}w_kz_k\;:\;\tfrac12\bigl\|Nw-\mathbf 1\bigr\|_2^{2}\le\varrho\Bigr\}
+\tfrac12\,\lambda\,\|w^\star\|_2^{2}\\
&=\min_{\eta\in\mathbb{R}}\;\Bigl\{\eta+\sqrt{2\varrho\,\bigl(1+\tfrac{1}{N}\bigr)}\;\bigl\|(z-\eta\mathbf 1)_+\bigr\|_2\Bigr\}
+\tfrac12\,\lambda\,\|w^\star\|_2^{2},
\end{align*}
where the second expression is the standard dual~\citep{namkoong2017variance}, $\varrho>0$ is the uncertainty radius, and $w^\star_k\propto(z_k-\eta^\star)_+$ are the optimal weights. The last term is a ridge penalty ($\lambda=0.5$) that keeps the inner maximization strongly concave and prevents the weights from collapsing onto a single coordinate. Expanding the dual at small $\varrho$ gives $\mathcal{L}_{\chi^2}\approx\overline{r^{2}}+\sqrt{2\varrho\operatorname{Var}(r^{2})}$: the objective is the MSE plus a variance penalty on the squared residuals, so its gradient is $2\,w^\star\odot r$ with weights that are non-decreasing in $|r_k|$. Because the reweighting is confined to residual space, it remains local in the sense of the Introduction: it couples neither coordinates nor samples through a geometric discrepancy, and under contamination it upweights precisely the residuals that the corrupted targets produce. We sweep $\varrho\in\{0.01,1,2,20,50\}$ in Fig.~\ref{fig:ns_ot_robust} and compare several radii in Fig.~\ref{fig:ns_best_metric}; the physiological and electricity experiments use a single radius, $\varrho=0.5$. Solving the one-dimensional dual by bisection costs $\mathcal{O}(N\log(1/\epsilon))$ per step, so the baseline has the same asymptotic cost as the pointwise losses; in our implementation it is nonetheless the slowest objective per step (Appendix~\ref{app:sensitivity}).

\subsection*{Training via differentiable optimization}

All models are trained by mini-batch stochastic gradient descent on a GPU (Algorithm~\ref{alg:wbm}). Pointwise losses (MSE, $\ell_1$, Huber) reduce over all coordinates. Divergence-based weak-matching losses first map each vector to a discrete probability measure on the $d$ spatial sites via a numerically clamped softmax,
\[
p_i=\mathrm{softmax}(x_i),\qquad q_i=\mathrm{softmax}(y_i),
\]
and then evaluate TV, KL, or JS between $(p_i,q_i)$ with a batch average. The Wasserstein (WBM/OT) objective instead treats the $B$ flattened predictions and $B$ targets as atomic empirical measures on $\mathbb{R}^{d}$, builds the pairwise $\ell_1$ cost matrix $M_{ik}=\|x_i-y_k\|_1$, and solves the earth-mover's distance with a network-simplex EMD solver. The resulting coupling is detached from the computational graph, so gradients flow only through the cost matrix; the transport cost is normalized by the $\ell_1$ magnitude of the targets to stabilize the scale across datasets. Robust $\chi^2$ training uses the dual formulation given above with uncertainty radius $\varrho$ and ridge regularization $\lambda=0.5$. Optimization uses AdamW with a multiplicative StepLR schedule; the checkpoint with best validation MAE is retained for testing. Random seeds are fixed for data shuffling and noise generation to ensure reproducibility.

\begin{algorithm}[htbp]
\caption{Distributional weak-matching training step}
\label{alg:wbm}
\begin{algorithmic}[1]
\Require mini-batch of inputs $\{u_i\}_{i=1}^{B}$, (possibly noisy) targets $\{\tilde{v}_i\}_{i=1}^{B}$, operator $\mathcal{G}_\theta$, discrepancy $\mathcal{D}$, learning rate $\eta$
\State $x_i \gets \mathcal{G}_\theta(u_i)$ for $i=1,\dots,B$ \Comment{forward pass}
\If{$\mathcal{D}\in\{\mathrm{TV},\mathrm{KL},\mathrm{JS}\}$}
  \State $p_i \gets \mathrm{softmax}(x_i)$,\quad $q_i \gets \mathrm{softmax}(\tilde v_i)$ \quad for $i=1,\dots,B$
  \State $\mathcal{L} \gets \frac{1}{B}\sum_{i=1}^{B} \mathcal{D}(p_i,q_i)$
\ElsIf{$\mathcal{D}=W_1$}
  \State $M_{ik} \gets \|x_i-\tilde v_k\|_1$ for $i,k=1,\dots,B$
  \State $\pi^\star \gets \arg\min_{\pi\in\Pi(\mu_B,\nu_B)} \langle\pi,M\rangle$ \Comment{network-simplex EMD, or Sinkhorn}
  \State $\mathcal{L} \gets \langle\pi^\star,M\rangle$, normalized by $\|\tilde v\|_1$ \Comment{$\pi^\star$ detached from the graph}
\EndIf
\State $\theta \gets \theta - \eta\,\nabla_\theta \mathcal{L}$ \Comment{AdamW step}
\end{algorithmic}
\end{algorithm}

\subsection*{Realistic noise generation}

To emulate sensor corruption without assuming clean paired replicates, we inject additive noise before min--max normalization of PDE fields (or directly on raw physiological waveforms). Let $\xi$ denote a noise field of the same shape as the signal. We focus on \emph{correlated noise} by forming a structured field $E=AB$, where $A$ has i.i.d.\ Gaussian or Cauchy entries and $B$ has i.i.d.\ uniform entries on $[0,1]$; the matrix product induces spatial dependence across pixels. The corrupted observation is $x+\sigma E$ (or $y+\sigma E$ when labels are corrupted), with intensity $\sigma$ swept experimentally. Corruption is applied only to a random subset of samples: a seeded Bernoulli gate retains clean samples with probability $0.7$ and corrupts the remaining $30\%$, matching intermittent sensor faults (the visual comparison of Fig.~\ref{fig:ns_vis} uses a higher corruption fraction, $\rho=0.75$). For physiological waveforms we additionally consider signal-scaled Cauchy noise $x+\sigma\,\mathrm{std}(x)\,\xi$ so that the relative corruption is comparable across patients. All generators are seeded per sample index, yielding deterministic, reproducible noise realizations across runs.

\subsection*{Why pre-processing is not enough}

Scientific measurements are routinely filtered or denoised before a model is trained on them. Such pre-processing can improve the training data, but it cannot determine the noise that a deployed operator will encounter. Noise at test time varies with the sensor, the subject and the environment, and neither its type nor its intensity is generally known in advance. Our experiments make this gap explicit. The electricity models are trained on denoised series and the physiological models on clean waveforms, which is the best outcome that pre-processing of the training data could achieve; yet for most training objectives the error still grows markedly once the test inputs are corrupted (Figs.~\ref{fig:elec1}--\ref{fig:elec4} and~\ref{fig:physio_clean_corr}). Clean training data therefore do not, by themselves, produce a robust operator.
\\ \ \\
Applying the same pre-processing at deployment does not close the gap, because every filter encodes an assumption about the noise it removes. Kalman filtering relies on a specified dynamics and noise model \citep{kalman1960new}, wavelet shrinkage on a noise level and a basis in which the signal is sparse \citep{donoho1994ideal}, and learned denoisers on the corruptions seen during their own training \citep{zhang2017beyond}. When the test noise departs from these assumptions, the filter can leave much of it in place or remove part of the signal. Averaging, for instance, reduces the spread of independent Gaussian perturbations, but leaves the scale of independent Cauchy perturbations unchanged; a median filter suppresses isolated spikes, but not disturbances that are correlated across its window. Whatever error remains is then passed to an operator that was never trained to tolerate it. Pre-processing remains useful when the noise is well characterized and stable, but it cannot guarantee robustness when the noise is unknown or changes after training. This motivates building robustness into the learned operator itself, as distributional weak matching does, rather than delegating it to a separate stage that must anticipate the noise.

\subsection*{Selection of neural operator networks}

We instantiate the framework with architecture families matched to each modality, keeping the training objective as the sole experimental factor whenever possible. For 2D PDE operators we use the state-of-the-art Convolutional Neural Operators (CNOs) \citep{raonic2023convolutional}, which combine U-Net-style multiscale convolutions with anti-aliased resampling and are designed to be approximately discretization invariant; all PDE runs share the same CNO-2D configuration ($64{\times}64$ grids, three scales, residual depths $(4,6)$, channel multiplier $32$). For arterial hemodynamics we use a dual-head 1D CNO: each pressure channel is encoded by a separate 1D CNO trunk, and the concatenated latent features are mapped by a small feed-forward head to the four scalar descriptors. For electricity forecasting we adopt ModernTCN \citep{luo2024moderntcn} with the authors' recommended hyperparameters on the ETT benchmarks, changing only the training loss. This design isolates the effect of distributional weak matching from architectural confounding: the same backbone is retrained under MSE, $\ell_1$, Huber, robust $\chi^2$, KL, JS, TV, and OT/WBM, and evaluated under identical noise schedules.

\section*{Acknowledgments}
This work was supported by the Swiss National Science Foundation under grant No. 212876. We acknowledge computational resources from the Swiss National Supercomputing Centre CSCS. We thank Faisal Amlani for his valuable feedback and interesting discussions.

\bibliographystyle{abbrv}
\bibliography{Biblio}

\appendix

\newpage
\section{Detailed Discussion of Related Works} \label{app:drawbacks}

Classical robust regression and statistical filtering methods suffer from several drawbacks that limit their applicability to modern operator learning settings. Robust losses such as the Huber loss \cite{huber1964robust} operate pointwise, penalizing deviations at each discretization node independently, an approach that implicitly assumes noise corrupts each output coordinate in isolation and offers no natural mechanism for capturing structured or correlated corruption, such as spatially or temporally correlated sensor noise, which is pervasive in real measurement pipelines. Statistical temporal filters, in turn, are limited in both scalability and expressive power: the Kalman filter \cite{kalman1960new} assumes a linear dynamics model and Gaussian noise, ill-suited to the nonlinear behavior of real physical systems, and even when this assumption is relaxed via extended or ensemble variants \cite{evensen1994sequential}, exact inference requires propagating and inverting a $d \times d$ state-covariance matrix at every time step, incurring $O(d^3)$ cost per step in the spatial dimension $d$ and hence $O(T \cdot d^3)$ over a trajectory of $T$ time steps, while remaining limited to linearized dynamics. Particle filters, though able to handle nonlinear, non-Gaussian dynamics, require a number of particles that grows exponentially with $d$ to avoid weight degeneracy, a phenomenon rigorously characterized as a curse of dimensionality in high-dimensional sequential Monte Carlo \cite{bengtsson2008curse, snyder2008obstacles}.

Denoising methods, whether based on fixed transform-domain representations or on learned deep neural networks, face a related but distinct set of limitations. Transform-domain approaches such as wavelet shrinkage \cite{donoho1994ideal} rely on sparsity in a fixed, pre-specified basis whose tensor-product extensions fail to capture cross-dimensional correlation structure at scale, while scaling exponentially in the spatial dimension. Deep learning-based denoisers \cite{zhang2017beyond, ronneberger2015unet} avoid this rigidity and the poor computational scaling of classical filters, but remain constrained in ways of major importance for operator learning: they are typically trained and evaluated on a fixed grid or resolution, lacking the discretization-invariance central to neural operator architectures, and are trained with the same pointwise, fixed-noise-model losses discussed above, inheriting their inability to adapt to structured or unfamiliar corruption. Moreover, standard supervised deep denoisers require paired clean and noisy training data, an assumption that is typically violated in scientific and biomedical settings where no ground-truth clean signal is available in the first place; self-supervised alternatives developed to circumvent this requirement, such as Noise2Noise \cite{lehtinen2018noise2noise}, instead assume access to multiple noisy observations of the same underlying instance or state, which is similarly unavailable in the practical settings we consider. Both classical and learned denoisers are further typically developed under sub-Gaussian noise assumptions, and so fail to address the pervasive heavy-tailed setting. 
More fundamentally, all such methods treat denoising as a separate preprocessing stage, decoupled from the downstream learning task, incurring additional computational cost and risking the propagation of denoising errors into the operator learning pipeline rather than addressing robustness within the training process itself. In this work, we avoid this decoupling altogether, directly incorporating robustness into the operator learning framework so that the resulting models are robust to various types of independent and structured noise or misalignment by design, without requiring a separate denoising or filtering stage.

\section{Scaling of Distributional Losses} \label{app:scaling}

From a theoretical perspective, the natural question that arises is: what makes one weak matching operator more robust than another? The unified perturbation results below give a principled answer: robustness is governed by the composition of
\begin{itemize}[noitemsep]
    \item the geometry induced by the representation map $T$ (through its Jacobian),
    \item the local sensitivity of the discrepancy $D$ (through its gradient),
    \item the covariance structure of the perturbation.
\end{itemize}

\begin{proposition}[First-order perturbation of Distributional Weak Matching]
\label{thm:first_order_dwm}
Let $\mathcal{X}$ and $\mathcal{Y}$ be Banach spaces, let $T:\mathcal{X}\rightarrow\mathcal{P}$ be a Fréchet differentiable representation operator mapping outputs to a statistical representation $\mathcal{P}$ (e.g.\ probability simplex, histogram, kernel density estimate), and let $D:\mathcal{P}\times\mathcal{P}\rightarrow\mathbb{R}$ be Fréchet differentiable with respect to its first argument. For two outputs $u,v\in\mathcal{X}$, define the Distributional Weak Matching loss $L_D(u,v)=D(T(u),T(v))$, and consider a perturbation $u_\sigma=u+\sigma h$, where $h\in\mathcal{X}$. Then
\[
L_D(u_\sigma,v)
=
L_D(u,v)
+
\sigma
\left\langle
\nabla_1 D(T(u),T(v)),\,
DT(u)h
\right\rangle
+
o(\sigma),
\]
where $DT(u)$ denotes the Fréchet derivative of $T$ at $u$.
\end{proposition}

\begin{proof}
Since $T$ is Fréchet differentiable, $T(u+\sigma h)=T(u)+\sigma DT(u)h+o(\sigma)$. Letting $p=T(u)$ and $q=T(v)$, this reads $T(u+\sigma h)=p+\sigma DT(u)h+o(\sigma)$. Since $D$ is Fréchet differentiable in its first argument,
\[
D(p+\delta,q)
=
D(p,q)
+
\left\langle
\nabla_1 D(p,q),
\delta
\right\rangle
+
o(\|\delta\|).
\]
Substituting $\delta=\sigma DT(u)h+o(\sigma)$ gives
\[
L_D(u_\sigma,v)
=
L_D(u,v)
+
\sigma
\left\langle
\nabla_1D(T(u),T(v)),\,
DT(u)h
\right\rangle
+
o(\sigma).
\qedhere
\]
\end{proof}

\begin{corollary}[Random perturbations]
\label{cor:variance}
Assume $h=\varepsilon$, where $\mathbb{E}[\varepsilon]=0$ and $\operatorname{Cov}(\varepsilon)=\Sigma$. Suppose the Fréchet derivative admits the matrix representation $DT(u)=J_T$, and define $g_D=\nabla_1D(T(u),T(v))$. Then
\[
L_D(u+\sigma\varepsilon,v)
=
L_D(u,v)
+
\sigma A_1
+
o(\sigma),
\qquad
\text{where}
\quad
A_1
=
g_D^T
J_T
\varepsilon.
\]
Moreover,
\[
\boxed{
\operatorname{Var}(A_1)
=
g_D^T
J_T
\Sigma
J_T^T
g_D.
}
\]
\end{corollary}

\begin{proof}
The first-order coefficient is $A_1=g_D^TJ_T\varepsilon$. Since $\mathbb E[\varepsilon]=0$, its expectation vanishes. Using the covariance identity $\operatorname{Var}(a^TX)=a^T\operatorname{Cov}(X)\,a$ with $a=J_T^Tg_D$ yields
\[
\operatorname{Var}(A_1)
=
g_D^TJ_T
\Sigma
J_T^T
g_D.
\qedhere
\]
\end{proof}

\begin{corollary}[Mean squared error]
For the squared loss $D(p,q)=\|p-q\|_2^2$ with $T(u)=u$, we have $J_T=I$ and $g_D=2(p-q)$. Therefore $A_1=2(p-q)^T\varepsilon$, and
\[
\boxed{
\operatorname{Var}(A_1)
=
4(p-q)^T
\Sigma
(p-q).
}
\]
\end{corollary}

\begin{corollary}[Kullback--Leibler divergence]
Let $D_{KL}(p\|q)=\sum_i p_i\log\frac{p_i}{q_i}$ with $T(u)=\operatorname{softmax}(u)$. Then $g_D=\log\frac{p}{q}+\mathbf1$. Consequently,
\[
A_1
=
\left(
\log\frac{p}{q}
+\mathbf1
\right)^T
J_T
\varepsilon,
\qquad
\text{and}
\qquad
\boxed{
\operatorname{Var}(A_1)
=
g_D^T
J_T
\Sigma
J_T
g_D.
}
\]
\end{corollary}

\begin{corollary}[Distributional Total Variation]
Let $T(u)=\operatorname{softmax}(u)$ and $D(p,q)=\frac12\|p-q\|_1$, and assume $p_i\neq q_i$ for every component. Then
\[
g_D
=
\frac12
\operatorname{sgn}(p-q)
\qquad
\text{and}
\qquad
J_T
=
\operatorname{diag}(p)-pp^T.
\]
Hence
\[
A_1
=
\frac12
\operatorname{sgn}(p-q)^T
J_T
\varepsilon,
\qquad
\text{with}
\qquad
\boxed{
\operatorname{Var}(A_1)
=
\frac14
\operatorname{sgn}(p-q)^T
J_T
\Sigma
J_T
\operatorname{sgn}(p-q).
}
\]
\end{corollary}

\begin{corollary}[Wasserstein Batch Matching with $W_1$]
Assume the optimal transport plan $P=(P_{ij})$ remains unchanged under sufficiently small perturbations. Then
\[
A_1
=
\sum_{ij}
P_{ij}
\operatorname{sgn}(r_{ij})
\varepsilon_i
\qquad
\text{and}
\qquad
\operatorname{Var}(A_1)
=
\tau^2
\sum_i
\left(
\sum_j
P_{ij}
\operatorname{sgn}(r_{ij})
\right)^2.
\]
\end{corollary}

\begin{proof}
Using $|r+\sigma\varepsilon|=|r|+\sigma\operatorname{sgn}(r)\varepsilon+O(\sigma^2)$, the perturbed loss becomes
\[
L(\sigma)
=
L(0)
+
\sigma
\sum_{ij}
P_{ij}
\operatorname{sgn}(r_{ij})
\varepsilon_i
+
O(\sigma^2).
\]
Hence
\[
A_1
=
\sum_i
\left(
\sum_j
P_{ij}
\operatorname{sgn}(r_{ij})
\right)
\varepsilon_i,
\]
and applying $\operatorname{Var}\left(\sum_i a_i\varepsilon_i\right)=\tau^2\sum_i a_i^2$ completes the proof.
\end{proof}

\begin{corollary}[Wasserstein Batch Matching with $W_2$]
Assume the optimal transport plan $P=(P_{ij})$ is locally constant. Then
\[
A_1
=
2
\sum_{ij}
P_{ij}
r_{ij}
\varepsilon_i
\qquad
\text{and}
\qquad
\operatorname{Var}(A_1)
=
4\tau^2
\sum_i
\left(
\sum_j
P_{ij}
r_{ij}
\right)^2.
\]
\end{corollary}

\begin{proof}
Since $(r+\sigma\varepsilon)^2=r^2+2\sigma r\varepsilon+O(\sigma^2)$, we obtain
\[
L(\sigma)
=
L(0)
+
2\sigma
\sum_{ij}
P_{ij}
r_{ij}
\varepsilon_i
+
O(\sigma^2).
\]
Hence
\[
A_1
=
2
\sum_i
\left(
\sum_j
P_{ij}
r_{ij}
\right)
\varepsilon_i,
\]
and the variance identity immediately yields
\[
\operatorname{Var}(A_1)
=
4\tau^2
\sum_i
\left(
\sum_j
P_{ij}
r_{ij}
\right)^2.
\qedhere
\]
\end{proof}

\paragraph{Summary of scaling analysis.}
Let
\[
\tilde y_i = y_i+\sigma\varepsilon_i,
\qquad
\mathbb{E}[\varepsilon_i]=0,
\qquad
\operatorname{Var}(\varepsilon_i)=\tau^2,
\]
where $\sigma$ controls the noise magnitude and $\tau^2$ is the
variance of the unit-scale perturbation. For pointwise losses, define
$r_i=y_i-\hat y_i$, while for WBM define the pairwise residual
$r_{ij}=y_i-\hat y_j$. Table~\ref{tab:influence} summarizes the scaling of the different weak matching operators in terms of noise and prediction residual.

\begin{table}[htbp]
\centering
\renewcommand{\arraystretch}{1.8}
\begin{tabular}{|l|>{$}c<{$}|>{$}c<{$}|>{$}c<{$}|}
\hline
\textbf{Loss}
&
\textbf{Influence}
&
\textbf{First-order coefficient}
&
\textbf{Variance}
\\
\hline
\texttt{MSE}
&
2r
&
\displaystyle
2\sum_i r_i\varepsilon_i
&
\displaystyle
4\tau^2\sum_i r_i^2
\\
\hline
\texttt{Dist-TV}
&
\operatorname{sgn}(r)
&
\displaystyle
\sum_i\operatorname{sgn}(r_i)\varepsilon_i
&
\displaystyle
n\tau^2
\\
\hline
\texttt{Dist-KL}
&
\displaystyle
\log\frac pq+\mathbf1
&
\displaystyle
\left(\log\frac pq+\mathbf1\right)^T
J_{\rm sm}\varepsilon
&
\displaystyle
\tau^2
\left(\log\frac pq+\mathbf1\right)^T
J_{\rm sm}^{2}
\left(\log\frac pq+\mathbf1\right)
\\
\hline
\texttt{WBM-}$W_1$
&
P\,\operatorname{sgn}(r)
&
\displaystyle
\sum_{ij}
P_{ij}\operatorname{sgn}(r_{ij})\varepsilon_i
&
\displaystyle
\tau^2
\sum_i
\left(
\sum_j
P_{ij}\operatorname{sgn}(r_{ij})
\right)^2
\\
\hline
\texttt{WBM-}$W_2$
&
2Pr
&
\displaystyle
2\sum_{ij}
P_{ij}r_{ij}\varepsilon_i
&
\displaystyle
4\tau^2
\sum_i
\left(
\sum_j
P_{ij}r_{ij}
\right)^2
\\
\hline
\end{tabular}
\caption{First-order perturbation coefficients induced by different Distributional Weak Matching losses. Each loss is characterized by a distinct influence operator governing the propagation of additive perturbations.}
\label{tab:influence}
\end{table}

\section{Geometry of Distributional Weak Matching: Which Geometry for Which Noise}
\label{app:geometry}

Appendix~\ref{app:scaling} shows that every weak-matching loss propagates an additive perturbation through its own influence operator. Here we extract from that result the geometric principles that decide \emph{which} discrepancy is robust in \emph{which} setting. Throughout we write
\[
a_D \;:=\; J_T^{\!\top} g_D \;\in\;\mathbb{R}^d
\]
for the \emph{influence vector} of a loss $L_D(u,v)=D(T(u),T(v))$ in output space, so that the first-order coefficient of Corollary~\ref{cor:variance} is $A_1=\langle a_D,\varepsilon\rangle$ and $\operatorname{Var}(A_1)=a_D^{\top}\Sigma a_D$. We denote by $\Sigma=\sum_k\lambda_k w_kw_k^{\top}$ the spectral decomposition of the noise covariance, by $\Pi_\perp=I-\tfrac1d\mathbf 1\mathbf 1^{\top}$ the projection off constant fields, and by $\|\Sigma\|_{\max}=\max_{ij}|\Sigma_{ij}|$ the largest covariance entry. We distinguish two regimes: noise in the \emph{training targets} (Regime~A, Sections~\ref{app:geo:align}--\ref{app:geo:ot}) and noise in the \emph{test inputs} of a model trained on clean data (Regime~B, Section~\ref{app:geo:test}). A selection rule is given in Section~\ref{app:geo:rule}.

\subsection{The alignment principle}
\label{app:geo:align}

\begin{lemma}[Alignment principle]
\label{lem:alignment}
For any weak-matching loss,
\[
\operatorname{Var}(A_1)
=\bigl\|\Sigma^{1/2}a_D\bigr\|_2^{2}
=\sum_k\lambda_k\,\langle a_D,w_k\rangle^{2}.
\]
Consequently a loss is first-order robust to a noise structure $\Sigma$ if and only if its influence vector is \emph{short} or is \emph{nearly orthogonal to the leading eigenvectors of} $\Sigma$.
\end{lemma}

\begin{proof}
Immediate from $\operatorname{Var}(a^{\top}\varepsilon)=a^{\top}\Sigma a$ and the spectral decomposition of $\Sigma$.
\end{proof}

The lemma exposes exactly two routes to robustness, and every loss we study takes one of them: \emph{contraction} (keep $\|a_D\|$ small, uniformly in the data) or \emph{invariance} (place $a_D$ in a subspace that the noise does not excite). Pointwise $\ell_1$/Huber and Wasserstein matching take the first route; softmax-based divergences take both; MSE and robust $\chi^2$ take neither and, as we show next, actively \emph{align} $a_D$ with the noise.

\subsection{Bounded versus unbounded influence}
\label{app:geo:bounded}

\begin{definition}[Bounded influence]
A loss has \emph{bounded influence} if $\sup_{x,y}\|a_D(x,y)\|_1\le C_D$ for a constant $C_D$ independent of the residual, the noise level, and the ambient dimension $d$.
\end{definition}

\begin{proposition}[Influence budgets of the eight losses]
\label{prop:budgets}
With $r=x-y$ for pointwise losses and $p=\mathrm{softmax}(x)$, $q=\mathrm{softmax}(y)$ for divergence losses:
\begin{enumerate}[noitemsep,label=(\roman*)]
\item \textup{MSE:} $a=2r$ and \textup{robust $\chi^2$/DRO:} $a=2\,w(r)\odot r$ with $w_i$ non-decreasing in $|r_i|$. Neither is bounded; the DRO influence grows super-linearly in $|r_i|$.
\item \textup{$\ell_1$:} $a=\sgn(r)$, $\|a\|_\infty\le1$ but $\|a\|_1=d$. \textup{Huber:} $a=\operatorname{clip}(r,\pm\delta)$, $\|a\|_\infty\le\delta$. Both are bounded in $\ell_\infty$ but scale with $d$ in $\ell_1$.
\item \textup{Dist-TV:} $a_i=p_i\bigl(g_i-\bar g_p\bigr)$ with $g=\tfrac12\sgn(p-q)$, hence $|a_i|\le p_i$ and $\|a\|_1\le1$.
\item \textup{Dist-JS:} $\|a\|_1\le1+\log 2<2$.
\item \textup{Dist-KL:} $a_i=p_i\bigl(\log\tfrac{p_i}{q_i}-\mathrm{KL}(p\|q)\bigr)$, which is unbounded on the simplex (let $q_i\to0$ at fixed $p_i$); it is bounded only on profiles with bounded log-ratio, $\|a\|_1\le2\max_i|\log(p_i/q_i)|$.
\item \textup{WBM-$W_1$:} $a_i=\sum_jP_{ij}\sgn(x_i-\tilde y_j)$ with $\sum_jP_{ij}=1/B$, so $\|a_i\|_\infty\le1/B$ per sample.
\end{enumerate}
In particular TV and JS have \emph{dimension-free} influence budgets, $\ell_1$, Huber and $W_1$ have bounded but $d$-dependent budgets, and MSE, DRO and KL have none.
\end{proposition}

\begin{proof}
(i)--(ii) are read off the gradients. For (iii)--(v) use $J_{\rm sm}=\operatorname{diag}(p)-pp^{\top}$, so that $(J_{\rm sm}g)_i=p_i(g_i-\bar g_p)$ with $\bar g_p=\sum_jp_jg_j$. For TV, $g_i\in\{\pm\tfrac12\}$ gives $|g_i-\bar g_p|\le1$. For JS, $g_i=\tfrac12\log(p_i/m_i)$ with $m=\tfrac12(p+q)$ and $\bar g_p=\tfrac12\mathrm{KL}(p\|m)\le\tfrac12\log2$; using $p_i\log(m_i/p_i)\le m_i-p_i$ and $\sum_i(m_i-p_i)_+\le\tfrac12\|p-q\|_1\le1$ gives $\sum_ip_i|\log(p_i/m_i)|\le1+\log2$, hence $\|a\|_1\le\tfrac12(1+\log2)+\tfrac12\log2<2$. For KL, $\bar g_p=\mathrm{KL}(p\|q)+1$ and $p_i\log(p_i/q_i)\to\infty$ as $q_i\to0$. (vi) follows from $|\sgn(\cdot)|\le1$ and the marginal constraint on $P$.
\end{proof}

The influence budget is what matters under heavy tails:

\begin{corollary}[Finite gradient variance under heavy-tailed target noise]
\label{cor:heavytail}
Let the targets be $\tilde y=y+\sigma\varepsilon$ with $\varepsilon$ i.i.d.\ Cauchy (or any law without a second moment), and let the stochastic gradient be $\nabla_\theta L=(\partial x/\partial\theta)^{\top}a_D(x,\tilde y)$. For every loss with bounded influence, $\mathbb E\|\nabla_\theta L\|_2^2<\infty$ for all $\sigma$; for MSE and robust $\chi^2$, $\mathbb E\|\nabla_\theta L\|_2^2=\infty$ for every $\sigma>0$.
\end{corollary}

\begin{proof}
Bounded influence gives $\|a_D\|_1\le C_D$ (or $\|a_D\|_\infty\le C$) deterministically, so $\|\nabla_\theta L\|\le\|\partial x/\partial\theta\|\,\|a_D\|$ is bounded irrespective of $\varepsilon$. For MSE, $a=2(x-y-\sigma\varepsilon)$ contains $\varepsilon$ linearly, so its second moment is infinite; DRO weights only inflate it.
\end{proof}

\begin{proposition}[Attenuation, not corruption, for bounded pointwise influence]
\label{prop:attenuation}
Let $\varepsilon_i$ be symmetric with c.d.f.\ $F$. Then for $\ell_1$ regression
\[
\mathbb E\bigl[a_i(x,\tilde y)\bigr]=\mathbb E\bigl[\sgn(r_i-\sigma\varepsilon_i)\bigr]=2F\!\bigl(r_i/\sigma\bigr)-1,
\]
which has the sign of $r_i$ for every $\sigma$ and magnitude $\sim 2f(0)\,r_i/\sigma$ as $\sigma\to\infty$. For MSE, $\mathbb E[a]=2r$ exactly.
\end{proposition}

Geometrically, bounded losses confine the influence vector to a fixed ball; noise can move the current point but cannot push the gradient out of the ball, and by symmetry it cannot flip the sign of its coordinates. The expected gradient therefore keeps pointing toward the clean solution and merely shortens as $\sigma$ grows. MSE keeps the exact expected direction but pays with infinite variance (Corollary~\ref{cor:heavytail}): it is unbiased and useless. This is the mechanism behind the stability of Huber and $W_1$ under training-time corruption and the collapse of MSE (Fig.~\ref{fig:ns_ot_robust}).
\\ \ \\
\textbf{Remark.}

Under target noise the MSE influence vector is $a_{\rm MSE}=2(x-y)-2\sigma\varepsilon$: the noise is not merely propagated through the influence operator, it \emph{is} part of the influence vector. By Lemma~\ref{lem:alignment} this is the worst case. 
Under target noise $\tilde y=y+\sigma\varepsilon$, the cosine of the angle between the MSE influence vector and the noise satisfies $\cos\angle(a_{\rm MSE},\varepsilon)\to-1$ as $\sigma\to\infty$, so that $\operatorname{Var}(\langle a_{\rm MSE},\varepsilon'\rangle)$ for an independent copy $\varepsilon'$ grows as $4\sigma^2\varepsilon^{\top}\Sigma\varepsilon$. 

\subsection{The softmax representation: soft mask, common-mode invariance, and a centering lemma}
\label{app:geo:softmax}

\begin{proposition}[Geometry of the softmax Jacobian]
\label{prop:softmax}
Let $J_{\rm sm}=\operatorname{diag}(p)-pp^{\top}$. Then:
\begin{enumerate}[noitemsep,label=(\roman*)]
\item \textup{(Common-mode invariance)} $J_{\rm sm}\mathbf 1=0$ and $\mathbf 1^{\top}J_{\rm sm}=0$. Hence $a_D\perp\mathbf 1$ for every divergence loss, and $\operatorname{Var}(A_1)=a_D^{\top}(\Pi_\perp\Sigma\Pi_\perp)a_D$: the constant (DC) component of any noise field is invisible.
\item \textup{(Soft mask)} $(J_{\rm sm}g)_i=p_i(g_i-\bar g_p)$. The influence is supported where the predicted profile $p$ has mass; perturbations at sites with $p_i\approx0$ do not enter the loss.
\item \textup{(Contraction)} $0\preceq J_{\rm sm}\preceq(\max_ip_i)\,I$, so $\|a_D\|_2\le(\max_ip_i)\min_{c}\|g_D-c\mathbf 1\|_2$.
\end{enumerate}
\end{proposition}

\begin{proof}
(i) $J_{\rm sm}\mathbf 1=p-p(p^{\top}\mathbf 1)=0$; symmetry gives the row statement. (ii) Expand. (iii) $J_{\rm sm}$ is the covariance of a categorical variable, hence PSD, and $J_{\rm sm}\preceq\operatorname{diag}(p)\preceq(\max_ip_i)I$.
\end{proof}

\begin{corollary}[Dimension-free robustness of Dist-TV]
\label{cor:tvbound}
$\operatorname{Var}(A_1^{\rm TV})\le\|\Sigma\|_{\max}$, independently of $d$, of the residual, and of the structure of $\Sigma$ beyond its largest entry. By contrast $\operatorname{Var}(A_1^{\ell_1})=\sgn(r)^{\top}\Sigma\,\sgn(r)$ equals $d\tau^2$ for white noise and can reach $d^2\|\Sigma\|_{\max}$ for fully correlated noise.
\end{corollary}

\begin{proof}
$\|a_{\rm TV}\|_1\le1$ by Proposition~\ref{prop:budgets}(iii), and $a^{\top}\Sigma a\le\|a\|_1^2\|\Sigma\|_{\max}$.
\end{proof}

\begin{remark}
The \texttt{Dist-TV} row of Table~\ref{tab:influence} (variance $n\tau^2$) corresponds to $T=\mathrm{id}$; with the softmax representation used in the experiments it should be replaced by the bound of Corollary~\ref{cor:tvbound}, which is $d$ times smaller for white noise.
\end{remark}

Proposition~\ref{prop:softmax} and Corollary~\ref{cor:tvbound} say what the softmax \emph{buys}. The following lemma says what it \emph{costs}, and at the same time classifies the three divergences.

\begin{lemma}[Centering lemma: divergences in the small-range regime]
\label{lem:centering}
Let $\delta=x-y$ and suppose $\operatorname{range}(x),\operatorname{range}(y)\le\eta$. Then $\mathrm{softmax}(x)=\tfrac1d\bigl(\mathbf 1+(x-\bar x\mathbf 1)\bigr)+O(\eta^2)$ and
\begin{align*}
\mathrm{TV}(p,q)&=\frac{1}{2d}\,\bigl\|\Pi_\perp\delta\bigr\|_1+O\!\bigl(\eta^2\bigr),\\
\mathrm{KL}(p\|q)&=\frac{1}{2d}\,\bigl\|\Pi_\perp\delta\bigr\|_2^2+O\!\bigl(\eta^3\bigr),\qquad
\mathrm{JS}(p,q)=\frac{1}{8d}\,\bigl\|\Pi_\perp\delta\bigr\|_2^2+O\!\bigl(\eta^3\bigr).
\end{align*}
That is, to leading order \emph{Dist-TV is a mean-centred $\ell_1$ loss, while Dist-KL and Dist-JS are mean-centred MSE losses}, all scaled by $1/d$.
\end{lemma}

\begin{proof}
Expand $e^{x_i}=e^{\bar x}(1+(x_i-\bar x)+O(\eta^2))$ and normalise. Then $p-q=\tfrac1d\Pi_\perp\delta+O(\eta^2)$, which gives the TV expression. For KL and JS use the standard second-order expansions $\mathrm{KL}(p\|q)=\tfrac12\sum_i(p_i-q_i)^2/q_i+O(\|p-q\|^3)$ and $\mathrm{JS}(p,q)=\tfrac18\sum_i(p_i-q_i)^2/m_i+O(\|p-q\|^3)$ with $q_i,m_i=\tfrac1d+O(\eta/d)$.
\end{proof}

Lemma~\ref{lem:centering} has three consequences that organise the experimental picture.

\begin{enumerate}[leftmargin=1.5em]
\item \emph{Why TV is robust and KL/JS are not.} In the regime where outputs have bounded range after normalisation (fields on $[0,1]$, standardised time series), TV inherits the $\ell_1$ geometry and KL/JS inherit the quadratic geometry. The ranking TV $\succ$ JS $\succ$ KL under heavy-tailed corruption (Figs.~\ref{fig:ns_metric_sweep}, \ref{fig:elec1}--\ref{fig:elec4}) is then the ranking $\ell_1\succ$ MSE of Section~\ref{app:geo:bounded}, re-derived inside the simplex, with JS slightly ahead of KL because its influence is bounded (Proposition~\ref{prop:budgets}(iv)--(v)). Conversely, when $d$ is small and profiles are far from uniform (the four physiological descriptors, $d=4$), the log-ratios are bounded, KL and JS acquire bounded influence, and all three divergences behave alike (Fig.~\ref{fig:physio_zero_noise_losses}).
\item \emph{Why softmax losses are robust to correlated noise.} The structured noise $E=AB$ of the Methods, with $B$ uniform on $[0,1]$, decomposes as $E=\tfrac12A\mathbf 1\mathbf 1^{\top}+A\tilde B$ with $\tilde B$ centred: a large smooth, low-rank component plus fluctuations. Its covariance therefore places most of its mass on a few smooth eigenvectors $w_k$ with large projections on $\mathbf 1$ and on slowly varying fields. Proposition~\ref{prop:softmax}(i) annihilates the first and (iii) contracts the rest, so by Lemma~\ref{lem:alignment} the softmax losses are preferentially blind to exactly this noise.
\item \emph{Why the fit is poor on signed fields.} The same $\Pi_\perp$ that removes common-mode noise removes the mean of the \emph{signal}: a divergence loss cannot identify the offset of a field, and the $1/d$ factor contracts the useful gradient as much as the noise. When the range is large rather than small, the opposite failure occurs:
\end{enumerate}

\begin{proposition}[Exponential blindness for wide-range signed fields]
\label{prop:blindness}
Let $x_{\max}=\max_ix_i$ and $S_\Delta=\{i:\,x_i\le x_{\max}-\Delta\}$. For any divergence loss, $\sum_{i\in S_\Delta}|a_i|\le C_D\,|S_\Delta|\,e^{-\Delta}$. In particular, for a vorticity field with positive and negative lobes of amplitude $A$, the loss sees the negative lobe with weight at most $e^{-2A}$ relative to the positive one.
\end{proposition}

\begin{proof}
$p_i\le e^{x_i-x_{\max}}\le e^{-\Delta}$ on $S_\Delta$, and $|a_i|\le p_i|g_i-\bar g_p|$.
\end{proof}

Either way, the softmax representation is a soft mask on the \emph{top} of the field. This is the right inductive bias for positive, profile-like outputs (physiological descriptors, electrical loads, spectra) and the wrong one for signed fields whose structure lives in both lobes, which is why TV, KL and JS attain large absolute error on Navier--Stokes even at $\sigma=0$ (Fig.~\ref{fig:ns_ot_divergences}) while remaining ``stable'' in the sense that this error does not grow with $\sigma$.

\subsection{Wasserstein batch matching: re-pairing, mixing, and pairing invariance}
\label{app:geo:ot}

With uniform marginals and an exact solver, the optimal plan is a scaled permutation (Birkhoff--von Neumann), which immediately clarifies what $W_1$ matching is and is not.

\begin{proposition}[$W_1$ matching is $\ell_1$ regression against a re-paired target]
\label{prop:permutation}
Let $P^\star=\tfrac1B\Pi_\pi$ be an optimal permutation plan. Then the influence of WBM-$W_1$ on prediction $x_i$ is
\[
a_i^{W_1}=\tfrac1B\,\sgn\bigl(x_i-\tilde y_{\pi(i)}\bigr),
\]
and its first-order variance equals that of batch-averaged $\ell_1$ regression, $\tau^2 d/B$. Hence any excess robustness of $W_1$ over $\ell_1$ is a \emph{non-local} effect of the dependence of $\pi$ on the data, invisible to a fixed-plan first-order analysis.
\end{proposition}

Three such non-local effects can be isolated.

\begin{proposition}[Mixing: fractional plans shrink the influence]
\label{prop:mixing}
For a general plan $P$ with uniform marginals,
\[
\Bigl\|\sum_jP_{ij}\,\sgn(x_i-\tilde y_j)\Bigr\|_2^2\;\le\;\frac1B\sum_jP_{ij}\bigl\|\sgn(x_i-\tilde y_j)\bigr\|_2^2=\frac{d}{B^2},
\]
with equality if and only if all signs $\sgn(x_i-\tilde y_j)$ with $P_{ij}>0$ coincide. Thus entropic (Sinkhorn) or non-unique plans act as Markov averaging operators on the $\ell_1$ influence vectors, and strictly reduce $\operatorname{Var}(A_1)$ whenever the matched targets disagree in sign.
\end{proposition}

\begin{proof}
Jensen's inequality for the convex map $v\mapsto\|v\|_2^2$ with weights $BP_{ij}$.
\end{proof}

\begin{proposition}[Envelope bound: linear, residual-free growth]
\label{prop:envelope}
$W_1(\mu_B,\nu_B)=\min_{P}\langle P,M\rangle$ is concave in the cost matrix $M$. Hence for a target perturbation $\tilde y_k\mapsto\tilde y_k+\sigma\varepsilon_k$ with $\ell_1$ ground cost,
\[
W_1(\sigma)\;\le\;W_1(0)+\sigma\sum_{ik}P^\star_{ik}\|\varepsilon_k\|_1
\;=\;W_1(0)+\frac{\sigma}{B}\sum_k\|\varepsilon_k\|_1
\qquad\text{for all }\sigma\ge0,
\]
whereas $\mathrm{MSE}(\sigma)=\mathrm{MSE}(0)+2\sigma\langle r,\varepsilon\rangle+\sigma^2\|\varepsilon\|_2^2$.
\end{proposition}

\begin{proof}
A minimum of linear functionals is concave, so $W_1(M+\Delta)\le W_1(M)+\langle P^\star,\Delta\rangle$ with $P^\star$ optimal at $M$; and $\Delta_{ik}=\|x_i-\tilde y_k-\sigma\varepsilon_k\|_1-\|x_i-\tilde y_k\|_1\le\sigma\|\varepsilon_k\|_1$ by the triangle inequality.
\end{proof}

The first-order coefficient is therefore a \emph{global} upper bound for $W_1$ (the loss bends downward), while MSE has an additional $\sigma^2\|\varepsilon\|_2^2$ term that bends upward and has infinite expectation under Cauchy noise. Notably the $W_1$ bound does not involve the residual at all.

\begin{proposition}[Pairing invariance]
\label{prop:pairing}
For every permutation $\pi$ of the batch, $L_{W_1}\bigl(x;(\tilde y_i)_i\bigr)=L_{W_1}\bigl(x;(\tilde y_{\pi(i)})_i\bigr)$. No pointwise loss has this property.
\end{proposition}

\begin{proof}
$L_{W_1}$ depends on the targets only through the empirical measure $\nu_B=\tfrac1B\sum_i\delta_{\tilde y_i}$.
\end{proof}

Pairing invariance is the geometric content of ``matching clouds rather than samples'': the loss cannot associate the noise realisation $\varepsilon_i$ with the input $u_i$, so label noise cannot be memorised as a function of the input. A pointwise loss regresses $\tilde v_i$ on $u_i$ and, under $\rho=0.75$ contamination, converges toward a conditional location statistic of the \emph{corrupted} distribution, which for spatially correlated noise is a smoothed field (Fig.~\ref{fig:ns_vis}). Under $W_1$ the corrupted targets are attached to whichever predictions are nearest to them in output space.

\begin{remark}[Outlier absorption]
Suppose a fraction $\rho$ of targets are displaced to distance $\ge R$ from the prediction cloud, whose diameter is $D\ll R$. Then the cost of matching an outlier is in $[R,R+D]$ \emph{whichever} prediction absorbs it, so the optimal plan (a) matches the clean $(1-\rho)B$ targets to the predictions that minimise the clean matching cost, and (b) assigns the outliers to the $\rho B$ predictions that are left over, i.e.\ those furthest from any clean target. Each absorbed outlier exerts a gradient of $\ell_\infty$-norm $1/B$ in a direction $\approx-\sgn(\sigma E_k)$ that is a random noise field, uncorrelated with the input of the prediction it lands on. $W_1$ thus \emph{sacrifices its already worst-fit predictions} to the outliers and shields the well-fit ones, whereas $\ell_1$ corrupts the gradient of precisely the samples whose labels were corrupted.
\end{remark}

Finally, $W_1$ operates in the raw $\ell_1$ geometry of the outputs: it has none of the blindness of Proposition~\ref{prop:blindness}, which is why it is the distributional loss of choice for signed fields (Fig.~\ref{fig:ns_ot_robust}), and none of the mean-centering of Lemma~\ref{lem:centering}, which is why its clean-data accuracy on time series, where forecast level matters, exceeds that of the divergences while remaining below $\ell_1$ (Fig.~\ref{fig:elec1}).

\subsection{Regime B: noise in the test inputs}
\label{app:geo:test}

When a model trained on clean data is deployed on $\tilde u=u+\sigma\varepsilon'$, the first-order change of the evaluation metric is
\[
\|\mathcal G_\theta(\tilde u)-v\|_1
=\|\mathcal G_\theta(u)-v\|_1+\sigma\,\bigl\langle\sgn(\mathcal G_\theta(u)-v),\,J_{\mathcal G}(u)\,\varepsilon'\bigr\rangle+o(\sigma),
\]
with first-order variance $\sigma^2 s^{\top}J_{\mathcal G}\Sigma'J_{\mathcal G}^{\top}s$, $s=\sgn(\mathcal G_\theta(u)-v)$. The training loss now enters only through the learned Jacobian $J_{\mathcal G}(u)$. Two consequences follow.

\begin{enumerate}[leftmargin=1.5em]
\item \emph{Bias--sensitivity decomposition.} $\mathrm{Err}(\sigma)\approx\mathrm{Err}(0)+\sigma\cdot\mathrm{Sens}$. A loss with the best clean fit can remain competitive at moderate $\sigma$ even with higher sensitivity; this is the position of MSE on Navier--Stokes test noise (close behind TV and the best robust $\chi^2$/DRO radii, Fig.~\ref{fig:ns_best_metric}) and of $\ell_1$ on clean ETT data.
\item \emph{Influence direction shapes the Jacobian.} With a normalised optimiser such as AdamW the \emph{magnitude} of $a_D$ is largely irrelevant, but its \emph{direction} decides which output coordinates each update serves. For MSE, DRO and (by Lemma~\ref{lem:centering}) KL/JS in the small-range regime, $a_D$ is dominated by the few largest residual coordinates, so the operator is driven to develop large input-sensitivity exactly where it must reproduce extreme output values; heavy-tailed input perturbations then excite these high-gain directions. For TV, $\ell_1$, Huber and $W_1$, $a_D$ is sign-like and weights all coordinates equally, which spreads the updates and yields a flatter $J_{\mathcal G}$. This is the common mechanism behind the flat error profiles of the bounded-influence losses in Figs.~\ref{fig:ns_metric_sweep}, \ref{fig:physio_zero_noise_losses} and \ref{fig:elec1}--\ref{fig:elec4}.
\end{enumerate}

Which bounded-influence loss wins in Regime B is then decided by output geometry. For profile-like outputs the soft mask of Proposition~\ref{prop:softmax} is a benign inductive bias and TV wins (Navier--Stokes test noise, physiological descriptors). For multivariate forecasts, where the level and timing of the whole trajectory matter, pairing invariance (Proposition~\ref{prop:pairing}) lets $W_1$ reward reproducing the \emph{set} of plausible trajectories in a batch rather than each window's exact timing; the learned operator is correspondingly less sensitive to input perturbations that shift or distort the phase of its forecast, which is consistent with $W_1$ being the most robust objective on all four ETT datasets. We state this last point as a geometric conjecture suggested by the invariance rather than as a theorem.

\subsection{A selection rule}
\label{app:geo:rule}

The results above reduce to a short decision procedure, summarized in Table~\ref{tab:selection}.

\begin{enumerate}[leftmargin=1.5em]
\item \textbf{Is the noise heavy-tailed or intermittent?} Then require bounded influence (Proposition~\ref{prop:budgets}, Corollary~\ref{cor:heavytail}): exclude MSE and robust $\chi^2$, and exclude KL unless $d$ is small and profiles are far from uniform. Under training-target noise, Proposition~\ref{prop:selfalign} shows that unbounded losses do not merely degrade but \emph{self-align} with the noise.
\item \textbf{Are the outputs signed or wide-ranging (vorticity, velocity, pressure fluctuations)?} Then the softmax mask is blind to half the field (Proposition~\ref{prop:blindness}) and removes the mean (Lemma~\ref{lem:centering}): use $W_1$, which keeps the raw $\ell_1$ geometry, or Huber.
\item \textbf{Are the outputs positive and profile-like (descriptors, loads, intensities)?} Then the softmax mask is a correct prior: use TV, whose influence budget is dimension-free (Corollary~\ref{cor:tvbound}). If, in addition, the noise has a common-mode or smooth low-rank component (structured $E=AB$), TV is additionally \emph{invariant} to it (Proposition~\ref{prop:softmax}(i)).
\item \textbf{Does the noise enter the training labels?} Then prefer $W_1$: it adds pairing invariance (Proposition~\ref{prop:pairing}), the envelope bound (Proposition~\ref{prop:envelope}) and outlier absorption to bounded influence.
\item \textbf{Does the noise enter only at test time?} Then the clean-data fit matters as much as the sensitivity (Section~\ref{app:geo:test}); choose the bounded-influence loss whose geometry best matches the output type (TV for profiles, $W_1$ for trajectories), and expect MSE to remain competitive only at small $\sigma$.
\end{enumerate}

\begin{table}[htbp]
\centering
\small
\renewcommand{\arraystretch}{1.3}
\setlength{\tabcolsep}{5pt}
\newcolumntype{R}[1]{>{\raggedright\arraybackslash}p{#1}}
\begin{tabular}{R{3.0cm}|R{3.2cm}|R{3.2cm}|R{3.2cm}}
 & \textbf{Signed / wide-range fields} & \textbf{Positive profiles, few descriptors} & \textbf{Multivariate trajectories} \\
\hline
\textbf{Heavy-tailed label noise}
 & $W_1$: raw geometry $+$ pairing invariance (Props.~\ref{prop:envelope}, \ref{prop:pairing})
 & TV or $W_1$: bounded, dimension-free (Cor.~\ref{cor:tvbound})
 & $W_1$: pairing invariance \\
\hline
\textbf{Correlated / common-mode noise}
 & $W_1$; Huber acceptable
 & TV: annihilates $\mathbf 1$ (Prop.~\ref{prop:softmax}(i))
 & TV or $W_1$ \\
\hline
\textbf{Heavy-tailed test-input noise}
 & TV if range normalised to $[0,1]$ (Lemma~\ref{lem:centering}), else Huber
 & TV $\approx$ JS $\approx$ KL: bounded log-ratios at small $d$
 & $W_1$: set-of-trajectories prior (Sec.~\ref{app:geo:test}) \\
\hline
\textbf{Never}
 & \multicolumn{3}{R{10.4cm}}{MSE and robust $\chi^2$ once the noise is heavy-tailed (Cor.~\ref{cor:heavytail}, Prop.~\ref{prop:selfalign}); KL on near-uniform profiles (Lemma~\ref{lem:centering}).} \\
\end{tabular}
\caption{\textbf{Geometric selection of the discrepancy $\mathcal D$.} Rows: where the noise lives and how it is distributed. Columns: the geometry of the output. Each entry names the loss whose influence vector is shortest or most orthogonal to the dominant noise directions (Lemma~\ref{lem:alignment}) while retaining a faithful representation of the output.}
\label{tab:selection}
\end{table}

\section{Hyper-Parameter Sensitivity Analysis}
\label{app:sensitivity}

Distributional weak matching introduces one hyperparameter: the mini-batch size $B$, which sets the resolution of the empirical measures being matched and, for exact optimal transport, the cost of each update ($\mathcal{O}(B^3)$; Methods). We therefore ask three questions. How sensitive is the accuracy of the learned operator to $B$? What does each training objective cost per optimization step? Does the inference-time advantage of the learned surrogate over the classical pipeline survive a hardware-matched comparison and an increase in input dimension?

\begin{figure}[h]
    \centering
    \includegraphics[width=\linewidth]{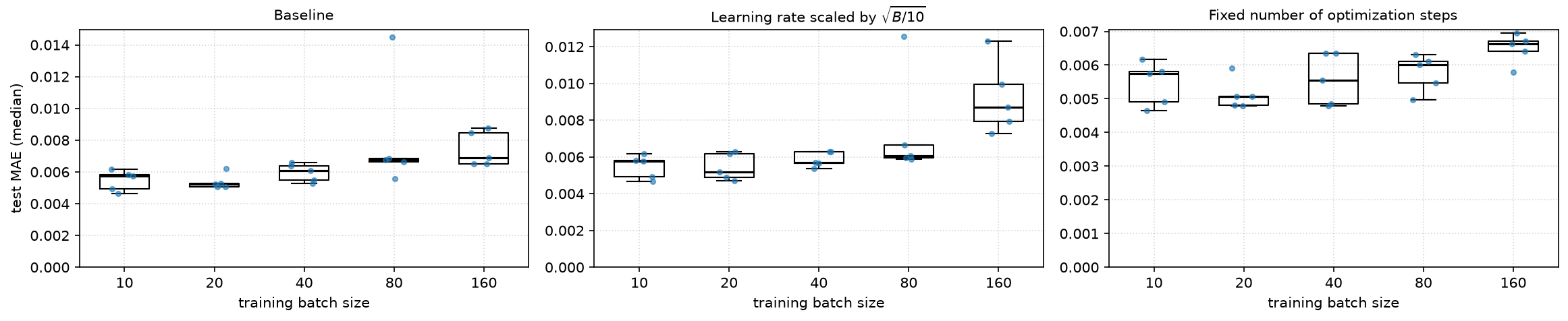}
    \caption{\textbf{Accuracy of optimal-transport training is only mildly sensitive to batch size.} Clean-test MAE versus training batch size $B\in\{10,20,40,80,160\}$ on the Navier--Stokes benchmark for operators trained with the optimal-transport (OT) objective under three protocols: baseline (left), learning rate scaled by $\sqrt{B/10}$ (middle), and a fixed number of optimization steps across batch sizes (right). Each point is one of five training seeds (median test MAE per seed); boxes show the median and interquartile range, and whiskers extend to the most extreme seeds within $1.5$ interquartile ranges. Note the different vertical scales across panels. The median error varies by roughly one third over a sixteen-fold range of $B$ under the baseline and fixed-step protocols; rescaling the learning rate is detrimental at $B=160$.}
    \label{fig:sens_batch}
\end{figure}

\paragraph{Batch size.} ~\\
We trained the operator with the optimal-transport objective at 
$B\in\{10,20,40,80,160\}$, using five random seeds per setting and three protocols: the baseline protocol, a learning rate rescaled by $\sqrt{B/10}$, and a fixed number of optimization steps across batch sizes (Fig.~\ref{fig:sens_batch}). Over this sixteen-fold range of $B$, the median clean-test MAE remains between $\approx 5\times10^{-3}$ and $\approx 9\times10^{-3}$. Under the baseline and fixed-step protocols it varies by roughly one third, from $\approx 5.2\times10^{-3}$ to $\approx 6.9\times10^{-3}$ and from $\approx 5.0\times10^{-3}$ to $\approx 6.6\times10^{-3}$, respectively.

Larger batches do not help. The lowest median is attained at $B=20$ in all three protocols, although its difference from $B=10$ is within the seed-to-seed spread. Between $B=20$ and $B=160$ the median drifts upward by about one third under the baseline and fixed-step protocols, and holding the number of steps fixed (so that larger batches see proportionally more data) does not remove this drift. Rescaling the learning rate with $\sqrt{B}$ does not help either and is detrimental at the largest batch size, where the median rises to $\approx 8.7\times10^{-3}$ and individual seeds reach $\approx 1.2\times10^{-2}$. Isolated outlier seeds appear at $B=80$ under the baseline and rescaled-learning-rate protocols ($\approx 1.4\times10^{-2}$ and $\approx 1.25\times10^{-2}$, about twice the median of the remaining seeds).

With five seeds per setting we do not claim a statistically significant optimum. The evidence supports only that accuracy is insensitive to $B$ within a factor of about $1.3$ under the baseline and fixed-step protocols, and that nothing is gained by increasing it. Because the cost of exact transport grows cubically with $B$, small batches ($B\lesssim 40$) are at once the cheapest and, in this experiment, among the most accurate. This analysis uses clean test inputs and the optimal-transport objective only; the sensitivity of the robustness gains themselves to $B$ is not assessed here.

\begin{figure}[h]
    \centering
    \includegraphics[width=0.7\linewidth]{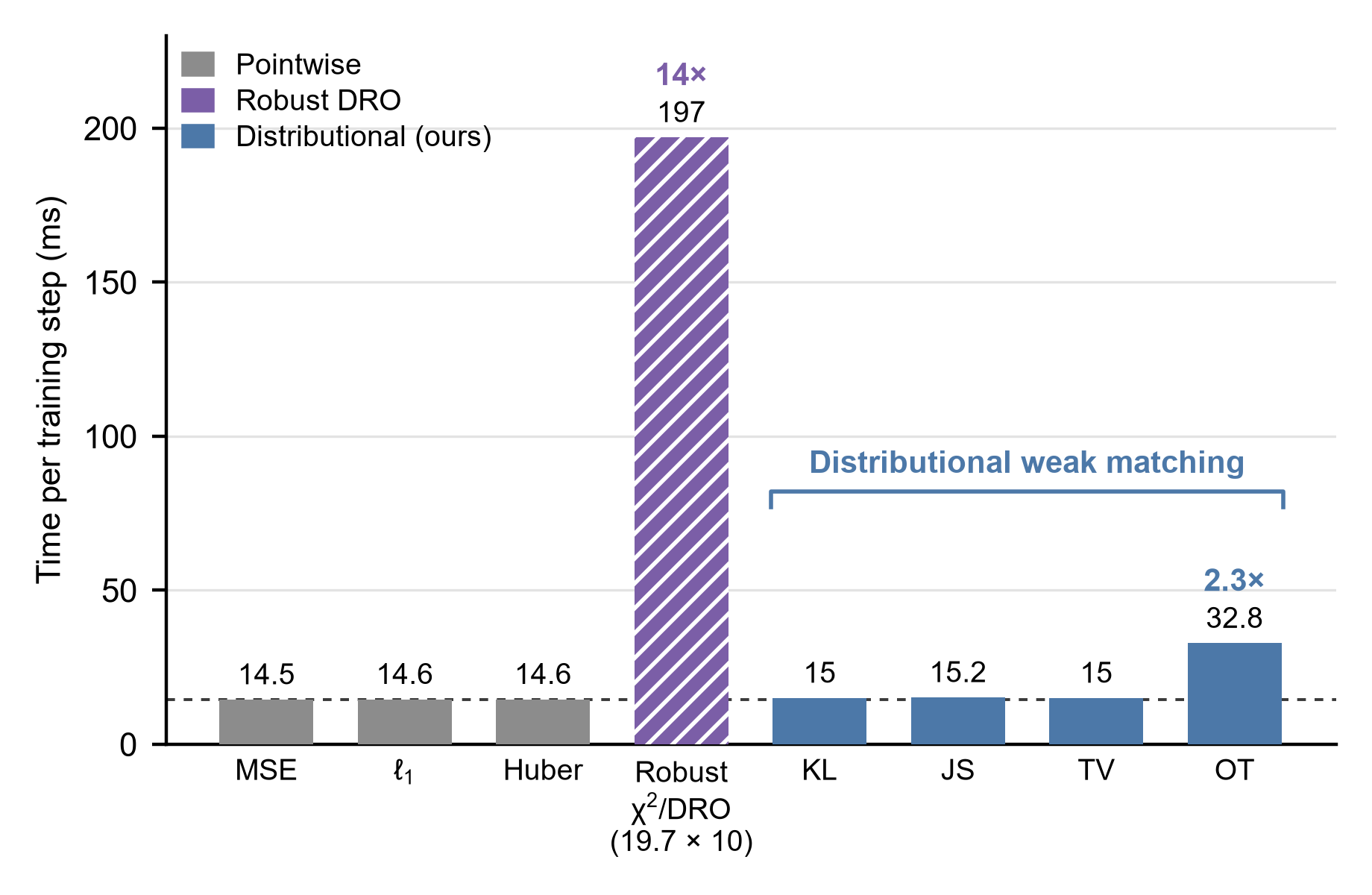}
    ~\\
    ~\\
    ~\\
    \caption{\textbf{Distributional objectives add little to the cost of a training step.} Wall-clock time per training step (ms) for the CNO-1D at batch size $B=8$ under each training objective: MSE, $\ell_1$, Huber, robust $\chi^2$/DRO, KL, JS, TV, and OT. Bars are annotated with the measured value. The pointwise and softmax-divergence losses cost $14.5$--$15.2$~ms, within $\approx 5\%$ of MSE; OT costs $32.8$~ms ($\approx 2.3\times$) and the robust $\chi^2$/DRO objective $197$~ms ($\approx 14\times$).}
    \label{fig:sens_cost}
\end{figure}

\paragraph{Training cost per objective.}
Per-step training time on a GPU for the TAVI network is essentially identical across the pointwise losses and the softmax-based distributional divergences (Fig.~\ref{fig:sens_cost}): $\approx 14.5$~ms for MSE, $\approx 14.6$~ms for $\ell_1$ and Huber, and $15.0$--$15.2$~ms for KL, JS, and TV, an overhead of at most $\approx 5\%$ over MSE. This is consistent with the $\mathcal{O}(Bd)$ streaming-reduction argument made in the Methods. Exact optimal transport costs $\approx 32.8$~ms per step ($\approx 2.3\times$ MSE); we attribute the additional $\approx 18$~ms to the exact transport solve, although it was not profiled separately. The robust $\chi^2$/DRO objective is by far the most expensive, at $\approx 197$~ms per step ($\approx 14\times$ MSE), so every distributional weak-matching objective, OT included, is cheaper than this robust baseline. Because the training objective affects only the update and not the network, all objectives yield models with identical architecture and therefore identical inference cost.

\begin{figure}[h]
    \centering
   \includegraphics[width=0.48\linewidth]{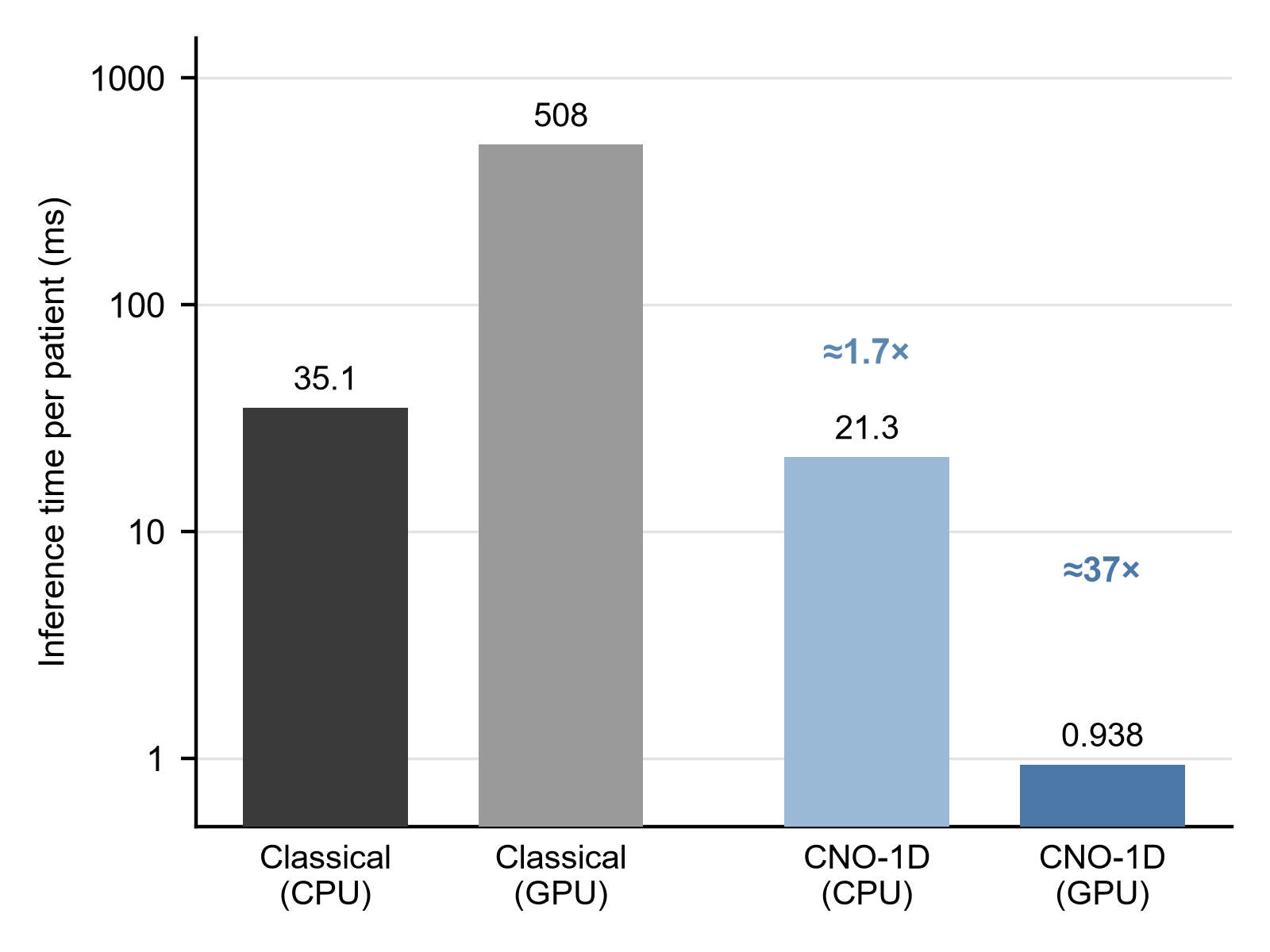}\hfill
    \includegraphics[width=0.48\linewidth]{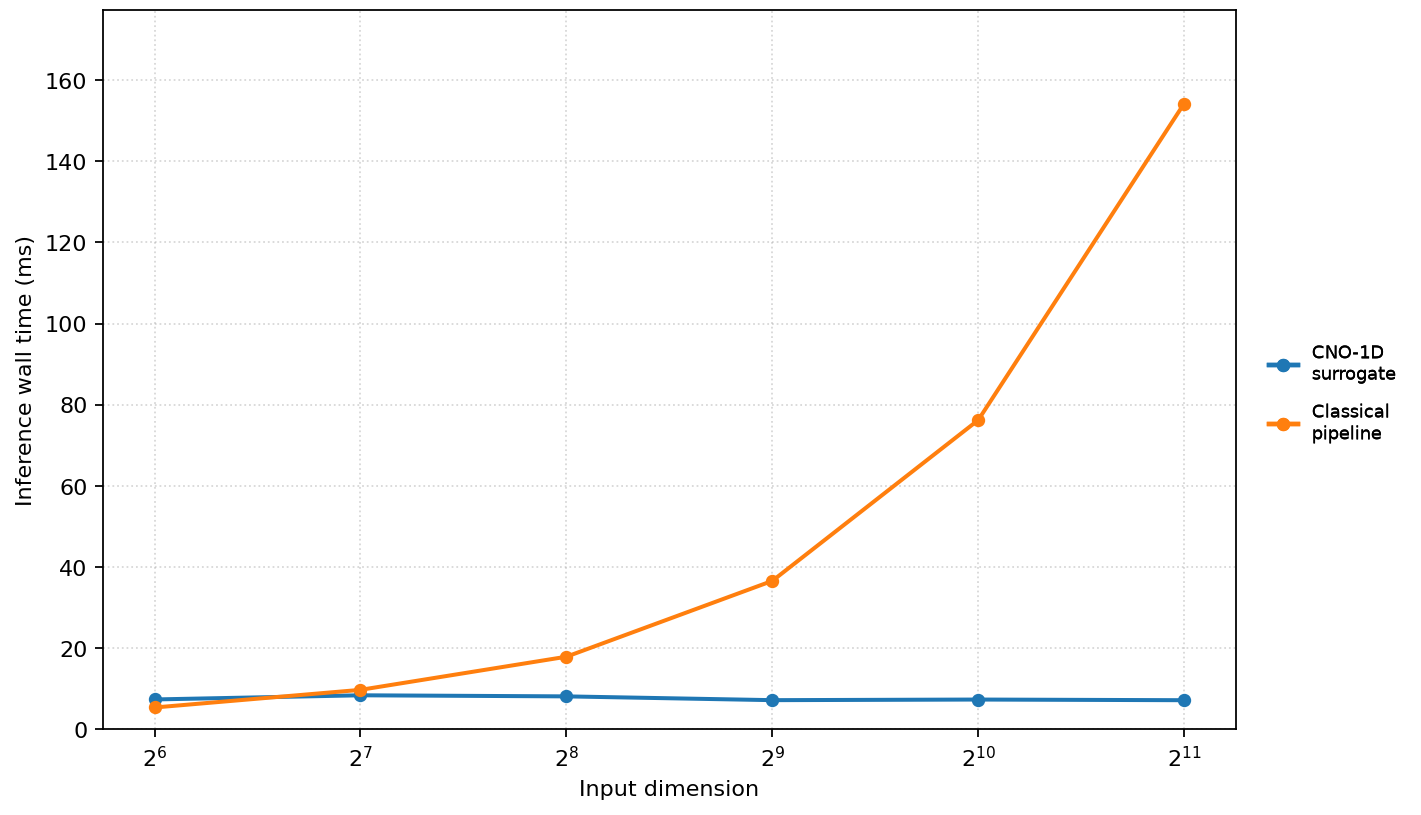}
    \caption{\textbf{The learned surrogate is faster than the classical pipeline, with an advantage that depends on hardware and input dimension.} \textbf{a}, Inference wall time per patient (ms, logarithmic axis) for the classical Westerhof--Windkessel pipeline and for the CNO-1D, each on a CPU and on a GPU. Relative to the classical pipeline on a CPU ($35.1$~ms), the surrogate is $\approx 37\times$ faster on a GPU ($0.94$~ms) and $\approx 1.7\times$ faster on a CPU ($21.3$~ms); the classical pipeline is slowest on a GPU ($508$~ms). \textbf{b}, Inference wall time (ms) versus artificially varied input dimension ($2^{6}$ to $2^{11}$, logarithmic axis) for the CNO-1D (blue) and the classical pipeline (orange). The classical pipeline's cost roughly doubles with each doubling of the dimension, whereas the CNO-1D remains between $\approx 7$ and $\approx 8.5$~ms; the curves cross near $2^{7}$.}
    \label{fig:sens_inference}
\end{figure}

\paragraph{Inference cost.}
On the TAVI task, the classical Westerhof--Windkessel pipeline requires $\approx 35.1$~ms per patient on a CPU and $\approx 508$~ms on a GPU, where it gains nothing from the accelerator (Fig.~\ref{fig:sens_inference}a). The CNO-1D requires $\approx 0.94$~ms per patient on a GPU, a speed-up of $\approx 37\times$ over the classical pipeline on a CPU. The like-for-like CPU comparison is far more modest: $\approx 21.3$~ms, a speed-up of $\approx 1.7\times$. The order-of-magnitude advantage of the surrogate therefore depends on accelerator availability.

Artificially increasing the input dimension from $2^{6}$ to $2^{11}$ (Fig.~\ref{fig:sens_inference}b) shows that the classical pipeline's cost grows roughly linearly: each doubling of the dimension multiplies its wall time by $\approx 1.8$--$2.1$, from $\approx 5$~ms at $2^{6}$ to $\approx 154$~ms at $2^{11}$. The CNO-1D stays between $\approx 7$ and $\approx 8.5$~ms throughout. At the smallest dimension the classical pipeline is in fact faster ($\approx 5$ versus $\approx 7$~ms), the curves cross near $2^{7}$, and at $2^{11}$ the surrogate is about $20\times$ faster. The flat CNO-1D curve most likely reflects a fixed per-call cost that dominates at these sizes, so we do not claim dimension-independent complexity. The supported conclusion is that the surrogate's advantage grows with input resolution.

\paragraph{Scope.}
Timings are reported at one batch size on one device. The batch-size study covers one objective (OT), five seeds, and clean test data, and exact OT is used throughout, so the cubic scaling in $B$ and the Sinkhorn alternative are not measured directly.
~\\
~\\

\clearpage
\section{Additional Robustness Experiments}
\label{app:additional}

This appendix reports robustness protocols that complement those of the main text. They differ from the main experiments in two respects. First, test-time noise is applied to \emph{all} test inputs rather than to a random $30\%$ of them, unless stated otherwise. Second, several of them combine the two corruption regimes that the main text studies separately: models are trained on noisy labels and then evaluated on noisy inputs. Gaussian and Cauchy noise are considered in both their i.i.d.\ and correlated forms (Methods).

\paragraph{Objectives.}
The physiological experiments compare the eight objectives of the main text with the exception of robust $\chi^2$/DRO, and add a second transport-based variant, denoted OT-data, next to Wasserstein batch matching (WBM/OT). The electricity experiments compare WBM/OT and the three softmax divergences with DORO \citep{zhai2021doro}, a distributionally robust baseline that is designed to be less sensitive to outliers than standard DRO: before the worst-case reweighting is applied, the fraction of samples with the largest losses is discarded.

\begin{figure}[htbp]
    \centering
    \includegraphics[width=0.75\linewidth]{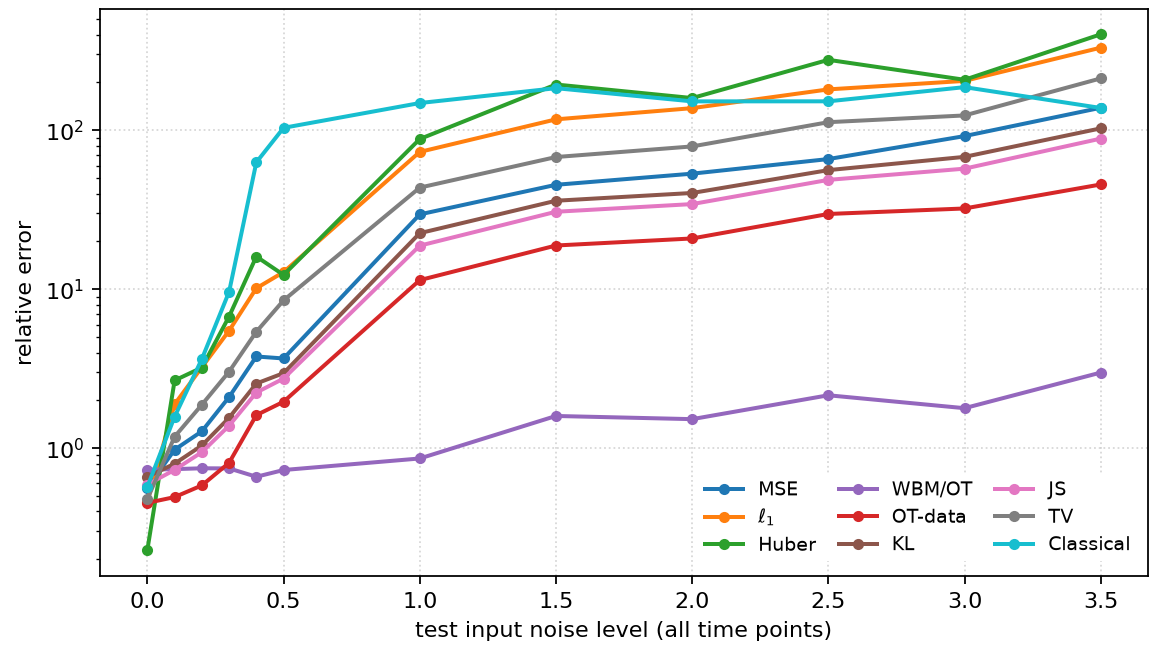}
    \caption{\textbf{Under i.i.d.\ Cauchy noise on every time point, Wasserstein batch matching is the only objective whose error stays of order one.} Relative error (log scale) versus test-input noise level for physiological models trained on clean data: MSE (blue), $\ell_1$ (orange), Huber (green), WBM/OT (purple), OT-data (red), KL (brown), JS (pink), TV (grey), and the classical pipeline (cyan). WBM/OT rises from about $0.7$ to about $3$, whereas every other method exceeds $40$ at the highest noise level. On clean inputs Huber is the most accurate and WBM/OT among the least.}
    \label{fig:add_physio_clean}
\end{figure}

\paragraph{Physiological signals.}
For models trained on clean data, i.i.d.\ Cauchy noise on every time point of the input waveforms separates the objectives by more than two orders of magnitude (Fig.~\ref{fig:add_physio_clean}). WBM/OT is the only objective whose relative error stays of order one, rising from about $0.7$ to about $3$ over $\sigma\in[0,3.5]$; the next best, OT-data, reaches about $46$, and the remaining learned objectives and the classical pipeline lie between about $90$ and $400$. The price is paid on clean inputs, where WBM/OT is among the least accurate objectives and Huber is the most accurate; the curves cross near $\sigma\approx0.3$. In this protocol TV is less robust than MSE, in contrast to the correlated-noise experiment of Fig.~\ref{fig:physio_zero_noise_losses}.

\begin{figure}[htbp]
    \centering
    \includegraphics[width=\linewidth]{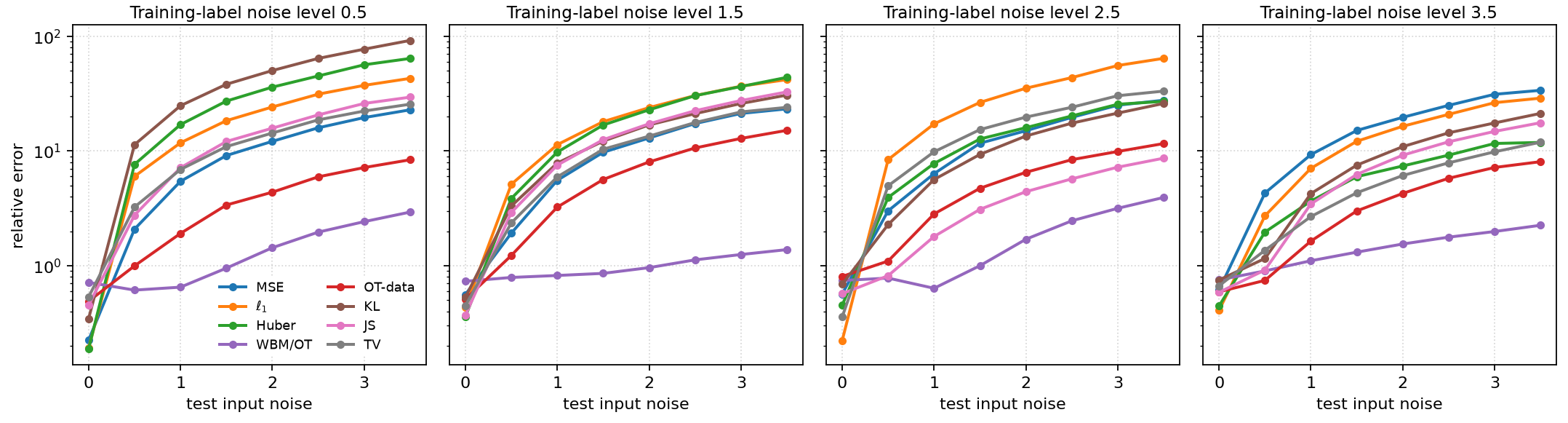}
    \caption{\textbf{Physiological models trained on noisy labels, i.i.d.\ Gaussian test noise.} Relative error (log scale) versus test-input noise level, one panel per training-label noise level; colours as in Fig.~\ref{fig:add_physio_clean}. WBM/OT has the lowest error at every positive test-noise level in all four panels.}
    \label{fig:add_physio_lbl_gauss_iid}
\end{figure}

\begin{figure}[htbp]
    \centering
    \includegraphics[width=\linewidth]{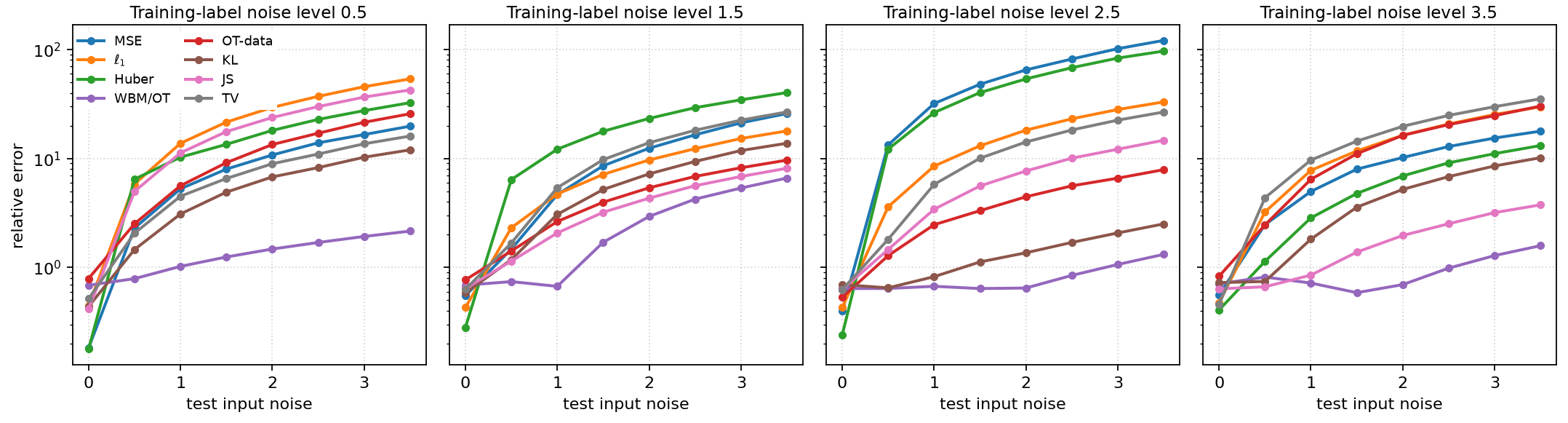}
    \caption{\textbf{Physiological models trained on noisy labels, correlated Gaussian test noise.} Setting and colours as in Fig.~\ref{fig:add_physio_lbl_gauss_iid}. WBM/OT is again lowest at every positive test-noise level; the second-best objective changes from panel to panel (KL, JS, KL, JS).}
    \label{fig:add_physio_lbl_gauss_corr}
\end{figure}

\begin{figure}[htbp]
    \centering
    \includegraphics[width=\linewidth]{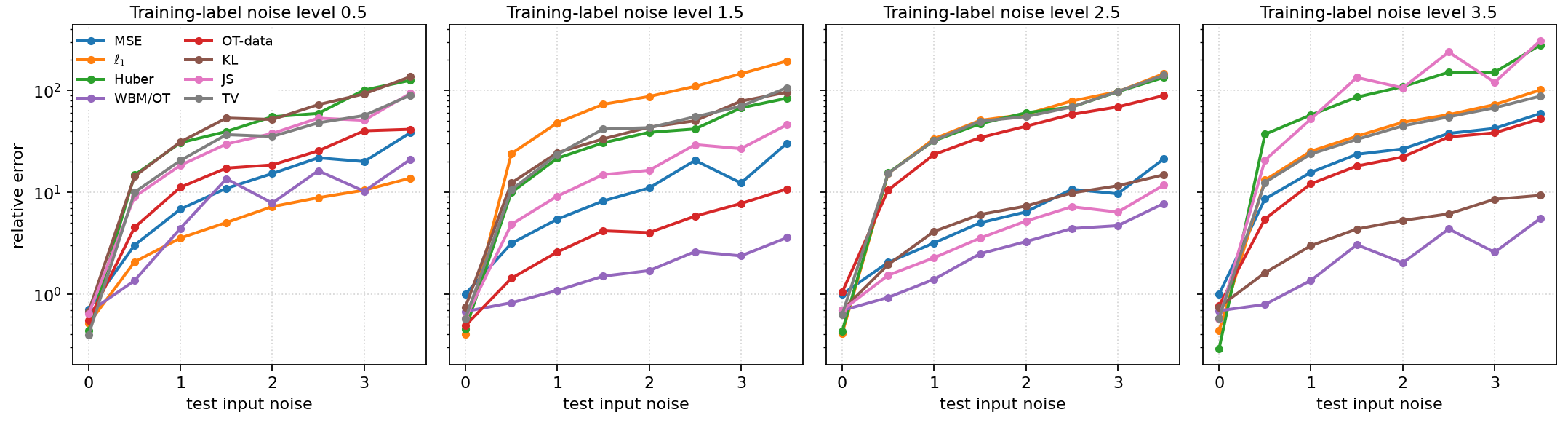}
    \caption{\textbf{Physiological models trained on noisy labels, i.i.d.\ Cauchy test noise.} Setting and colours as in Fig.~\ref{fig:add_physio_lbl_gauss_iid}. WBM/OT is lowest for training-label noise levels of $1.5$ and above. At a level of $0.5$ its curve is irregular and $\ell_1$ is lower at the largest test-noise levels.}
    \label{fig:add_physio_lbl_cauchy_iid}
\end{figure}

\begin{figure}[htbp]
    \centering
    \includegraphics[width=\linewidth]{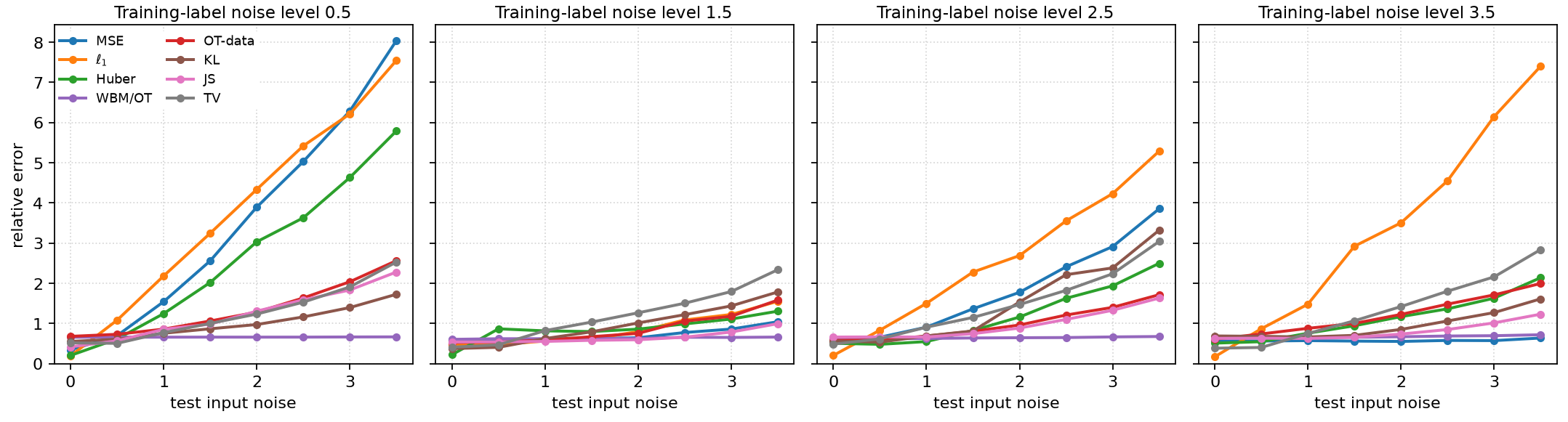}
    \caption{\textbf{Physiological models trained on noisy labels, correlated Cauchy test noise.} Relative error (linear scale) versus test-input noise level; colours as in Fig.~\ref{fig:add_physio_clean}. The error of WBM/OT is essentially constant, at about $0.65$, in every panel. MSE and $\ell_1$ grow to about $8$ at a training-label noise level of $0.5$; at a level of $3.5$ MSE is as flat as WBM/OT, while $\ell_1$ is the least stable objective.}
    \label{fig:add_physio_lbl_cauchy_corr}
\end{figure}

\begin{figure}[htbp]
    \centering
    \includegraphics[width=\linewidth]{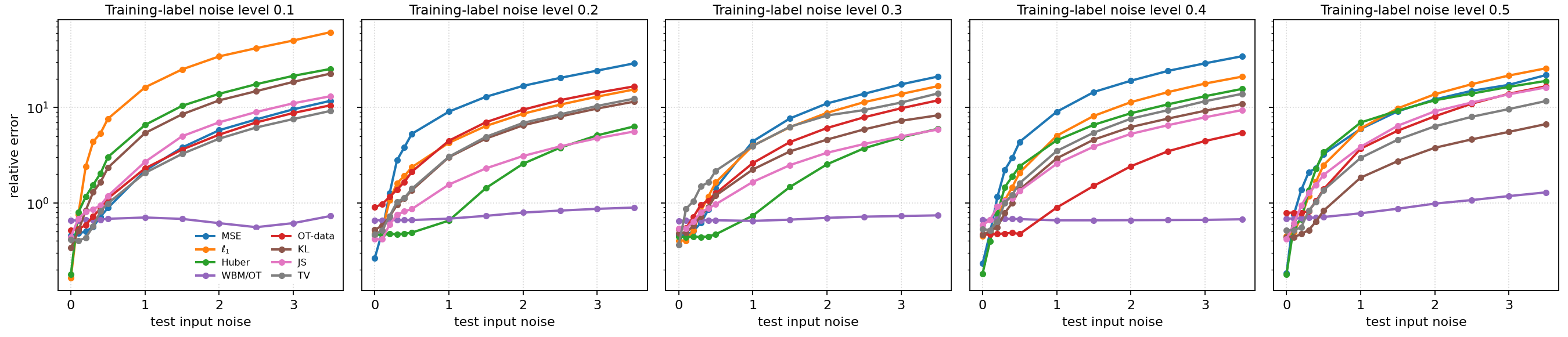}

    \medskip
    \includegraphics[width=\linewidth]{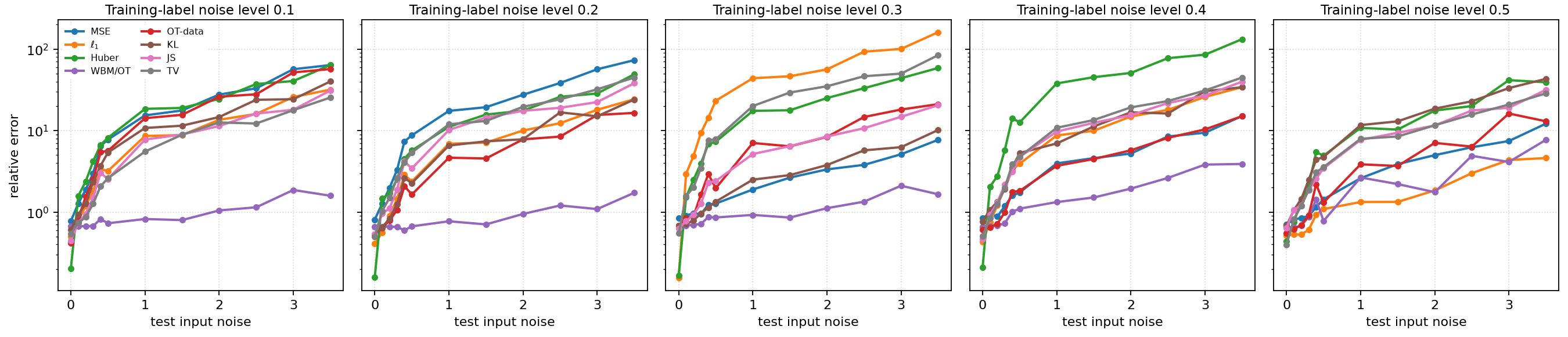}
    \caption{\textbf{Small training-label noise levels, with test noise on at most $30\%$ of the time points.} Relative error (log scale) versus test-input noise level for training-label noise levels from $0.1$ to $0.5$, under correlated Gaussian noise (top) and i.i.d.\ Cauchy noise (bottom); colours as in Fig.~\ref{fig:add_physio_clean}. Under correlated Gaussian noise WBM/OT stays below about $1.3$ while the other objectives reach $5$--$60$. Under i.i.d.\ Cauchy noise it is lowest for levels up to $0.4$; at $0.5$, $\ell_1$ is slightly lower at the largest test-noise levels.}
    \label{fig:add_physio_fine}
\end{figure}

The same picture holds when the models are trained on noisy labels (Figs.~\ref{fig:add_physio_lbl_gauss_iid}--\ref{fig:add_physio_fine}). Under Gaussian test noise, i.i.d.\ or correlated, WBM/OT has the lowest error at every positive test-noise level for every training-label noise level considered. Under correlated Cauchy noise its error is essentially constant, at about $0.65$, regardless of either noise level. The exceptions arise under i.i.d.\ Cauchy noise at a training-label noise level of $0.5$, where $\ell_1$ is lower at the largest test-noise levels and the WBM/OT curve is irregular, and under correlated Cauchy noise at a training-label noise level of $3.5$, where MSE is as flat as WBM/OT. No objective is consistently second: depending on the setting it is OT-data, JS, KL or MSE.

\paragraph{Electricity time series.}
The electricity experiments use a single series, the oil temperature of \texttt{ETTh1}, with the past $96$ hours used to forecast the next $96$. Each experiment is run twice: on the original series (``raw'') and on the same series after Savitzky--Golay smoothing with window $25$ and polynomial order $3$ (``smoothed''). In each case the model is trained and scored on the same version of the series.

\begin{figure}[htbp]
    \centering
    \includegraphics[width=\linewidth]{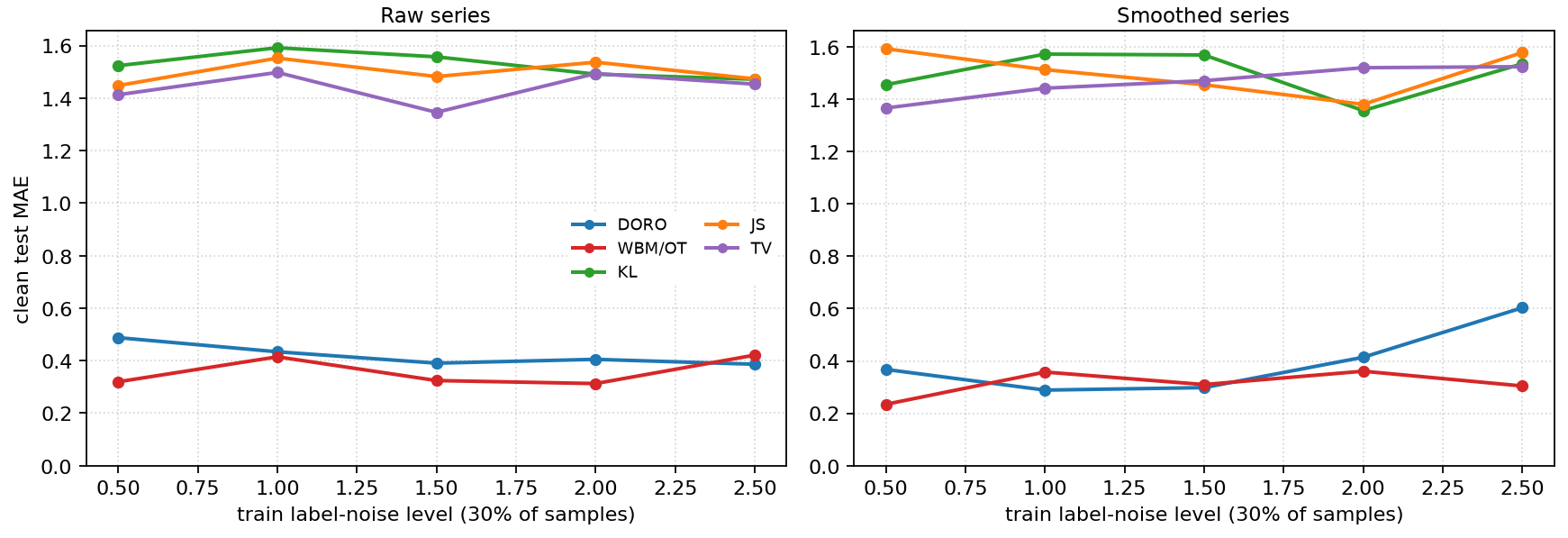}

    \medskip
    \includegraphics[width=\linewidth]{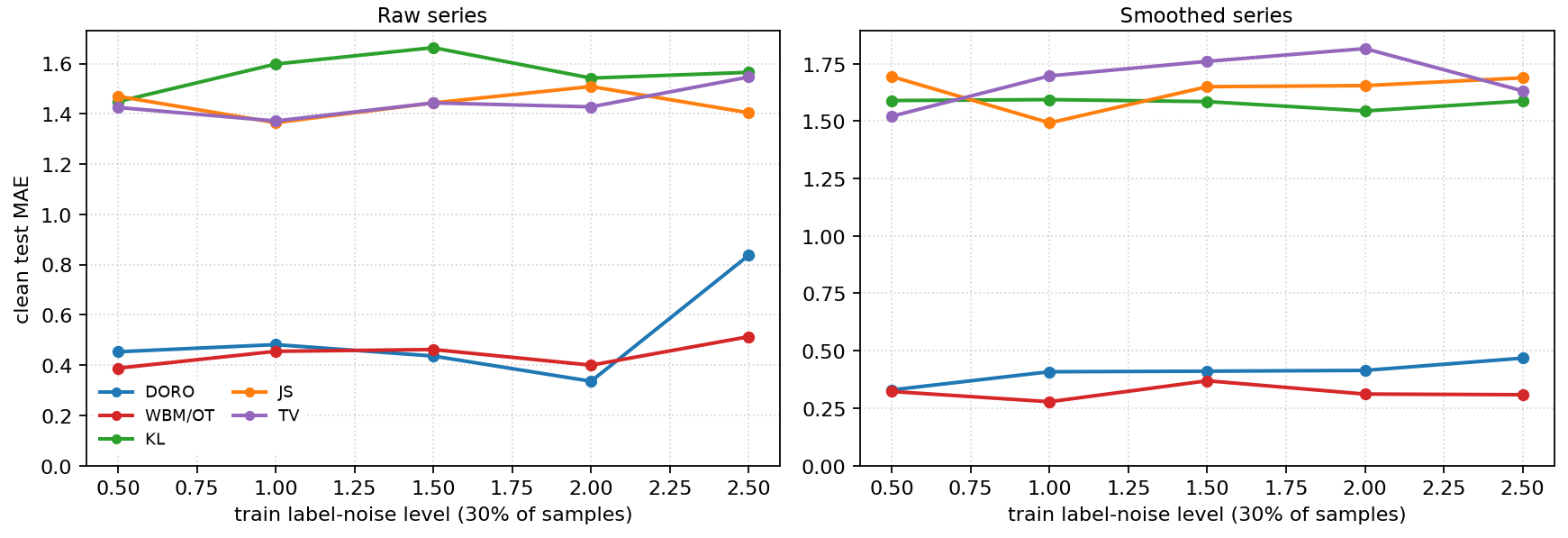}
    \caption{\textbf{On the \texttt{ETTh1} oil-temperature series, softmax divergences fit poorly whatever the training-label noise level.} Clean-test MAE versus the noise level applied to $30\%$ of the training labels, for correlated Gaussian noise (top) and i.i.d.\ Cauchy noise (bottom), on the raw (left) and smoothed (right) series: DORO (blue), WBM/OT (red), KL (green), JS (orange), TV (purple). WBM/OT and DORO stay between about $0.25$ and $0.5$, except for DORO at the largest noise level in two of the four panels; KL, JS and TV stay near $1.4$--$1.8$ throughout.}
    \label{fig:add_ett_label}
\end{figure}

\begin{figure}[htbp]
    \centering
    \includegraphics[width=\linewidth]{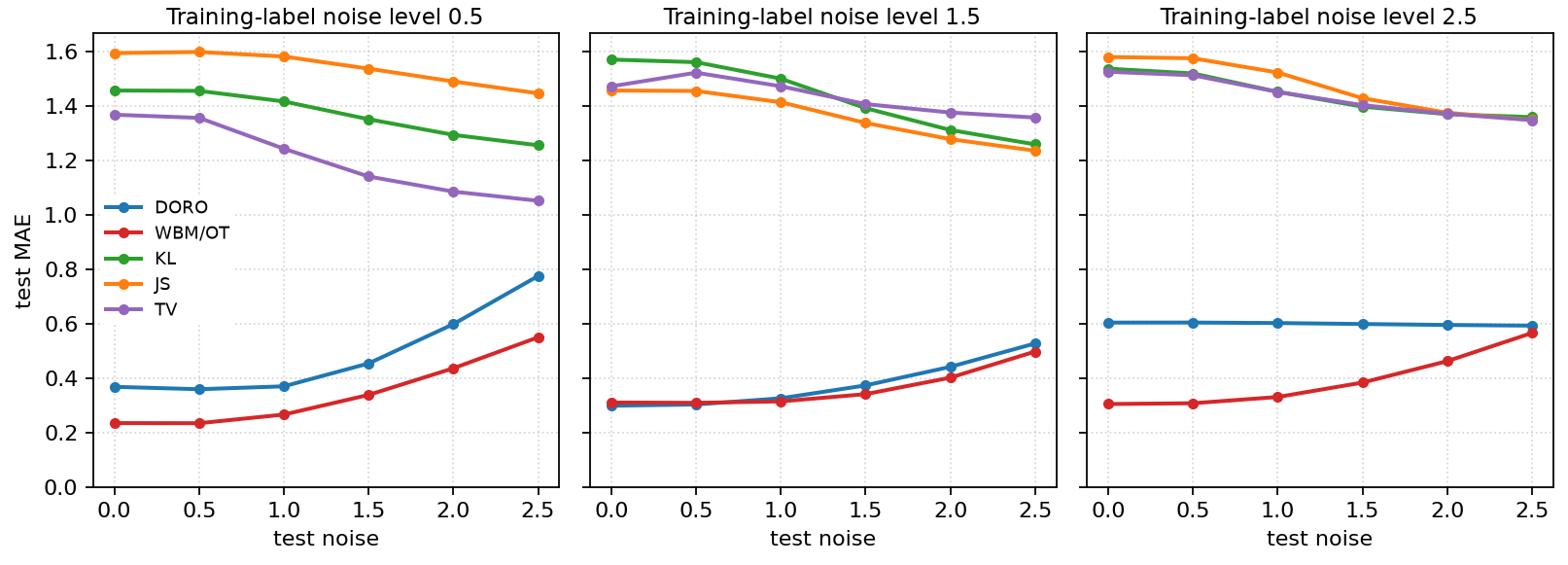}
    \caption{\textbf{Electricity models trained on noisy labels and evaluated under test noise.} Test MAE versus correlated Gaussian test-noise level on the smoothed \texttt{ETTh1} series, one panel per training-label noise level; colours as in Fig.~\ref{fig:add_ett_label}. WBM/OT is at or below DORO in every panel, and both remain well below KL, JS and TV.}
    \label{fig:add_ett_label_test}
\end{figure}

With $30\%$ of the training labels corrupted and clean test data, WBM/OT and DORO keep a test MAE between about $0.25$ and $0.5$ for most noise levels, whereas KL, JS and TV stay near $1.4$--$1.8$ whatever the noise level (Fig.~\ref{fig:add_ett_label}). As for the vorticity fields of the main text, the softmax divergences therefore fit this series poorly even without noise, and the gap is not a robustness effect. When the label-noise models are additionally evaluated under correlated Gaussian test noise, WBM/OT is at or below DORO in all three panels (Fig.~\ref{fig:add_ett_label_test}).

\begin{figure}[htbp]
    \centering
    \includegraphics[width=\linewidth]{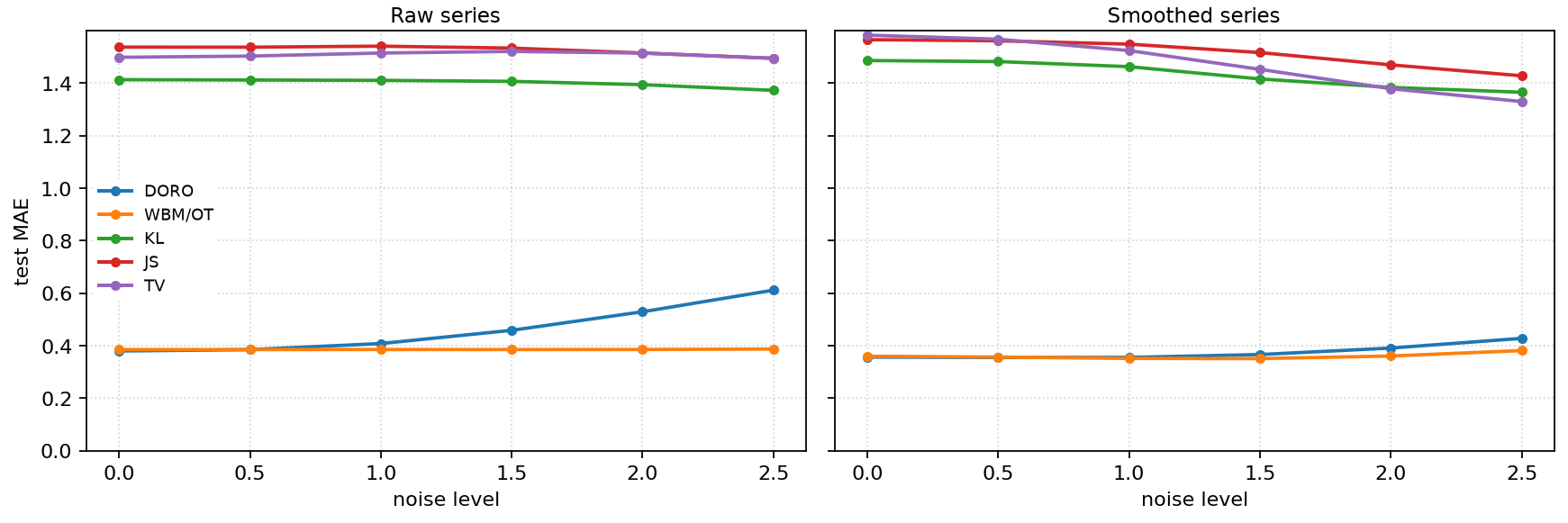}
    \caption{\textbf{Correlated Gaussian noise on every test window leaves Wasserstein batch matching unaffected.} Test MAE versus noise level on the raw (left) and smoothed (right) \texttt{ETTh1} series: DORO (blue), WBM/OT (orange), KL (green), JS (red), TV (purple). WBM/OT stays at about $0.38$; DORO rises to about $0.6$ on the raw series; KL, JS and TV remain near $1.4$--$1.6$.}
    \label{fig:add_ett_gauss}
\end{figure}

\begin{figure}[htbp]
    \centering
    \includegraphics[width=\linewidth]{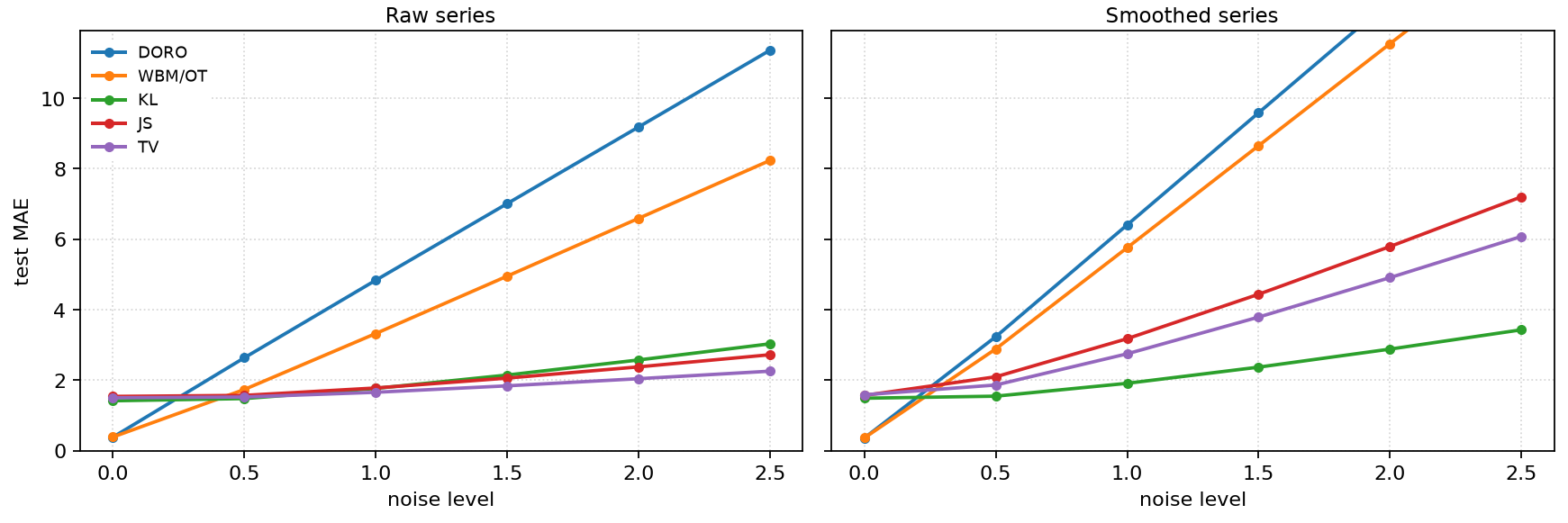}
    \caption{\textbf{Correlated Cauchy noise on every test window reverses the ranking.} Setting and colours as in Fig.~\ref{fig:add_ett_gauss}. The errors of WBM/OT and DORO grow linearly and exceed those of the softmax divergences beyond a noise level of about $0.4$. At the highest level TV is lowest on the raw series (about $2.3$, against about $8$ for WBM/OT) and KL on the smoothed series (about $3.4$).}
    \label{fig:add_ett_cauchy_corr}
\end{figure}

\begin{figure}[htbp]
    \centering
    \includegraphics[width=\linewidth]{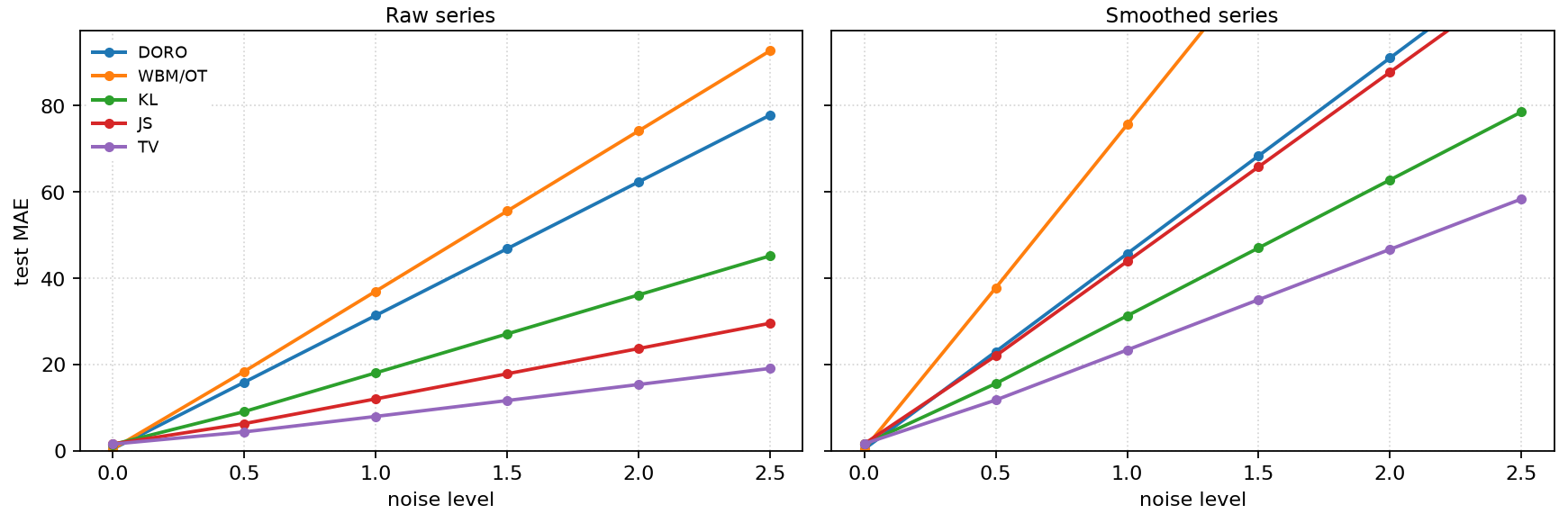}
    \caption{\textbf{Under i.i.d.\ Cauchy noise on every test window, TV is the least sensitive objective and Wasserstein batch matching the most.} Setting and colours as in Fig.~\ref{fig:add_ett_gauss}. All errors grow linearly with the noise level. On the raw series the error at the highest level is about $19$ for TV, $29$ for JS, $45$ for KL, $78$ for DORO and $93$ for WBM/OT; the ordering of TV and WBM/OT is the same on the smoothed series.}
    \label{fig:add_ett_cauchy_iid}
\end{figure}

Applying noise to every test window reveals a dependence on the noise law that the main-text protocol does not show (Figs.~\ref{fig:add_ett_gauss}--\ref{fig:add_ett_cauchy_iid}). Under correlated Gaussian noise, WBM/OT is flat at about $0.38$ and remains the most accurate objective. Under Cauchy noise the ordering reverses: the errors of WBM/OT and DORO grow linearly with the noise level and exceed those of the softmax divergences beyond a noise level of about $0.4$. On the raw series TV is the least sensitive objective under both correlated and i.i.d.\ Cauchy noise; on the smoothed series it is KL under correlated noise and TV under i.i.d.\ noise. This differs from the multivariate ETT experiments of the main text, where a random $30\%$ of the test samples are corrupted and WBM/OT is the most robust objective (Figs.~\ref{fig:elec1}--\ref{fig:elec4}). It is consistent with the selection rule of Appendix~\ref{app:geometry}: the pairing invariance of Wasserstein matching protects against corruption that affects part of a batch, while the bounded influence and common-mode invariance of TV limit the effect of heavy-tailed noise that affects every input.

\end{document}